\documentclass[11pt]{article}
\usepackage[letterpaper,margin=1in]{geometry}
\usepackage{iftex}
\ifXeTeX
  \usepackage{fontspec}
\else
  \usepackage[T1]{fontenc}
  \usepackage[utf8]{inputenc}
  \usepackage{lmodern}
\fi
\usepackage{amsmath,amssymb,amsthm,bm}
\usepackage{booktabs}
\usepackage{graphicx,xcolor}
\usepackage{xspace}
\usepackage{caption}
\usepackage{tikz}
\usetikzlibrary{arrows.meta,positioning,fit,calc,backgrounds,shapes.geometric}
\usepackage{enumitem}
\setlist{itemsep=2pt,topsep=4pt,leftmargin=*}
\usepackage[numbers,sort&compress]{natbib}
\usepackage[breaklinks,colorlinks,allcolors={blue!55!black}]{hyperref}
\usepackage[nameinlink,capitalise]{cleveref}
\usepackage{float}
\usepackage{placeins}

\newtheorem{proposition}{Proposition}
\newcommand{\crf}{CRF\xspace}

\newcommand{\R}{\mathbb{R}}
\newcommand{\T}{\mathcal{T}}
\newcommand{\A}{\mathcal{A}}
\newcommand{\W}{\mathbf{W}}
\newcommand{\Hb}{\mathbf{H}}
\newcommand{\StaticFone}{0.199}
\newcommand{\RecurrentFone}{0.432}
\newcommand{\IndependentFone}{0.617}
\newcommand{\DegreeIndependentFone}{0.624}
\newcommand{\NoGraphIndependentFone}{0.627}
\newcommand{\KthreeFone}{0.586}
\newcommand{\KfiveFone}{0.633}
\newcommand{\AmplitudeTwoFone}{0.435}
\newcommand{\BicubicFone}{0.608}
\newcommand{\FourierFone}{0.543}
\newcommand{\CanonicalDeltaFone}{0.334}
\newcommand{\CanonicalVarianceFone}{0.673}
\newcommand{\NoCanonicalFone}{0.561}
\newcommand{\FrozenFone}{0.266}
\newcommand{\AntialiasFone}{0.296}
\newcommand{\BaselineFone}{0.435}
\newcommand{\FullIndependentFone}{0.442}
\newcommand{\DropoutFone}{0.438}
\newcommand{\LateFone}{0.431}
\newcommand{\FloorFone}{0.425}
\newcommand{\FullDelta}{+0.007}
\newcommand{\FullCI}{[-0.019, 0.032]}

\newcommand{\DynamicsDelta}{0.419}
\newcommand{\DynamicsCI}{[0.357, 0.478]}
\newcommand{\DegreeCI}{[-0.030, 0.098]}

\newcommand{\NoGraphPHolm}{0.021}
\newcommand{\DenseCNNPHolm}{0.0035}
\newcommand{\ProtocolBBase}{0.336}
\newcommand{\ProtocolBCRF}{0.344}
\newcommand{\ProtocolBDelta}{+0.007}
\newcommand{\ProtocolBCI}{[-0.000, +0.014]}
\newcommand{\PBVarDatasets}{14}

\newcommand{\LovRGBDelta}{+0.015}
\newcommand{\LovRGBCI}{[+0.009, +0.022]}
\newcommand{\LovCRFDelta}{+0.029}
\newcommand{\LovCRFCI}{[+0.020, +0.040]}

\newcommand{\DinoRGBDelta}{-0.030}
\newcommand{\DinoCRFDelta}{-0.024}
\newcommand{\MheadRGBDelta}{-0.003}
\newcommand{\MheadCRFDelta}{-0.006}
\newcommand{\PBAMin}{0.335}
\newcommand{\PBAMax}{0.339}
\newcommand{\AttnMinDelta}{-0.012}
\newcommand{\AttnMaxDelta}{+0.005}

\newcommand{\LadderTwoDelta}{-0.051}

\newcommand{\LadderThreeDelta}{+0.186}
\newcommand{\LadderThreeCI}{[+0.173, +0.200]}

\newcommand{\LadderSixDelta}{+0.023}

\newcommand{\ExtTruForHO}{0.449}
\newcommand{\ExtIMLViTHO}{0.420}

\newcommand{\ExtOursBHO}{0.421}
\newcommand{\ExtOursBDelta}{-0.028}
\newcommand{\ExtOursBCI}{[-0.041, -0.015]}
\newcommand{\ExtSevenDelta}{+0.088}
\newcommand{\ExtSevenCI}{[+0.075, +0.101]}
\newcommand{\ExtIMLViTCasia}{0.453}

\newcommand{\AuditThreeSeen}{0.516}
\newcommand{\AuditThreeDelta}{-0.002}
\newcommand{\AuditThreeCI}{[-0.014, +0.009]}

\newcommand{\AuditSevenDelta}{+0.007}
\newcommand{\AuditSevenCI}{[-0.004, +0.019]}

\newcommand{\AuditSevenLovDelta}{+0.025}
\newcommand{\AuditSevenLovCI}{[+0.013, +0.037]}
\newcommand{\AuditCRFDelta}{+0.010}
\newcommand{\AuditCRFCI}{[-0.002, +0.021]}
\newcommand{\AuditCRFFixDelta}{+0.006}
\newcommand{\AuditCRFFixCI}{[-0.005, +0.017]}
\newcommand{\AuditCRFFixP}{0.286}
\newcommand{\AuditCRFFixSeenDelta}{+0.006}
\newcommand{\AuditCRFFixSeenCI}{[+0.002, +0.009]}
\newcommand{\AuditSixFixHO}{0.538}
\newcommand{\RetTruForHO}{0.523}
\newcommand{\RetTruForSeen}{0.555}
\newcommand{\RetTruForOursThreeDelta}{-0.001}
\newcommand{\RetTruForOursThreeCI}{[-0.017, +0.016]}
\newcommand{\RetTruForOursSevenDelta}{+0.014}
\newcommand{\RetTruForOursSevenCI}{[+0.001, +0.028]}
\newcommand{\RetIMLViTHO}{0.397}

\newcommand{\ExtLblHO}{0.566}

\newcommand{\ExtLblDelta}{-0.003}
\newcommand{\ExtLblCI}{[-0.011, +0.005]}

\newcommand{\ExtNppHO}{0.573}

\newcommand{\ExtNppDelta}{+0.007}
\newcommand{\ExtNppCI}{[-0.002, +0.014]}
\newcommand{\ExtNppSeenDelta}{+0.059}

\newcommand{\ExtAcDelta}{-0.011}
\newcommand{\ExtAcCI}{[-0.022, +0.001]}

\newcommand{\ExtGridDelta}{-0.003}

\newcommand{\ExtDepthDelta}{-0.002}

\newcommand{\ExtNineDelta}{+0.004}

\newcommand{\SotaNppAP}{0.693}

\newcommand{\SotaTruForAP}{0.734}
\newcommand{\SotaNppFPR}{0.035}
\newcommand{\SotaTruForFPR}{0.009}
\newcommand{\SotaNppDelta}{+0.050}
\newcommand{\SotaNppCI}{[+0.037, +0.063]}

\newcommand{\LeakRows}{370}
\newcommand{\LeakRowsTotal}{1024}
\newcommand{\LeakSources}{185}
\newcommand{\LeakSourcesTotal}{512}
\newcommand{\LeakCasia}{744}
\newcommand{\LeakNppGap}{+0.047}
\newcommand{\LeakThreeGap}{-0.028}
\newcommand{\LeakNppClean}{0.629}
\newcommand{\LeakTruForClean}{0.528}
\newcommand{\TextZeroWordFone}{0.805}
\newcommand{\TextZeroRegionFone}{0.819}

\newcommand{\TextZeroRTM}{0.085}
\newcommand{\TextOneWordFone}{0.813}

\newcommand{\TextTwoWordFone}{0.796}

\newcommand{\TextThreeWordFone}{0.804}
\newcommand{\TextThreeRegionFone}{0.833}

\newcommand{\FlyRefHO}{0.631}

\newcommand{\FlyOneHO}{0.339}
\newcommand{\FlyTwoHO}{0.291}
\newcommand{\FlyThreeHO}{0.294}
\newcommand{\FlyFourHO}{0.341}
\newcommand{\FlyFiveHO}{0.504}
\newcommand{\FlySixHO}{0.294}
\newcommand{\FlySevenHO}{0.320}
\newcommand{\FlyEightHO}{0.342}
\newcommand{\FlyDynMinusRefDelta}{-0.292}
\newcommand{\FlyDynMinusRefCI}{[-0.370, -0.223]}
\newcommand{\FlyWiringTwoThreeDelta}{-0.003}
\newcommand{\FlyWiringTwoThreeCI}{[-0.109, +0.096]}
\newcommand{\FlyResidualEyeDelta}{+0.163}
\newcommand{\FlyResidualEyeCI}{[+0.017, +0.278]}
\newcommand{\EyeSweepMin}{0.623}
\newcommand{\EyeSweepMax}{0.646}
\newcommand{\EyeSweepMaxDev}{0.019}
\newcommand{\FlyMaxHO}{0.558}
\newcommand{\FlyMaxCtrlHO}{0.561}
\newcommand{\FlyMaxDelta}{-0.003}
\newcommand{\FlyMaxCI}{[-0.009, +0.003]}

\newcommand{\SepFZeroHO}{0.188}

\newcommand{\SepFOneHO}{0.180}

\newcommand{\SepMZeroHO}{0.061}

\newcommand{\SepMOneHO}{0.043}

\newcommand{\SepMZeroUHO}{0.062}

\newcommand{\SepMZeroUReal}{0.134}
\newcommand{\SepMOneUHO}{0.071}

\newcommand{\SepMOneUReal}{0.134}

\newcommand{\SepUAUCMin}{0.76}
\newcommand{\SepUAUCMax}{0.79}
\newcommand{\SepFUHOMin}{0.083}
\newcommand{\SepFUHOMax}{0.117}

\newcommand{\TextEditTruForFone}{0.303}
\newcommand{\TextEditNppFone}{0.294}
\newcommand{\TextEditTruForAP}{0.478}
\newcommand{\TextEditNppAP}{0.406}

\newcommand{\LatencyCSmall}{60}

\newcommand{\SepFlyDecAUCMin}{0.49}
\newcommand{\SepFlyDecAUCMax}{0.62}
\newcommand{\SepFlyDecHOMax}{0.092}

\newcommand{\WbVsFZeroDelta}{+0.011}
\newcommand{\WbVsFZeroCI}{[-0.009, +0.030]}
\newcommand{\AllHONpp}{0.573}
\newcommand{\AllHOTruForCthree}{0.523}

\newcommand{\AllHOFull}{0.607}
\newcommand{\AllHOBestRel}{0.449}

\newcommand{\AllHONppWinsTruFor}{5}
\newcommand{\AllHOCount}{8}
\newcommand{\AllHONppWinsTruForAP}{1}
\newcommand{\OstfSTOne}{0.764}
\newcommand{\OstfNpp}{0.567}
\newcommand{\OstfTruFor}{0.554}
\newcommand{\OstfSTOneAP}{0.851}
\newcommand{\OstfTruForAP}{0.732}
\newcommand{\OstfNppAP}{0.691}
\newcommand{\ScaleMixHO}{0.573}
\newcommand{\ScaleFullHO}{0.607}
\newcommand{\ScaleDelta}{+0.034}
\newcommand{\ScaleCI}{[+0.026, +0.044]}
\newcommand{\FullVsTruForDelta}{+0.084}
\newcommand{\FullVsTruForCI}{[+0.071, +0.098]}

\newcommand{\FullWinsMix}{7}
\newcommand{\FullWinsMixAP}{7}

\newcommand{\FullWinsTruForAP}{3}

\newcommand{\ScaleFullAUC}{0.864}
\newcommand{\ScaleMixAUC}{0.851}

\newcommand{\ScaleMixFPR}{0.035}

\newcommand{\ScaleFullSeen}{0.594}
\newcommand{\ScaleMixSeen}{0.558}

\newcommand{\FullSeedMin}{0.604}
\newcommand{\FullSeedMax}{0.610}
\newcommand{\SilenceMaxDrop}{-0.033}
\newcommand{\CostNppParams}{77.1}
\newcommand{\CostNppGflops}{662}
\newcommand{\CostNppSmall}{60}
\newcommand{\CostNppHD}{1503}
\newcommand{\CostNppEndToEnd}{477}
\newcommand{\CostNppEndToEndSize}{960{\times}1280}
\newcommand{\CostNppCrfShare}{37}
\newcommand{\CostNppThroughput}{19.0}
\newcommand{\CostTruForSmall}{36}
\newcommand{\CostTruForHD}{744}
\newcommand{\CostTruForParams}{68.7}
\newcommand{\CostTruForGflops}{421}

\newcommand{\WbNullPermZeroRealDelta}{+0.045}

\newcommand{\WbNullPermOneRealDelta}{+0.004}

\newcommand{\WbNullPermTwoRealDelta}{+0.060}

\newcommand{\WbNullSignRealDelta}{-0.003}
\newcommand{\WbNullSignRealCI}{[-0.016, +0.011]}

\newcommand{\WbNullDegRealDelta}{+0.015}
\newcommand{\WbNullDegRealCI}{[-0.000, +0.031]}

\newcommand{\WbMeasuredSeen}{0.203}
\newcommand{\WbMeasuredReal}{0.154}

\newcommand{\WbMeasuredRuns}{3}
\newcommand{\WbScaleSeenDelta}{+0.015}
\newcommand{\WbScaleSeenCI}{[+0.003, +0.028]}
\newcommand{\WbScaleRealDelta}{+0.016}
\newcommand{\WbScaleRealCI}{[+0.003, +0.030]}
\newcommand{\WbScaleHODelta}{+0.015}
\newcommand{\WbScaleHOCI}{[+0.005, +0.027]}

\newcommand{\WbAuditRuns}{9}
\newcommand{\WbAuditPairs}{40}

\newcommand{\WbAuditCentralOffMax}{0.007}
\newcommand{\WbAuditDnOffMax}{0.029}
\newcommand{\WbAuditDnHeadMin}{0.49}
\newcommand{\WbAuditDnHeadMax}{0.52}
\newcommand{\WbAuditProbeMin}{0.48}
\newcommand{\WbAuditProbeMax}{0.54}
\newcommand{\WbAuditCvMax}{0.1\%}
\newcommand{\WbAuditFone}{0.105}
\newcommand{\WbAuditAucFull}{0.71}
\newcommand{\WbAuditAucPrior}{0.72}
\newcommand{\WbFailEmpty}{9\%}
\newcommand{\WbFailMisplaced}{51\%}

\newcommand{\WbThreekDegSeenDelta}{+0.002}

\newcommand{\WbSixkDegSeenDelta}{+0.028}
\newcommand{\WbSixkDegSeenCI}{[+0.003, +0.053]}
\newcommand{\WbSixkDegRealDelta}{+0.010}
\newcommand{\WbSixkDegRealCI}{[-0.007, +0.027]}
\newcommand{\WbSixkDegHODelta}{+0.005}
\newcommand{\WbSixkDegHOCI}{[-0.009, +0.019]}

\newcommand{\WbSecDegRealDelta}{+0.012}
\newcommand{\WbSecDegRealCI}{[-0.004, +0.027]}

\newcommand{\WbSecSignRealDelta}{-0.003}
\newcommand{\WbSecSignRealCI}{[-0.016, +0.011]}

\newcommand{\WbSecVsGlobalRealDelta}{-0.000}
\newcommand{\WbSecVsGlobalRealCI}{[-0.014, +0.013]}

\newcommand{\WbSecSwapMax}{0.019}
\newcommand{\WbSecCvMin}{0.5\%}
\newcommand{\WbSecCvMax}{0.6\%}
\newcommand{\WbFollowDnHeadMin}{0.49}
\newcommand{\WbFollowDnHeadMax}{0.51}
\newcommand{\WbFollowProbeMin}{0.46}
\newcommand{\WbFollowProbeMax}{0.52}
\newcommand{\WbFollowAuditRuns}{15}

\newcommand{\FdOursHOPixAP}{0.719}
\newcommand{\FdOursHOFPR}{0.036}

\newcommand{\FdNoCrfHOFone}{0.601}

\newcommand{\FdTruforHOFone}{0.536}

\newcommand{\FdTruforHOPixAP}{0.729}
\newcommand{\FdTruforHOFPR}{0.012}

\newcommand{\FdOursVsNoCrfHODelta}{+0.006}
\newcommand{\FdOursVsNoCrfHOCI}{[-0.006, +0.019]}

\newcommand{\FdOursVsTruforHODelta}{+0.071}
\newcommand{\FdOursVsTruforHOCI}{[+0.060, +0.083]}

\newcommand{\FdOursVsTruforSeenDelta}{+0.026}
\newcommand{\FdOursVsTruforSeenCI}{[+0.018, +0.033]}

\newcommand{\FdOursWinsTrufor}{6}
\newcommand{\RnIndHO}{0.405}

\newcommand{\RnStaHO}{0.295}

\newcommand{\RnIndStaHODelta}{+0.110}
\newcommand{\RnIndStaHOCI}{[+0.080, +0.143]}

\makeatletter
\newsavebox\fit@box\newdimen\fit@wd
\newcommand{\fittable}[2]{\setlength\fit@wd{#1}\sbox\fit@box{#2}%
  \ifdim\wd\fit@box>\fit@wd\setlength\fit@wd{\linewidth}\fi
  \ifdim\wd\fit@box>\fit@wd\setlength\tabcolsep{3pt}\sbox\fit@box{#2}\fi
  \ifdim\wd\fit@box>\fit@wd\resizebox{\fit@wd}{!}{\usebox\fit@box}\else\usebox\fit@box\fi}
\makeatother

\title{Micro-Saccadic Response Forensics:\\Separating Probing Dynamics from Connectome Wiring}
\author{Abhineet Kumar Pandey \qquad Ming-Ching Chang\\[4pt]University at Albany, SUNY}
\date{December 2026}

\begin{document}
\maketitle

\begin{abstract}
Fly eyes are never still: small fixational movements keep shifting the image across the retina, and the optic lobe is wired to respond to these shifts.
We turn this principle into a forensic measurement for image manipulation localization.
Micro-Saccadic Response Forensics moves a suspect image by exact one-pixel steps, encodes every copy with a cell-type encoder built from the 65-type FlyVis optic-lobe connectome, re-aligns the features and summarizes how much they disagree as dense Connectome Response Forensics (CRF) statistics.
Edited regions disagree differently from untouched ones, because blur, noise, resampling and recompression change local feature curvature; for a linear strided encoder we prove that the aligned response is a scaled second derivative of the features, exactly a second difference at stride two.
On editing operations and source images never seen in training, independent probing raises pixel $F_1$ from $\StaticFone$ to $\IndependentFone$ over a parameter-matched static control ($+\DynamicsDelta$, 95\% CI $\DynamicsCI$), and five frames already reach $\KfiveFone$.
The fly contributes the probing strategy, not its exact wiring: degree-preserving and graph-free encoders match the measured graph ($\DegreeIndependentFone$, $\NoGraphIndependentFone$), and the same probe lifts an ImageNet ResNet-18 by $\RnIndStaHODelta$, so the idea carries over to other encoders.
On real benchmarks, our localizer trained on every image of a 1.2M-image corpus reaches pixel $F_1$ $\ScaleFullHO$ on eight test sets whose generators it never saw. It leads TruFor retrained on the same images by $\FdOursVsTruforHODelta$ (95\% CI $\FdOursVsTruforHOCI$) and on $\FdOursWinsTrufor$ of the $\AllHOCount$ sets, and by $\SotaNppDelta$ when both see the identical training stream; in our mixture-trained model the response branch gives a small but consistent gain on generators seen in training ($\AuditCRFFixSeenDelta$, 95\% CI $\AuditCRFFixSeenCI$).
As a feasibility study, we also train a neuron-level compound eye driving the complete male central brain (43M measured synapses) end to end; its accuracy is well below the simple probe, and a layer-level causal audit finds that localization depends on the visual projection layer and not on image-specific central-brain activity.
For scene text, a model trained on eight text-editing generators localizes edits from the ninth without word boxes at pixel $F_1$ $\OstfSTOne$.
The appendix contains the complete supplementary material: proofs, protocols, every per-dataset result and the full set of fly-brain experiments.
\end{abstract}

\section{Introduction}
\label{sec:intro}
A manipulation localizer is judged on edits made with tools absent from its training data.
Splicing, copy--move, local recompression and generative editing leave different traces, and camera pipelines add their own.
Strong current systems pair semantic RGB features with residual or noise-fingerprint evidence~\citep{zhou2018rgbn,wu2019mantra,guillaro2023trufor,kwon2022catnet}, yet a cross-dataset score does not reveal which component carries over to a new editing operation.
We therefore measure transfer twice: on editing families withheld under controlled conditions, and on real benchmarks whose generators never enter training.

The fly visual system suggests another source of evidence.
Insect eyes are never still: fixational movements keep shifting the image across the photoreceptor array~\citep{martinezconde2004microsaccades,rucci2015unsteady}, and the fly optic lobe that processes these shifts has been reconstructed synapse by synapse~\citep{takemura2013visual,dorkenwald2024flywire,nern2025optic}.
Networks constrained by this connectome predict real neural tuning~\citep{lappalainen2024connectome} and have been adapted to recognition~\citep{li2026flyvision} and to architectural drawings~\citep{kuklev2026drawings}.
For forensics, the movement itself is what matters: an edited region should answer a small nudge differently from untouched content, because editing changes the fine signal structure that the nudge exposes.

\definecolor{cRet}{HTML}{7B4FA0}\definecolor{cLam}{HTML}{2F6DB3}\definecolor{cMed}{HTML}{1F8A70}
\definecolor{cTff}{HTML}{C0392B}\definecolor{cFb}{HTML}{8A8A8A}\definecolor{cCRF}{HTML}{E08E0B}
\definecolor{cOn}{HTML}{E0A100}\definecolor{cOff}{HTML}{2B2B2B}
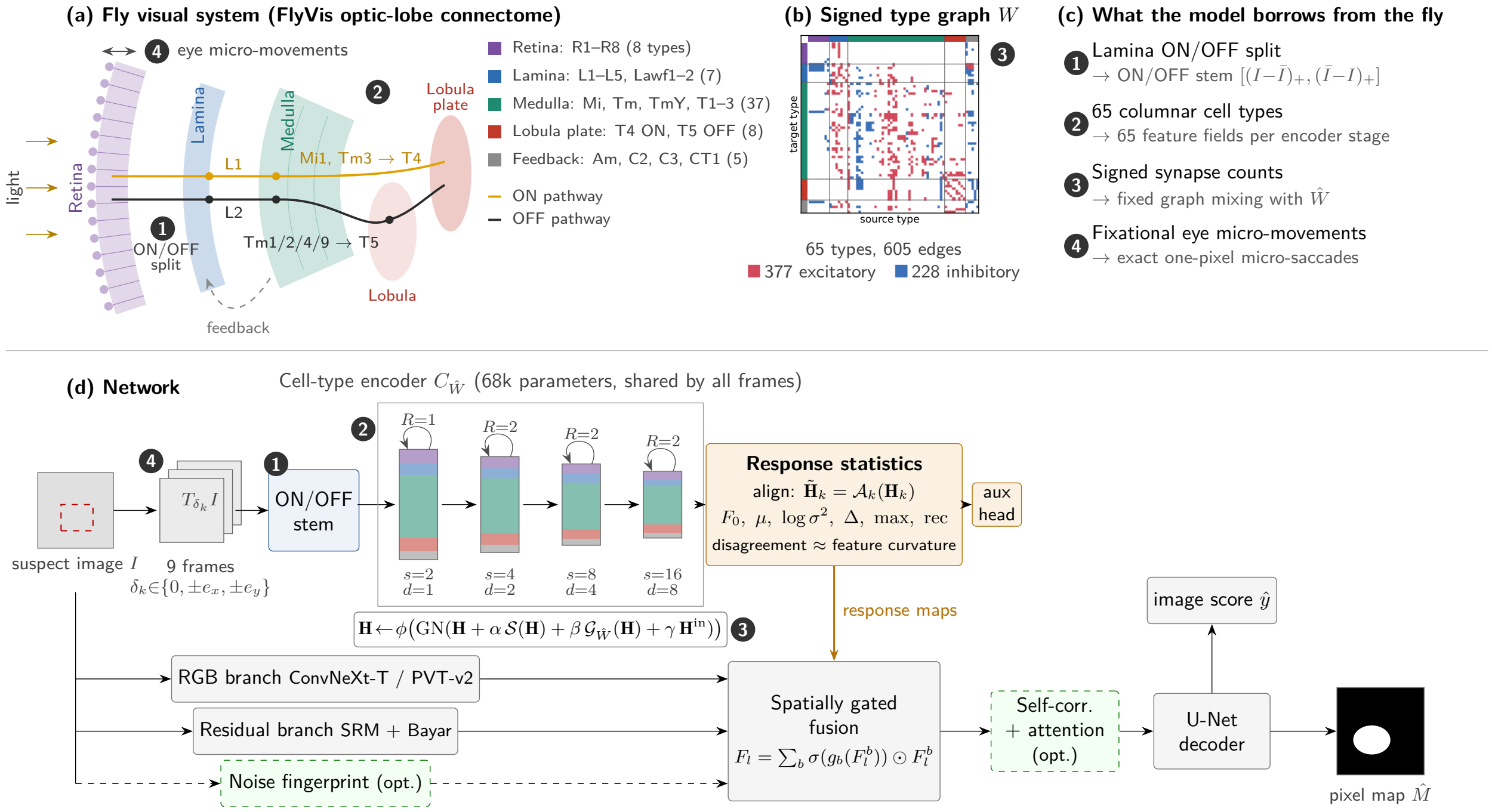
\begin{figure*}[t]
\centering
\resizebox{\textwidth}{!}{%
\begin{tikzpicture}[
  font=\sffamily\small, >={Stealth[length=2mm]},
  blk/.style={draw=black!55, rounded corners=2pt, align=center, minimum height=8mm, inner sep=3pt, fill=white},
  bio/.style={blk, fill=cLam!8, draw=cLam!80!black},
  crf/.style={blk, fill=cCRF!12, draw=cCRF!80!black},
  base/.style={blk, fill=black!4},
  opt/.style={blk, dashed, fill=green!5, draw=green!45!black},
  lab/.style={font=\sffamily\footnotesize, text=black!75},
  num/.style={circle, fill=black!80, text=white, font=\sffamily\bfseries\footnotesize, inner sep=0.6pt, minimum size=4.2mm},
  ptitle/.style={font=\sffamily\bfseries\small, anchor=west},
]
\coordinate (C) at (7.5,2.3);
\node[ptitle] at (-0.2,5.25) {(a) Fly visual system (FlyVis optic-lobe connectome)};
\fill[cRet!22] ($(C)+(162:7.05)$) arc[start angle=162,end angle=198,radius=7.05] -- ($(C)+(198:6.5)$) arc[start angle=198,end angle=162,radius=6.5] -- cycle;
\foreach \a in {163,165.4,...,197} {\draw[cRet!70, line width=0.35pt] ($(C)+(\a:6.5)$) -- ($(C)+(\a:7.05)$); \fill[cRet!45] ($(C)+(\a:7.13)$) circle (0.075);}
\fill[cLam!25] ($(C)+(161:5.55)$) arc[start angle=161,end angle=199,radius=5.55] -- ($(C)+(199:5.1)$) arc[start angle=199,end angle=161,radius=5.1] -- cycle;
\fill[cMed!22] ($(C)+(156:4.25)$) arc[start angle=156,end angle=204,radius=4.25] -- ($(C)+(204:2.85)$) arc[start angle=204,end angle=156,radius=2.85] -- cycle;
\foreach \r in {3.3,3.75} \draw[cMed!50, line width=0.3pt] ($(C)+(158:\r)$) arc[start angle=158,end angle=202,radius=\r];
\fill[cTff!14] (5.55,1.55) ellipse (0.42 and 0.85);
\fill[cTff!26] (6.55,2.55) ellipse (0.36 and 1.0);
\node[lab, rotate=90, text=cRet!90!black] at (0.1,2.3) {Retina};
\node[lab, rotate=90, text=cLam!90!black] at (2.2,3.55) {Lamina};
\node[lab, rotate=90, text=cMed!90!black] at (3.75,3.45) {Medulla};
\node[lab, text=cTff!90!black, align=center, font=\sffamily\scriptsize] at (5.55,0.45) {Lobula};
\node[lab, text=cTff!90!black, align=center, font=\sffamily\scriptsize] at (6.55,3.85) {Lobula\\[-2pt]plate};
\foreach \y in {1.5,2.3,3.1} \draw[->, cOn!80!black, line width=0.5pt] (-0.75,\y) -- (-0.2,\y);
\node[lab, rotate=90] at (-0.95,2.3) {light};
\draw[<->, black!70, line width=0.6pt] (0.55,4.65) -- (1.15,4.65);
\node[num] at (1.5,4.65) {4}; \node[lab, anchor=west] at (1.72,4.65) {eye micro-movements};
\draw[cOn, line width=1.1pt, rounded corners=3pt] (0.72,2.5) -- (2.4,2.5) -- (3.55,2.5) .. controls (4.6,2.5) and (5.6,2.5) .. (6.45,2.75);
\draw[cOff, line width=1.1pt, rounded corners=3pt] (0.72,2.1) -- (2.4,2.1) -- (3.55,2.1) .. controls (4.5,2.1) and (5.0,1.6) .. (5.5,1.75) .. controls (5.9,1.9) and (6.2,2.2) .. (6.45,2.35);
\foreach \x/\n in {2.4/L1,3.55/{Mi1,Tm3}} \fill[cOn] (\x,2.5) circle (0.07);
\foreach \x in {2.4,3.55} \fill[cOff] (\x,2.1) circle (0.07); \fill[cOff] (5.5,1.75) circle (0.07);
\node[lab, text=cOn!80!black, font=\sffamily\scriptsize] at (2.82,2.72) {L1};
\node[lab, text=cOff, font=\sffamily\scriptsize] at (2.82,1.88) {L2};
\node[lab, text=cOn!80!black, font=\sffamily\scriptsize, anchor=south] at (5.0,2.55) {Mi1, Tm3 $\to$ T4};
\node[lab, text=cOff, font=\sffamily\scriptsize, anchor=north] at (4.15,1.62) {Tm1/2/4/9 $\to$ T5};
\node[num] at (1.6,1.6) {1};
\node[lab, align=center, font=\sffamily\scriptsize] at (1.66,1.1) {ON/OFF\\[-2pt]split};
\node[num] at (5.3,3.95) {2};
\draw[->, cFb, dashed, line width=0.7pt] (3.45,0.75) .. controls (3.0,0.05) and (2.6,0.1) .. (2.35,0.75);
\node[lab, text=cFb!80!black, font=\sffamily\scriptsize] at (2.9,-0.1) {feedback};
\begin{scope}[shift={(7.2,4.7)}, every node/.style={lab, anchor=west, font=\sffamily\scriptsize}]
\foreach \c/\t/\y in {cRet/{Retina: R1--R8 (8 types)}/0, cLam/{Lamina: L1--L5, Lawf1--2 (7)}/-0.48,
  cMed/{Medulla: Mi, Tm, TmY, T1--3 (37)}/-0.96, cTff/{Lobula plate: T4 ON, T5 OFF (8)}/-1.44,
  cFb/{Feedback: Am, C2, C3, CT1 (5)}/-1.92} {\fill[\c] (0,\y-0.11) rectangle (0.22,\y+0.11); \node at (0.28,\y) {\t};}
\draw[cOn, line width=1.1pt] (0,-2.55) -- (0.22,-2.55); \node at (0.28,-2.55) {ON pathway};
\draw[cOff, line width=1.1pt] (0,-2.95) -- (0.22,-2.95); \node at (0.28,-2.95) {OFF pathway};
\end{scope}
\node[ptitle] at (12.15,5.25) {(b) Signed type graph $W$};
\node[anchor=north west, inner sep=0] (adj) at (12.35,4.95) {\includegraphics[width=3.3cm]{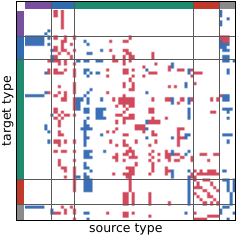}};
\node[lab, anchor=north, align=center] at (14.0,1.5) {65 types, 605 edges\\{\color[HTML]{D1495B}$\blacksquare$}\,377 excitatory\quad {\color[HTML]{3B6FB6}$\blacksquare$}\,228 inhibitory};
\node[num] at (16.05,4.6) {3};
\node[ptitle] at (16.85,5.25) {(c) What the model borrows from the fly};
\begin{scope}[shift={(17.1,4.45)}, every node/.style={lab, anchor=west, font=\sffamily\small, text=black}]
\foreach \n/\bio/\mod/\y in {
  1/{Lamina ON/OFF split}/{ON/OFF stem $[(I{-}\bar I)_+,(\bar I{-}I)_+]$}/0,
  2/{65 columnar cell types}/{65 feature fields per encoder stage}/-1.05,
  3/{Signed synapse counts}/{fixed graph mixing with $\hat W$}/-2.1,
  4/{Fixational eye micro-movements}/{exact one-pixel micro-saccades}/-3.15} {
  \node[num] at (0,\y) {\n};
  \node at (0.35,\y+0.2) {\bio};
  \node[text=black!65, font=\sffamily\footnotesize] at (0.35,\y-0.22) {$\to$ \mod};}
\end{scope}
\draw[black!25] (-1.1,-0.5) -- (24.4,-0.5);
\begin{scope}[yshift=-4mm]
\node[ptitle] at (-0.2,-0.75) {(d) Network};
\node[draw=black!60, fill=black!12, minimum size=13mm, inner sep=0] (img) at (0.1,-2.85) {};
\draw[red!70!black, dashed, line width=0.6pt] (-0.15,-3.2) rectangle (0.4,-2.75);
\node[lab, anchor=north] at (img.south) {suspect image $I$};
\foreach \k/\dx in {2/0.3,1/0.15,0/0} \node[draw=black!60, fill=black!8, minimum size=11mm, inner sep=0] at ($(2.1,-2.85)+(\dx,\dx)$) {};
\node[lab, align=center] (frames) at (2.25,-2.7) {$T_{\delta_k}I$};
\node[lab, align=center, anchor=north] at (2.25,-3.55) {9 frames\\[-1pt]$\delta_k{\in}\{0,\pm e_x,\pm e_y\}$};
\node[num] at (1.4,-2.0) {4};
\node[bio, minimum width=14mm, minimum height=14mm] (stem) at (4.2,-2.85) {ON/OFF\\stem};
\node[num] at (3.55,-2.05) {1};
\draw[->] (img.east) -- (1.5,-2.85); \draw[->] (2.85,-2.85) -- (stem.west);
\node[lab, anchor=south, font=\sffamily\small] at (8.1,-0.98) {Cell-type encoder $C_{\hat W}$ (68k parameters, shared by all frames)};
\foreach \i/\x/\h/\s/\d/\r in {1/6.0/1.9/2/1/1, 2/7.4/1.65/4/2/2, 3/8.8/1.4/8/4/2, 4/10.2/1.15/16/8/2} {
  \pgfmathsetmacro{\top}{-2.75+\h/2}
  \foreach \lo/\hi/\c in {0/0.123/cRet, 0.123/0.231/cLam, 0.231/0.8/cMed, 0.8/0.923/cTff, 0.923/1/cFb}
    \fill[\c!55] (\x-0.33,\top-\lo*\h) rectangle (\x+0.33,\top-\hi*\h);
  \draw[black!60] (\x-0.33,\top) rectangle (\x+0.33,\top-\h);
  \draw[->, black!70] (\x+0.18,\top) .. controls (\x+0.4,\top+0.5) and (\x-0.4,\top+0.5) .. (\x-0.18,\top);
  \node[lab, font=\sffamily\scriptsize] at (\x,\top+0.52) {$R{=}\r$};
  \node[lab, font=\sffamily\scriptsize, anchor=north, align=center] at (\x,-3.72) {$s{=}\s$\\[-2pt]$d{=}\d$};
}
\foreach \a/\b in {4.95/5.6, 6.4/7.0, 7.8/8.4, 9.2/9.8} \draw[->] (\a,-2.75) -- (\b,-2.75);
\node[num] at (5.05,-1.45) {2};
\node[blk, minimum width=60mm, font=\sffamily\footnotesize, inner sep=2pt, minimum height=6mm] (upd) at (8.1,-4.9)
  {$\mathbf H\!\leftarrow\!\phi\big(\mathrm{GN}(\mathbf H+\alpha\,\mathcal S(\mathbf H)+\beta\,\mathcal G_{\hat W}(\mathbf H)+\gamma\,\mathbf H^{\mathrm{in}})\big)$};
\node[num, anchor=west] at ($(upd.east)+(0.05,0)$) {3};
\draw[black!40] (5.3,-1.0) rectangle (10.9,-4.5);
\node[crf, minimum width=31mm, minimum height=21mm, align=center] (crf) at (13.15,-2.75)
  {\textbf{Response statistics}\\[1pt]{\footnotesize align: $\tilde{\mathbf H}_k=\mathcal A_k(\mathbf H_k)$}\\[1pt]{\footnotesize $F_0,\ \mu,\ \log\sigma^2,\ \Delta,\ \max,\ \mathrm{rec}$}\\[1pt]{\scriptsize disagreement $\approx$ feature curvature}};
\draw[->] (10.75,-2.75) -- (crf.west);
\node[base, minimum width=36mm] (rgb) at (4.4,-5.75) {RGB branch {\footnotesize ConvNeXt-T / PVT-v2}};
\node[base, minimum width=36mm] (res) at (4.4,-6.65) {Residual branch {\footnotesize SRM + Bayar}};
\node[opt, minimum width=36mm] (npp) at (4.4,-7.55) {Noise fingerprint {\footnotesize (opt.)}};
\coordinate (bus) at (0.1,-4.6);
\draw (img.south) ++(0,-0.75) -- (0.1,-7.55);
\draw[->] (0.1,-5.75) -- (rgb.west); \draw[->] (0.1,-6.65) -- (res.west); \draw[->, dashed] (0.1,-7.55) -- (npp.west);
\node[base, minimum width=32mm, minimum height=24mm, align=center] (fuse) at (13.15,-6.65) {Spatially gated\\fusion\\[2pt]{\footnotesize $F_l=\sum_b\sigma(g_b(F^b_l))\odot F^b_l$}};
\draw[->] (rgb.east) -- (rgb.east -| fuse.west);
\draw[->] (res.east) -- (res.east -| fuse.west);
\draw[->, dashed] (npp.east) -- (npp.east -| fuse.west);
\draw[->, cCRF!80!black, line width=0.9pt] (crf.south) -- node[lab, right, text=cCRF!80!black]{response maps} (fuse.north);
\node[crf, font=\sffamily\footnotesize, minimum height=6mm] (aux) at (15.95,-2.75) {aux\\head};
\draw[->] (crf.east) -- (aux.west);
\node[opt, minimum width=22mm, minimum height=13mm] (ctx) at (16.95,-6.65) {Self-corr.\\+ attention\\{\footnotesize (opt.)}};
\node[base, minimum width=20mm, minimum height=13mm] (dec) at (19.65,-6.65) {U-Net\\decoder};
\draw[->] (fuse) -- (ctx); \draw[->] (ctx) -- (dec);
\node[draw=black!60, fill=black, minimum size=15mm, inner sep=0] (mask) at (22.55,-6.65) {};
\fill[white] (22.4,-6.8) ellipse (0.32 and 0.25);
\node[lab, anchor=north] at (mask.south) {pixel map $\hat M$};
\draw[->] (dec.east) -- (mask.west);
\node[base, minimum width=18mm] (cls) at (19.65,-4.4) {image score $\hat y$};
\draw[->] (dec.north) -- (cls.south);
\end{scope}
\end{tikzpicture}}
\vspace{-2mm}
\caption{\textbf{From the fly visual system to a forensic localizer.}
\textbf{(a)}~The FlyVis optic lobe: light reaches the photoreceptors of the retina, is split into ON (L1) and OFF (L2) channels in the lamina, is processed by 37 medulla cell types, and converges on the direction-selective T4/T5 cells of the lobula plate; feedback cells (Am, C2, C3, CT1) act back on the lamina and medulla.
\textbf{(b)}~We collapse the retinotopic lattice to its 65 cell types and keep the transmitter sign and synapse count of every type-to-type connection; colour bars mark the modules in~(a).
\textbf{(c)}~Four ingredients are borrowed; the numbers mark where each enters the network.
\textbf{(d)}~Nine exactly shifted copies of the image pass an ON/OFF stem and a four-stage encoder that keeps one feature field per cell type (coloured bands) and mixes them along $\hat W$. Inverse-aligned features are summarized into six response statistics, which are fused with RGB and forensic-residual features and decoded into a pixel map and an image score. Dashed modules are used only in the broad-data ladder (\cref{sec:ladder}); the controlled topology study (\cref{sec:topology}) uses the encoder and response statistics alone.}
\label{fig:pipeline}
\end{figure*}

\paragraph{Approach.}
Our method (\cref{fig:pipeline}) applies nine exact integer translations to an image, encodes each frame with a connectome-derived encoder whose feature fields correspond to the 65 cell types of the fly optic lobe, shifts the features back into register and summarizes how much they disagree.
We call these summaries Connectome Response Forensics (\crf) statistics.
No pixel is interpolated, so the probe adds no resampling artifacts of its own.
For a linear strided encoder the aligned disagreement is a scaled second derivative of the learned features, exactly a second difference at stride two (\cref{prop:curvature}): the statistics measure local feature curvature, which blur, noise, resampling and recompression all change.

Connectome models bundle several ingredients (signed wiring, local processing, recurrence, temporal presentation of the input), and a gain over a standard backbone does not say which one is responsible~\citep{dhiman2026topological}.
Our encoder lets us test them one at a time.
The measured adjacency can be replaced by degree-preserving, edge-random, sign- or weight-shuffled graphs without changing a single trainable parameter, and the probing regime can be switched between static, recurrent and independent frames under the same encoder.

\paragraph{Summary of findings.}
\begin{itemize}
\item \textbf{The fly's eye movements carry the transfer gain.} Independent micro-saccades raise held-out-family pixel $F_1$ from $\StaticFone$ to $\IndependentFone$ ($+\DynamicsDelta$, 95\% CI $\DynamicsCI$) and maximum-pixel image AUC from $0.61$ to $0.90$, at the same parameter count and number of encoder evaluations as the static control. The gains are largest on blur, noise and local JPEG, the edits that change local curvature most.
\item \textbf{No particular wiring diagram is needed.} Degree-preserving and graph-free encoders reach $\DegreeIndependentFone$ and $\NoGraphIndependentFone$, and the same probe adds $\RnIndStaHODelta$ held-out-family $F_1$ to an ImageNet ResNet-18~\citep{he2016resnet}. In the recurrent encoder, signed mixing across cell types clearly helps, and any reasonable graph that provides it works.
\item \textbf{Short probes suffice.} Five frames reach $\KfiveFone$ with $5/9$ of the encoder evaluations.
\item \textbf{Leading held-out $F_1$ on real benchmarks.} Trained on every image of the 1.2M-image Protocol C corpus, our final model reaches $\ScaleFullHO$ mean pixel $F_1$ over eight held-out test sets (runs $\FullSeedMin$ and $\FullSeedMax$), against $\FdTruforHOFone$ for TruFor retrained on the same images ($\FdOursVsTruforHODelta$ $\FdOursVsTruforHOCI$, higher on $\FdOursWinsTrufor$ of $\AllHOCount$ sets) and $\AllHOBestRel$ for the best released checkpoint. At an identical sampling budget the lead is $\SotaNppDelta$ $\SotaNppCI$, and the every-image lead is $+0.063$ without CocoGlide, some of whose source photographs enter training. On CocoGlide images with no overlap our mixture-trained model also leads ($\LeakNppClean$ vs.\ $\LeakTruForClean$).
\item \textbf{The response branch is a safe addition to strong models.} It never costs accuracy beyond run-to-run noise on any image-manipulation protocol, and in the mixture-trained model at the top of the audited improvement ladder it adds a consistent $\AuditCRFFixSeenDelta$ $\AuditCRFFixSeenCI$ on seen generators (four runs per arm). A Lovász loss gives the \crf model a larger gain than RGB+residual ($\LovCRFDelta$ vs.\ $\LovRGBDelta$).
\item \textbf{A whole-central-brain model is trainable, but not more accurate.} A neuron-level eye driving the complete type-level male central brain~\citep{berg2026malecns} (6,767 central types, 43M measured synapses) trains end to end and exceeds the 360-type circuit on seen, held-out and real images ($\WbScaleRealDelta$ real $F_1$, 95\% CI $\WbScaleRealCI$). It stays well below the simple probe on real images ($0.154$ vs.\ $0.247$, with half the training schedule), and its pixel AUC is at the level of a position prior. Wiring nulls and a layer-level causal audit agree with the probe results: localization is carried by the visual projection layer, and sign- and degree-preserving rewirings match the measured circuit on real images (on held-out families the sign-preserving null trails it slightly).
\item \textbf{Scene text.} Over nine held-out text generators, word $F_1$ is $\TextTwoWordFone$--$\TextOneWordFone$ with supplied boxes and up to $\TextThreeRegionFone$ with predicted text regions; without any word boxes the scene-text model reaches pixel $F_1$ $\OstfSTOne$ on the held-out generator. A probe trained only on synthetic photographic edits, without ever seeing text, also localizes some characters removed by people in TextSleuth~\citep{pandey2024textsleuth} (mean pixel $F_1$ 0.179 over 91 images; selected examples in \cref{fig:textsleuthremoved}).
\item \textbf{Audited and reproducible.} An implementation audit with corrected reruns and a train--test overlap audit accompany the results, and the reported scores are computed from saved per-image predictions.
\end{itemize}

\paragraph{Contributions.}
\begin{enumerate}[beginpenalty=10000]
\item A forensic representation built from inverse-aligned integer micro-saccades, with an exact curvature interpretation for linear strided encoders.
\item A connectome encoder whose wiring can be exchanged at a fixed parameter count, with which we show that the transfer gain comes from probing rather than from the measured adjacency, so the idea transfers to other encoders.
\item An evaluation on 13 real Protocol C test sets with run-level bootstrap intervals, released and retrained baselines and an audited improvement ladder, in which our final model leads every baseline in held-out $F_1$ ($\ScaleFullHO$ against $\FdTruforHOFone$ for TruFor retrained on the same images).
\item A systematic test of deeper fly ingredients, from FlyVis dynamics and binocular inputs to a whole-central-brain decision circuit with wiring nulls and a layer-level causal audit.
\end{enumerate}

\section{Related work}
\label{sec:related}
\paragraph{Manipulation localization.}
Resampling traces~\citep{popescu2005resampling}, SRM statistics~\citep{fridrich2012rich} and constrained filters~\citep{bayar2018constrained} established residual-based forensic learning.
RGB-N~\citep{zhou2018rgbn}, ManTra-Net~\citep{wu2019mantra}, SPAN~\citep{hu2020span}, PSCC-Net~\citep{liu2022psccnet} and CAT-Net~\citep{kwon2022catnet} add spatial, correlation and compression cues.
TruFor~\citep{guillaro2023trufor} combines RGB with a learned noise fingerprint (Noiseprint++) and a reliability map, while transformer models capture non-local inconsistency~\citep{wang2022objectformer,ma2023imlvit,su2025sparsevit,zhu2025mesorch}.
MIML scales up training data and annotation~\citep{qu2024miml}, and process-aware work models sequences of edits~\citep{zhu2026rita}.
Our response statistics are a new kind of evidence for these systems: they measure how features change under controlled input shifts, and they plug into a standard fusion decoder.
We compare components under a common training protocol and score released and retrained external models with the same evaluator.

\paragraph{Scene-text forensics.}
Tampered-IC13~\citep{wang2022tamperedtext} supports word-level evaluation, OSTF~\citep{qu2025ostf} tests unseen forgery generators, and \citet{qu2026dancetext} extend AI-counterfeited text detection to more generators and editing styles; TextSleuth~\citep{pandey2024textsleuth} adds text edits made by people.
We evaluate on held-out OSTF generators and on TextSleuth; the Tampered-IC13 test images coincide with the OSTF SRNet split.

\paragraph{Biological wiring as a prior.}
Fly reconstructions~\citep{takemura2013visual,dorkenwald2024flywire,nern2025optic,berg2026malecns} make measured circuits available for modeling.
FlyVis predicts neural tuning after optic-flow training~\citep{lappalainen2024connectome}; FlyVision scales a connectome-informed architecture to ImageNet recognition~\citep{li2026flyvision}; \citet{kuklev2026drawings} reports rewiring sensitivity in a frozen circuit.
\citet{dhiman2026topological} shows that fair initialization and degree-preserving nulls are needed before crediting topology, a point also motivated by randomly wired networks~\citep{xie2019randwire}.
We apply this control logic to trained forensic encoders and use it to identify which biological ingredient matters.

\paragraph{Translation response.}
Fixational eye movements motivate repeated spatial sampling~\citep{martinezconde2004microsaccades,rucci2015unsteady}; our micro-saccades are computational translations, not a physiological model of fly eye movements.
Subsampling makes CNNs sensitive to small shifts~\citep{azulay2019deep,zhang2019shiftinvariant}, and anti-aliasing tries to remove that sensitivity.
We use it instead.
Unlike test-time augmentation, which averages over transforms, our statistics keep the disagreement itself as evidence.

\par\vskip 0pt plus 8\baselineskip\penalty-200\vskip 0pt plus -8\baselineskip
\section{Method}
\label{sec:method}

\subsection{Problem setting}
Given an RGB image $I\in[0,1]^{3\times H\times W}$, a localizer predicts a manipulation probability map $\hat M\in[0,1]^{H\times W}$ and an image-level score $\hat y\in[0,1]$.
Training pairs $(I,M)$ come from a set of \emph{seen} manipulation families $\mathcal{F}_\text{s}$; we measure performance on \emph{held-out} families $\mathcal{F}_\text{h}$ with $\mathcal{F}_\text{s}\cap\mathcal{F}_\text{h}=\varnothing$ and on unseen source datasets.
The encoder is designed so that its two biological factors, the graph $\W$ and the temporal probing of the input, can be varied independently.
\Cref{fig:pipeline} shows the fly circuit we draw on and the complete model.

\subsection{Micro-saccadic probing}
\label{sec:saccades}
Let $T_\delta$ translate an image by an integer offset $\delta\in\mathbb{Z}^2$ with reflective padding, $(T_\delta I)(\mathbf{p}) = I(\mathbf{p}-\delta)$.
A micro-saccade sequence is $\T=(\delta_0,\dots,\delta_{K-1})$ with $\delta_0=\mathbf{0}$.
The reference sequence is the fixation--saccade--return pattern
\begin{equation}
\T^\star=\big(\mathbf{0},{+}\mathbf{e}_x,\mathbf{0},{-}\mathbf{e}_x,\mathbf{0},{+}\mathbf{e}_y,\mathbf{0},{-}\mathbf{e}_y,\mathbf{0}\big),\quad K=9,
\label{eq:sequence}
\end{equation}
which probes both axes and both signs and returns to the canonical position after every excursion.
Shorter sequences used later are $(\mathbf{0},+\mathbf{e}_x,+\mathbf{e}_y)$ ($K=3$) and $(\mathbf{0},\pm\mathbf{e}_x,\pm\mathbf{e}_y)$ ($K=5$).
Because all offsets are integers, every frame contains only original pixel values. The probe therefore cannot add resampling artifacts of its own, which sub-pixel shifts would do (\cref{app:interp}).

\subsection{The fly visual system in brief}
\label{sec:flyvision}
\Cref{fig:pipeline}a sketches the part of the fly brain the encoder is built from.
Light enters through roughly 750 ommatidia of the compound eye. Each ommatidium contains photoreceptors R1--R8: the outer cells R1--R6 drive motion vision, and the inner cells R7 and R8 project directly into the medulla.
The \emph{lamina} is the first relay. Its monopolar cells split the photoreceptor signal into an ON channel (L1, responding to brightness increments) and an OFF channel (L2, responding to decrements), with L3--L5 and the lamina wide-field cells Lawf1--2 adding further channels.
The \emph{medulla} is the largest and most densely connected neuropil, with 37 of the 65 types: medulla intrinsic cells (Mi), transmedullary cells (Tm, TmY) and T1--T3.
Here the ON pathway (L1$\to$Mi1, Tm3) and the OFF pathway (L2$\to$Tm1, Tm2, Tm4, Tm9) are computed in parallel, column by column.
These pathways converge on the direction-selective T4 (ON) and T5 (OFF) cells, four subtypes each for the four cardinal directions, which project to the \emph{lobula plate}.
Centrifugal and amacrine cells (Am, C2, C3, CT1) carry feedback from the medulla and lobula back to the lamina and medulla.
The repeated columnar structure, the separation into signed ON and OFF channels and the sensitivity to small image displacements are the three properties we borrow (\cref{fig:pipeline}c): cell types become feature fields, synaptic connectivity becomes a fixed signed mixing matrix, and fixational eye movements become exact one-pixel micro-saccades.
\Cref{tab:modules} lists the modules and how the encoder uses them.

\begin{table}[!htbp]
\centering\small
\begin{tabular}{@{}l l c l@{}}
\toprule
Module & Cell types & Types & Function \\
\midrule
Retina & R1--R8 & 8 & photoreceptors; light input \\
Lamina & L1--L5, Lawf1--2 & 7 & ON (L1) / OFF (L2) split, mirrored by the stem \\
Medulla & Mi, Tm, TmY, T1--T3 & 37 & most signed mixing (287 of 605 edges) \\
Lobula plate inputs & T4a--d, T5a--d & 8 & direction-selective ON/OFF motion channels \\
Feedback & Am, C2, C3, CT1 & 5 & recurrent feedback to lamina and medulla \\
\bottomrule
\end{tabular}
\caption{\textbf{Optic-lobe modules used by the encoder.} Each type is one feature field per stage; edges between modules come from the FlyVis connectome (\cref{fig:pipeline}b): retina$\to$lamina 20, lamina$\to$medulla 45, medulla$\to$T4/T5 45, feedback$\to$lamina/medulla/T4--T5 48.}
\label{tab:modules}
\end{table}

\subsection{Connectome-inspired encoder}
\label{sec:encoder}
\paragraph{Graph construction.}
From the FlyVis connectome~\citep{lappalainen2024connectome} (\texttt{fib25-fib19\_v2.2}) we collapse the retinotopic lattice to its $N{=}65$ cell types (\cref{sec:flyvision}).
The largest group of the $605$ typed edges lies inside the medulla (287); 45 carry lamina output into the medulla and 45 more run from the medulla to T4/T5.
Each edge carries a fixed transmitter sign $s_{ab}\in\{\pm1\}$ ($377$ excitatory, $228$ inhibitory, 24 self-loops) and a synapse count $n_{ab}$ summed over hexagonal offsets.
The signed weight and its incoming normalization are
\begin{equation}
W_{ab}=s_{ab}\log(1{+}n_{ab}),\qquad
\hat W_{ab}=\frac{W_{ab}}{\epsilon+\sum_{a'}|W_{a'b}|}\cdot\frac{1}{\max(1,\rho)},
\label{eq:graph}
\end{equation}
where $\rho$ is the spectral radius of the column-normalized matrix, so the fixed mixing matrix has spectral radius at most one.
A degree-preserving null is visualized in \cref{app:nulls}.

\paragraph{State and mixing.}
At stage $l\in\{1,\dots,4\}$ the state is $\Hb\in\R^{B\times N\times d_l\times h_l\times w_l}$: one $d_l$-dimensional feature field per cell type, with $d_l\in\{1,2,4,8\}$ at strides $\{2,4,8,16\}$.
Graph mixing routes signals along edges and applies a shared latent map $\mathbf{U}_l\in\R^{d_l\times d_l}$:
\begin{equation}
\mathcal{G}(\Hb)_{n}=\mathbf{U}_l\sum_{m=1}^{N}\hat W_{mn}\,\Hb_{m}.
\label{eq:mixing}
\end{equation}

\paragraph{Grouped spatial processing.}
The learned spatial convolutions act within a cell type: a depthwise $3{\times}3$ convolution followed by a $1{\times}1$ convolution grouped by type, and grouped stride-2 down-sampling between stages.
All fixed-topology variants share the same trainable weights (68k encoder parameters).
The graph is the only explicit linear operator that mixes values across types; the shared ON/OFF stem and GroupNorm also couple types, and we keep them fixed when the graph changes so that the comparison isolates the adjacency.

\paragraph{Recurrence.}
Each stage applies $R_l\in\{1,2,2,2\}$ residual updates with positive learned gates $\alpha,\beta,\gamma$ (softplus-parameterized):
\begin{equation}
\Hb^{r+1}=\phi\!\Big(\mathrm{GN}\big(\Hb^{r}+\alpha\,\mathcal{S}(\Hb^{r})+\beta\,\mathcal{G}(\Hb^{r})+\gamma\,\Hb^{\text{in}}\big)\Big),
\label{eq:recur}
\end{equation}
with $\phi$ the SiLU, $\mathcal{S}$ the per-type spatial operator and $\Hb^\text{in}$ the stage input.
Following the lamina's ON/OFF split, the stem converts each frame into $[\,(I{-}\bar I)_+,\,(\bar I{-}I)_+\,]$, where $\bar I$ is a $7{\times}7$ box mean.
In the fly only R1--R8 receive light; here the stem drives all 65 types directly and the $\gamma$ term re-injects the stage input at every step, which keeps optimization simple.

\paragraph{Temporal regimes.}
Frames are processed either \emph{independently} (each frame from the same initial state) or \emph{recurrently}, where the stage state is carried across frames as $\Hb^{0}_t=\Hb^{\text{in}}_t+\tau\,\Hb_{t-1}$ with a learned leak $\tau$.
The \emph{static} control processes $K$ identical unshifted frames with the same parameters and encoder evaluations.

\subsection{Connectome Response Forensics}
\label{sec:crf}
Let $\Hb^{(l)}_k$ be the stage-$l$ output for frame $k$.
Because frame $k$ was shifted by $\delta_k$ pixels, its features live on a grid shifted by $\delta_k/s_l$ cells; the inverse alignment $\A_k$ shifts them back by $-\delta_k/s_l$ (exact for integer ratios, separable linear interpolation otherwise, with replicate borders): $\tilde\Hb_k=\A_k(\Hb^{(l)}_k)$.
For a perfectly shift-equivariant encoder all $\tilde\Hb_k$ would coincide. Real strided encoders are not, and \crf summarizes the disagreement with six channel-wise maps:
\begin{align}
F_0&=\tilde\Hb_0, &
F_\mu&=\tfrac1K\textstyle\sum_k\tilde\Hb_k, &
F_{\sigma}&=\log\!\big(\tfrac1K\textstyle\sum_k(\tilde\Hb_k-F_\mu)^2+\epsilon\big),\nonumber\\
F_\Delta&=\tfrac{1}{K-1}\textstyle\sum_{k>0}|\tilde\Hb_k-\tilde\Hb_0|, &
F_{\max}&=\max_{k>0}|\tilde\Hb_k-\tilde\Hb_0|, &
F_\text{rec}&=\tfrac{1}{|\mathcal{C}|}\textstyle\sum_{(i,j)\in\mathcal{C}}|\tilde\Hb_j-\tilde\Hb_i|,\label{eq:crf}
\end{align}
with $F_\text{rec}=0$ when $\mathcal C$ is empty.
Here $\mathcal{C}$ pairs consecutive return-to-centre frames ($\delta_i=\delta_j=\mathbf{0}$, $j>i{+}1$); $F_\text{rec}$ is identically zero in the independent regime and measures hysteresis in the recurrent one.
The concatenation $[F_0,F_\mu,F_\sigma,F_\Delta,F_{\max},F_\text{rec}]$ is projected by $1{\times}1$ and $3{\times}3$ convolutions to the decoder width at each scale.
A scalar response map $r=\frac{1}{C}\sum_c F_{\Delta,c}$ is used for analysis and for an optional ranking loss.
The tuned variant used in the Protocol C improvement ladder keeps only $F_0$ and $F_\sigma$ (``canonical + log-variance'') with $K=5$.

\paragraph{What does \crf measure?}
The following result gives the representation a clear meaning (proof in \cref{app:proof}).
\begin{proposition}[Aligned response is decimated curvature]
\label{prop:curvature}
Let $z=h*x$ be a 1-D feature signal with a twice continuously differentiable extension, produced by a linear filter $h$ and sampled with stride $s\ge2$ as $y[n]=z[sn]$.
Probe with a one-pixel shift, $x_1[m]=x[m-1]$, and align by linear interpolation by $-1/s$ cells.
The aligned response error $e[n]=\tilde y_1[n]-y[n]$ satisfies
\begin{equation}
e[n]=\tfrac{s-1}{2}\,z''(\xi_n),\quad \xi_n\in(sn-1,\,sn+s-1),
\label{eq:curv}
\end{equation}
and for $s=2$ exactly $e[n]=\tfrac12\big(z[2n{+}1]-2z[2n]+z[2n{-}1]\big)$.
\end{proposition}
The aligned disagreement is thus a directional second difference of learned features, a quantity that blur, noise, resampling and compression all change.
In the full nonlinear encoder, activations and normalization add further terms, and natural edges also respond, so the decoder learns which response patterns signal inconsistent processing.
A recurrent state carried without alignment would add a displacement-dependent first-order term, which is why we also test independent frames.

\subsection{Full localizer}
\label{sec:full}
The fused model adds an RGB branch (ConvNeXt-T~\citep{liu2022convnext}, ImageNet-1k~\citep{deng2009imagenet} weights, stages projected and upsampled to strides 2--16) and a forensic-residual branch (30 fixed SRM kernels~\citep{fridrich2012rich}, a 6-filter Bayar constrained convolution~\citep{bayar2018constrained}, Sobel/Laplacian/local-variance channels).
At each scale $l$, branch features $F^b_l$ are projected to a common width and fused by spatial gates,
\begin{equation}
F_l=\mathrm{Conv}_{3\times3}\Big(\textstyle\sum_b \sigma\big(g_b(F^b_l)\big)\odot F^b_l\Big),
\label{eq:fusion}
\end{equation}
and an FPN/U-Net decoder~\citep{lin2017fpn,ronneberger2015unet} predicts mask and boundary logits at full resolution.
The gates are independent sigmoids, not normalized mixture weights.
An optional flow branch computes frozen RAFT-small~\citep{teed2020raft} flow between the image and a pseudo-clean reference produced by a masked-reconstruction U-Net trained only on authentic images, and encodes a 12-channel deformation descriptor (flow, magnitude, angle, divergence, curl, Jacobian, forward--backward consistency, warp residual) through a learned reliability gate.
For scene text, word boxes (ground truth or DBNet~\citep{liao2020dbnet}+PARSeq~\citep{bautista2022parseq}) are split into character slots.
ROI-pooled fused features plus mean and maximum pixel probability form tokens for a two-layer transformer with a neighbourhood-anomaly input $A_i=1-\frac{1}{|N_i|}\sum_{j\in N_i}\cos(z_i,z_j)$, $N_i=\{j:0<|i-j|\le2\}$, which outputs word and character scores.

\paragraph{Components added on broader data.}
The improvement ladder (\cref{sec:ladder}) adds three optional components.
A \emph{noise fingerprint} is a frozen 17-layer full-resolution network~\citep{cozzolino2020noiseprint} pretrained with InfoNCE~\citep{oord2018cpc} on authentic Protocol B training images only, with patches from the same randomly processed image as positives (later replaced by the released Noiseprint++ of TruFor).
\emph{Self-correlation} computes, at stride 16, the top-8 cosine similarities of each location outside a $5{\times}5$ neighbourhood (a copy--move cue).
\emph{Global self-attention} applies two pre-norm transformer layers (8 heads) to fused features at strides 8 and 16, with a per-channel LayerScale initialized at 0.1~\citep{touvron2021cait}.

\subsection{Objectives}
With valid-pixel mask $v$ (a four-pixel border and ignore labels removed) the loss is
\begin{equation}
\mathcal{L}=\mathcal{L}_\text{seg}+\lambda_b\mathcal{L}_\text{bnd}+\lambda_c\mathcal{L}_\text{img}+\lambda_a\mathcal{L}_\text{crf}+\lambda_r\mathcal{L}_\text{rank}
\big[+\lambda_w\mathcal{L}_\text{word}+\lambda_\chi\mathcal{L}_\text{char}\big],
\label{eq:loss}
\end{equation}
where $\mathcal{L}_\text{seg}$ combines BCE over valid pixels with soft Dice on images containing a valid positive mask, $\mathcal{L}_\text{bnd}$ is BCE on the morphological-gradient boundary, $\mathcal{L}_\text{img}$, $\mathcal{L}_\text{word}$ and $\mathcal{L}_\text{char}$ are focal losses~\citep{lin2017focal}, and $\mathcal{L}_\text{crf}$ is a BCE+Dice auxiliary head on the stride-8 \crf map.
The ranking term asks the normalized response inside the mask to exceed the outside by a margin $m$:
$\mathcal{L}_\text{rank}=\big[m-(\bar r_\text{in}-\bar r_\text{out})\big]_+$, with $\bar r$ the response normalized by its image mean and computed on full feature maps.
We use $(\lambda_b,\lambda_c,\lambda_a,\lambda_r,\lambda_w,\lambda_\chi)=(0.3,0.25,0.3,0.1,0.25,0.25)$ and $m{=}0.1$; probes set $\lambda_b=0$.
Where stated, a Lovász hinge~\citep{berman2018lovasz} with weight 0.5 is added to $\mathcal{L}_\text{seg}$.

\subsection{Topology controls}
\label{sec:controls}
Fixed graphs are normalized with \cref{eq:graph} and share the encoder of \cref{sec:encoder}.
\begin{itemize}
\item \emph{Degree-preserving}: directed double-edge swaps $(a{\to}b,c{\to}d)\mapsto(a{\to}d,c{\to}b)$~\citep{maslov2002specificity}, run separately on excitatory and inhibitory edges (10 swaps per edge). Every node's signed in- and out-degree is preserved exactly, and reciprocity drops from $0.46$ to $0.20$--$0.22$.
\item \emph{Edge-random}: $605$ edges placed uniformly with the biological weight and sign multisets.
\item \emph{Sign-} and \emph{weight-shuffled}: biological edge set with permuted signs or magnitudes.
\item \emph{Learned dense}: a free $N{\times}N$ matrix per stage ($+16.9$k parameters across four stages).
\item \emph{No graph}: graph mixers removed ($85$ fewer parameters).
\item \emph{Dense CNN}: ungrouped mixing with $N{=}11$ channels per stage, matching the encoder's parameter count (64k vs.\ 68k).
\end{itemize}
Stochastic nulls use a different realization per training seed. Construction details are in \cref{app:nulls}.

\subsection{Statistical protocol}
\label{sec:stats}
With $R$ runs per configuration and per-image scores $x_{r,i}$ on a common test set, we resample runs and then images,
\begin{equation}
\Delta^{*}=\tfrac{1}{R_A|J|}\textstyle\sum_{r\in\mathcal{R}^*_A}\sum_{i\in J}x^{A}_{r,i}-\tfrac{1}{R_B|J|}\sum_{r\in\mathcal{R}^*_B}\sum_{i\in J}x^{B}_{r,i},
\label{eq:boot}
\end{equation}
where $\mathcal{R}^*$ and $J$ are bootstrap draws of runs and paired examples, using 4,000 draws~\citep{efron1994bootstrap}.
Synthetic examples sharing a source image are resampled together across families.
For real datasets, images are paired by sample ID and resampled within each dataset before equal-weight averaging.
We report 95\% percentile intervals and a two-sided bootstrap tail probability, with Holm correction~\citep{holm1979simple} within each family of comparisons (\cref{app:eval}).
Single-run configurations are reported descriptively, and tables give mean $\pm$ sample standard deviation over runs.

\section{Experimental setup}
\label{sec:setup}
We use four protocols of increasing realism (\cref{tab:protocols}); datasets and splits are detailed in \cref{app:data}.

\begin{table}[!htbp]
\centering\small
\begin{tabular}{@{}l p{4.0cm} p{4.6cm} l@{}}
\toprule
Protocol & Training data & Test data & Used in \\
\midrule
A: synthetic families & Splice, copy--move, inpaint on CASIA\,v2 bases, $256^2$ & Five held-out families on 200 IMD2020 backgrounds & \cref{sec:topology,sec:dynamics,sec:followup} \\
CASIA & CASIA\,v2 (source-grouped split), $384^2$ & CASIA\,v1$^\dagger$, Columbia, Coverage, IMD2020, CocoGlide & \cref{sec:cross} \\
B & CASIA\,v2, FantasticReality, IMD2020, tampCOCO, compRAISE, $384^2$ & 13--14 masked datasets & \cref{sec:protb} \\
C & Protocol B sources $+$ MIML, DEFACTO, SD-inpaint, TGIF, RTM training splits, $512^2$ & 8 held-out $+$ 5 seen-generator sets & \cref{sec:ladder,sec:external,sec:fulldata} \\
\bottomrule
\end{tabular}
\caption{Evaluation protocols. $^\dagger$CASIA\,v1 shares source photographs with CASIA\,v2 and is never counted as out-of-distribution.}
\label{tab:protocols}
\end{table}

\paragraph{Held-out-family protocol (Protocol A).}
We synthesize paired local edits on authentic photographs.
Training bases come from CASIA\,v2~\citep{dong2013casia}; test backgrounds are the first 200 of 414 authentic IMD2020 images~\citep{novozamsky2020imd2020}, so test images also come from a new source.
Models train on splicing, copy--move and Telea/Navier--Stokes inpainting, and are tested on five families they never see: local resampling, Gaussian blur, noise, JPEG recompression and rendered text.
Each family has 200 fixed test examples shared by all models; masks cover 1--15\% of a $256^2$ crop (definitions in \cref{app:families}).
The rendered-text family of the reported five-family scores was drawn with swapped red and blue channels, so its glyphs do not exactly match the background. We keep these scores for consistency across models; on corrected text edits the independent probe scores $0.585$ instead of $\IndependentFone$, and on the four unaffected families its gain over the static control is $+0.441$ $[0.374, 0.508]$ (\cref{app:families}).

\paragraph{Real benchmarks.}
Under the CASIA protocol the full localizer trains on CASIA\,v2 (source-grouped 11,715/888 split) and is tested without fine-tuning on Columbia~\citep{hsu2006columbia}, Coverage~\citep{wen2016coverage}, IMD2020 and CocoGlide~\citep{guillaro2023trufor}; CASIA\,v1 is reported separately.
Protocol B follows the CAT-Net training mixture~\citep{kwon2022catnet} and tests on up to 14 masked datasets.
Protocol C adds MIML~\citep{qu2024miml}, DEFACTO~\citep{mahfoudi2019defacto} and the official training splits of SD-inpaint, RTM and two TGIF subsets.
Its eight \emph{held-out} test sets (Columbia, Coverage, CocoGlide, So-Fake-OOD, TGIF SDXL-FR, AutoSplice, KORUS, NIST16~\citep{guan2019mfc}) come from generators or sources outside training, with one known overlap: $185$ of the $512$ CocoGlide source photographs also have TGIF edits in training (\cref{app:leaks}). Five \emph{seen-generator} sets (SD-inpaint, RTM, three TGIF subsets) are image-disjoint but share a generator with training.
Scene-text models train on eight OSTF generators~\citep{qu2025ostf} and are tested on the ninth.

\paragraph{Metrics and training.}
Pixel $F_1$ is averaged over manipulated images at threshold 0.5 (each scene-text model uses the threshold chosen on its own validation split, 0.15--0.90; a fixed 0.5 gives 0.767 instead of $\OstfSTOne$), without flipping masks to their complement or tuning thresholds per image or on test data; this is stricter than protocols that do either.
We also report pixel AUC, maximum-pixel image AUC and pixel AP (formal definitions in \cref{app:metrics}).
Probes train for 6k iterations (batch 16, $256^2$, AdamW~\citep{loshchilov2019adamw} lr $10^{-3}$) and CASIA full models for 15k (batch 8, $384^2$, lr $2\cdot10^{-5}$ backbone, $2\cdot10^{-4}$ new modules), both with cosine decay, weight decay 0.05, EMA 0.999 and bf16; Protocol B runs train for 24k iterations and Protocol C runs for 60k at $512^2$ (\cref{app:hparams}).
Evaluation runs at native resolution with 1024-pixel tiles blended in logit space; checkpoints are selected on validation data only.

\section{Results on controlled synthetic families}
\label{sec:synthetic}

\subsection{Does measured wiring matter?}
\label{sec:topology}
\begin{figure}[!htbp]
\centering
\begin{minipage}[b]{0.48\textwidth}\centering
\includegraphics[width=\textwidth]{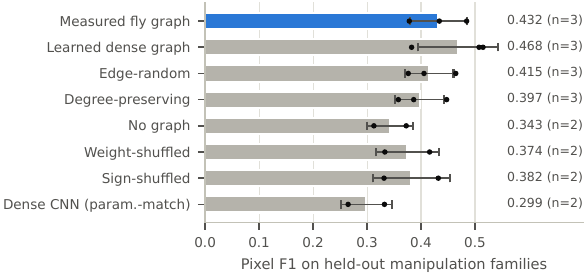}
\end{minipage}\hfill
\begin{minipage}[b]{0.48\textwidth}\centering
\includegraphics[width=\textwidth]{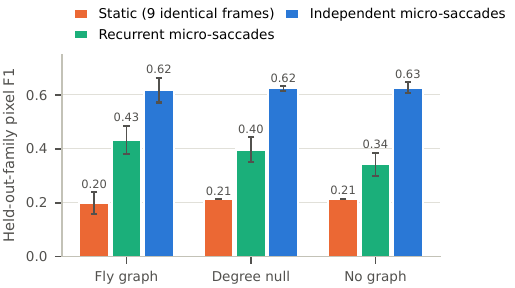}
\end{minipage}
\caption{\textbf{Left: topology controls.} Held-out-family pixel $F_1$ of recurrent graph controls (dots: runs; bars: mean$\pm$sample std); fixed-topology variants match parameters. \textbf{Right: probing regimes across graphs.} Measured/degree-null/graph-free run counts are 2/1/1 (static), 3/3/2 (recurrent) and 3/3/2 (independent). Independent probing reaches about 0.62 with every graph.}
\label{fig:topology}
\label{fig:dynamics}
\end{figure}

Graph mixing helps the recurrent encoder substantially.
Removing it drops held-out-family $F_1$ from $\RecurrentFone$ to $0.343$, and a parameter-matched dense CNN reaches only $0.299$ (Holm-adjusted $p=\NoGraphPHolm$ and $p=\DenseCNNPHolm$; \cref{tab:topology}).
The exact wiring matters much less.
The measured graph is $+0.035$ above a degree-preserving null (95\% CI $\DegreeCI$) and $+0.017$ above an edge-random graph, a learned dense graph reaches $0.468$, and none of these differences is significant after correction (\cref{tab:topology,fig:topology}).
Signed mixing between cell types is therefore the useful structural ingredient, and the encoder works with any reasonable graph that provides it.
With independent frames even a graph-free encoder matches it (\cref{sec:dynamics}). Full scores, including seen families and pixel AUC, are in \cref{tab:topologyfull}.

\begin{table}[!htbp]
\centering\small
\fittable{0.8\textwidth}{\begin{tabular}{@{}l c c c c@{}}
\toprule
Graph & $n$ & Held-out F1 & $\Delta$ & $p_\mathrm{Holm}$ \\
\midrule
Measured & 3 & 0.432{\scriptsize$\pm$0.053} & -- & -- \\
Degree null & 3 & 0.397{\scriptsize$\pm$0.046} & $-0.035$ & 1.000 \\
Edge-random & 3 & 0.415{\scriptsize$\pm$0.045} & $-0.017$ & 1.000 \\
Sign-shuffled & 2 & 0.382{\scriptsize$\pm$0.071} & $-0.050$ & 1.000 \\
Weight-shuffled & 2 & 0.374{\scriptsize$\pm$0.059} & $-0.058$ & 0.735 \\
Learned dense & 3 & 0.468{\scriptsize$\pm$0.074} & $+0.036$ & 1.000 \\
No graph & 2 & 0.343{\scriptsize$\pm$0.042} & $-0.090$ & 0.021 \\
Dense CNN & 2 & 0.299{\scriptsize$\pm$0.048} & $-0.134$ & 0.003 \\
\bottomrule
\end{tabular}}
\caption{\textbf{Recurrent topology controls.} Fixed-adjacency variants match parameters; learned dense adds 16.9k and graph-free removes 85. $\Delta$: variant minus measured graph. Full scores in \cref{tab:topologyfull}.}
\label{tab:topology}
\end{table}

\subsection{Probing is the key ingredient}
\label{sec:dynamics}
Nine identical frames give $\StaticFone$ held-out $F_1$, recurrent translations $\RecurrentFone$ and independent translations $\IndependentFone$ (\cref{tab:dynamics,fig:dynamics}).
The gain of independent probing over the matched static probe is $+\DynamicsDelta$ (95\% source-cluster bootstrap CI $\DynamicsCI$).
Both models have the same parameters and the same number of encoder evaluations, so the difference comes only from moving the image.
The gap between seen and held-out families shrinks from $0.364$ to $0.234$, and maximum-pixel image AUC rises from $0.61$ to $0.90$.
With independent frames, a degree-preserving null and a graph-free encoder reach $\DegreeIndependentFone$ and $\NoGraphIndependentFone$.

The benefit is not tied to the connectome encoder either: with an ImageNet ResNet-18~\citep{he2016resnet} as the frame encoder, independent frames raise $F_1$ on four held-out families from $\RnStaHO$ to $\RnIndHO$ ($\RnIndStaHODelta$, 95\% CI $\RnIndStaHOCI$; three runs each; \cref{tab:resnetprobe}), with seen-family and real-image scores unchanged.
Probing therefore also helps a standard pretrained encoder generalize to unseen editing operations (absolute scores are not comparable with the five-family numbers above).

\begin{figure}[!htbp]
\centering
\includegraphics[width=0.95\textwidth]{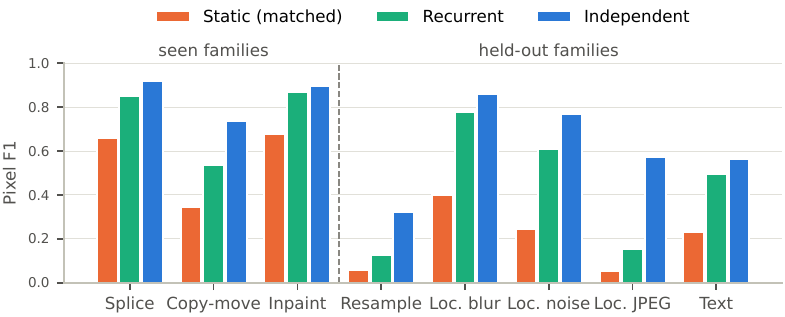}
\caption{\textbf{Per-family pixel $F_1$} of the measured-graph probe under static, recurrent and independent regimes. Static and independent probes match parameters and nine encoder evaluations. Gains concentrate on held-out signal-level edits, consistent with the curvature interpretation of \cref{prop:curvature}.}
\label{fig:families}
\end{figure}

\begin{figure}[!htbp]
\centering
\setlength{\tabcolsep}{1pt}\renewcommand{\arraystretch}{0}%
\newcommand{\qimg}[1]{\includegraphics[width=0.163\textwidth]{fig/qual/#1}}%
\begin{tabular}{@{}cccccc@{}}
{\footnotesize Image} & {\footnotesize Ground truth} & {\footnotesize SRM $|r|$} & {\footnotesize Static act.\ ($F_0$)} & {\footnotesize \crf log-var ($F_\sigma$)} & {\footnotesize Prediction} \\[3pt]
\qimg{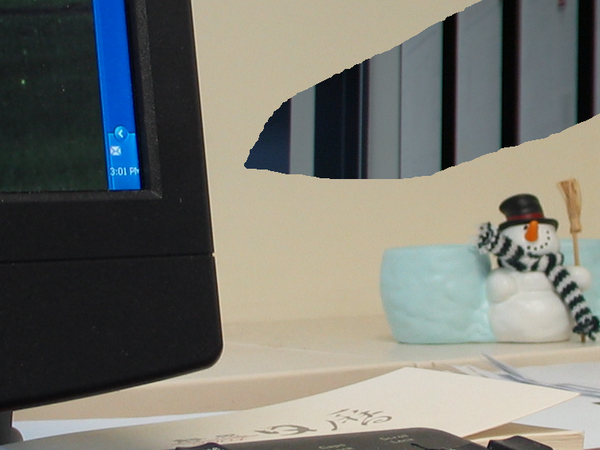} & \qimg{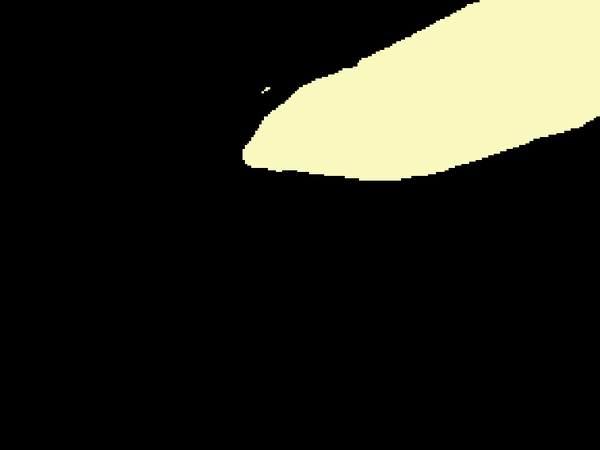} & \qimg{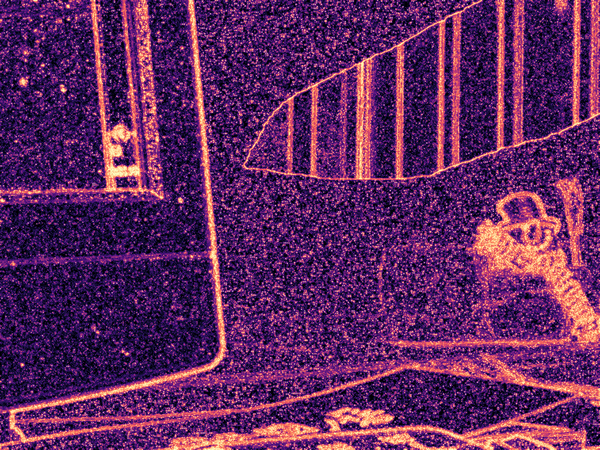} & \qimg{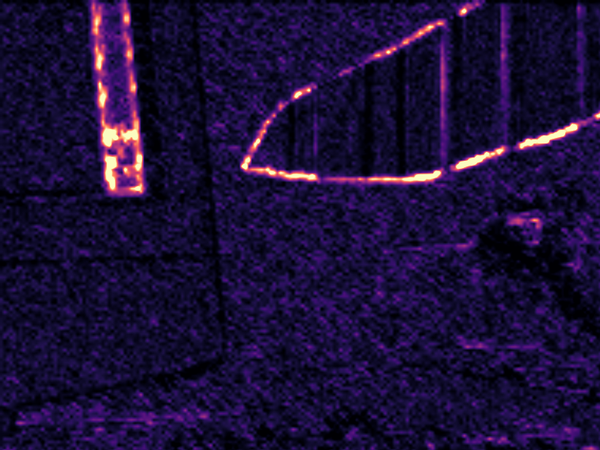} & \qimg{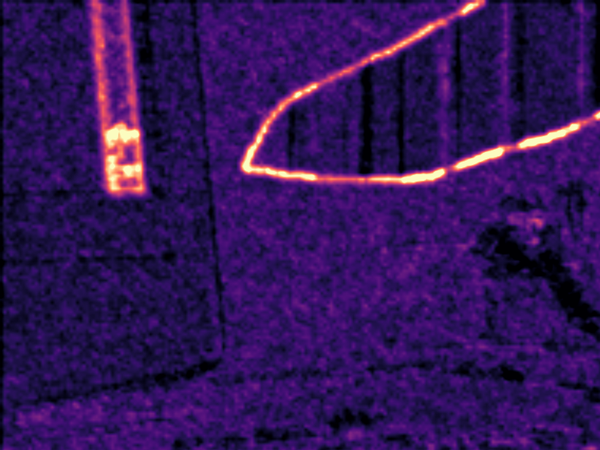} & \qimg{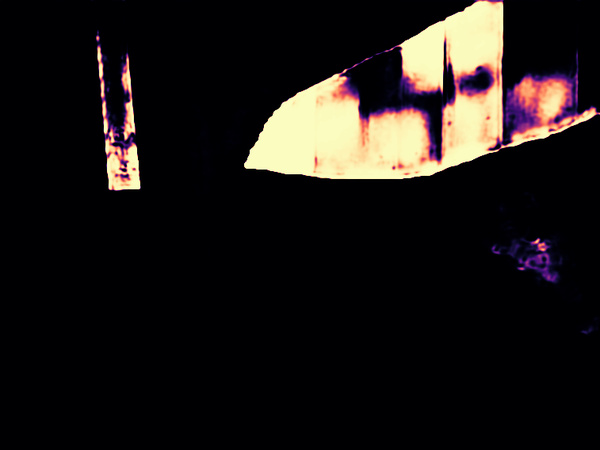} \\[2pt]
\qimg{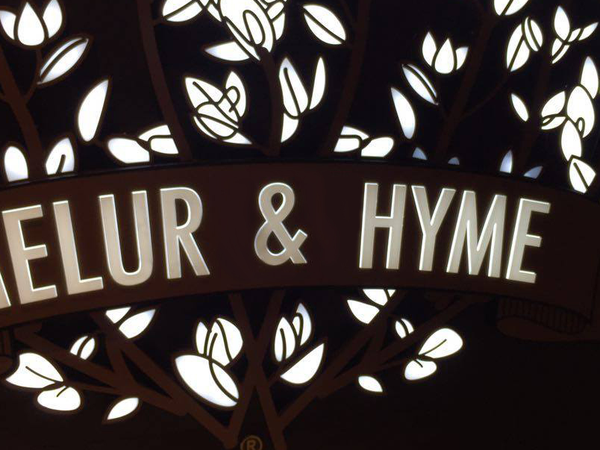} & \qimg{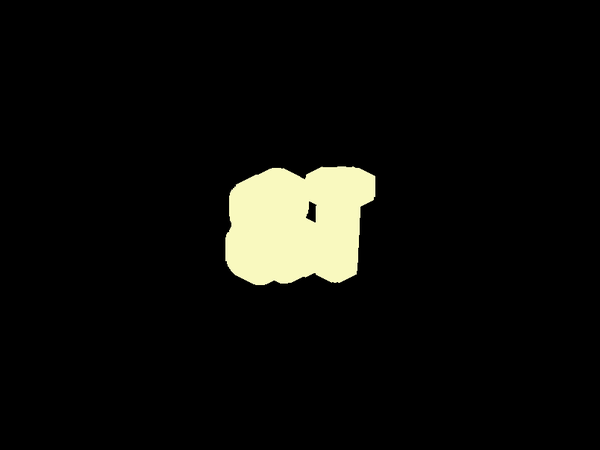} & \qimg{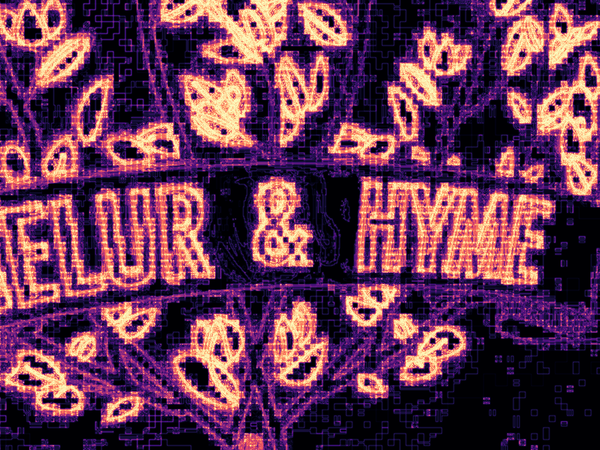} & \qimg{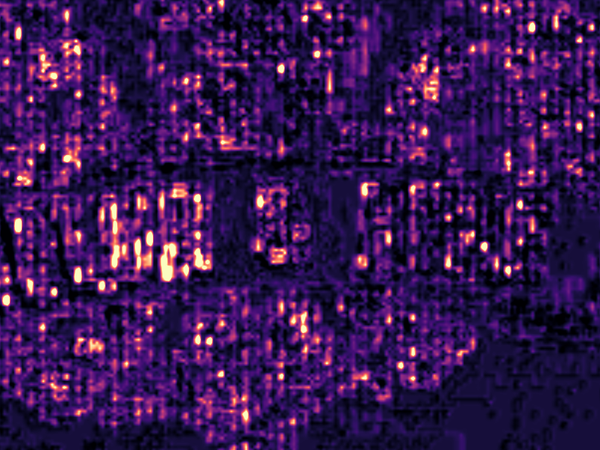} & \qimg{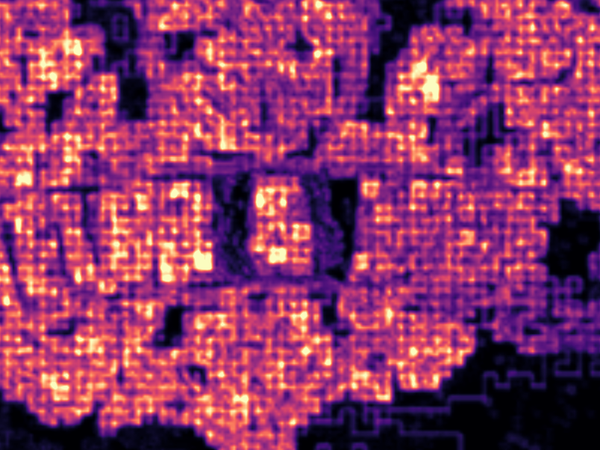} & \qimg{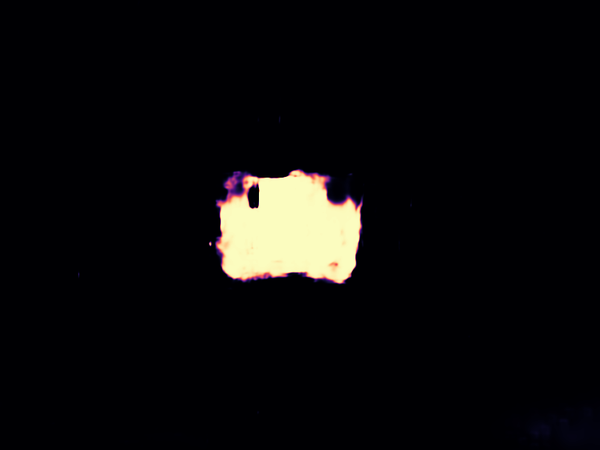} \\
\end{tabular}
\caption{\textbf{What the response sees.} Independent probe trained only on synthetic families, on a Columbia splice (top) and a TextSleuth~\citep{pandey2024textsleuth} edit deleting the ``T'' of ``THYME'' (bottom; crop around the edit). Static act.: canonical activation; per-panel colour scales. The log-variance traces the splice boundary, and the probe finds the deleted letter without ever seeing a text edit (pixel $F_1$ 0.719, 0.845).}
\label{fig:qualitative}
\end{figure}

The largest gains appear on local blur, noise and JPEG (\cref{fig:families}), the edits that change local curvature most, which matches \cref{prop:curvature}.
Randomizing the recurrent frame order or removing the return-to-centre frames lowers the score (single runs, \cref{tab:ablation}).
\Cref{fig:qualitative} shows what the response sees: the log-variance map traces a splice boundary, and a probe trained only on synthetic photographic edits finds a deleted letter in a real text edit.

\begin{table}[!htbp]
\centering\small
\fittable{0.8\textwidth}{\begin{tabular}{@{}l c c c c@{}}
\toprule
Regime & $K$ & $n$ & Held-out F1 & Img. AUC \\
\midrule
Single frame & 1 & 3 & 0.229{\scriptsize$\pm$0.030} & 0.637 \\
Static nine & 9 & 2 & 0.199{\scriptsize$\pm$0.040} & 0.613 \\
Recurrent & 9 & 3 & 0.432{\scriptsize$\pm$0.053} & 0.784 \\
Recurrent, shuffled & 9 & 1 & 0.373 & 0.734 \\
Recurrent, random seq. & 9 & 1 & 0.353 & 0.738 \\
Independent, measured & 9 & 3 & 0.617{\scriptsize$\pm$0.045} & 0.897 \\
Independent, degree null & 9 & 3 & 0.624{\scriptsize$\pm$0.008} & 0.898 \\
Independent, no graph & 9 & 2 & 0.627{\scriptsize$\pm$0.019} & 0.908 \\
\bottomrule
\end{tabular}}
\caption{\textbf{Probing regimes.} Nine identical frames and nine independent translated frames share parameters and encoder evaluations. Full results in \cref{tab:dynamicsfull}.}
\label{tab:dynamics}
\end{table}

\subsection{Shorter probes and response statistics}
\label{sec:followup}
Fewer frames suffice.
Canonical/$\pm x$/$\pm y$ probing with five frames reaches $\KfiveFone$ and three frames reach $\KthreeFone$ ($n=2$ each), against $\IndependentFone$ for nine ($n=3$); five frames need $5/9$ of the encoder evaluations (\cref{tab:followup}).
One-pixel integer shifts score highest of the probes we tried: two-pixel shifts give $\AmplitudeTwoFone$, half-pixel bicubic and Fourier shifts $\BicubicFone$ and $\FourierFone$ ($n=1$).
Among the statistics, canonical features plus log-variance look most promising ($\CanonicalVarianceFone$, single run, smaller head), and this compact five-frame configuration is the one we carry to the Protocol C ladder; canonical plus mean absolute response gives $\CanonicalDeltaFone$.
Learned shift sensitivity matters: a frozen random encoder scores $\FrozenFone$ and anti-aliased downsampling $\AntialiasFone$ ($n=2$ each), so the encoder has to learn which shifts to respond to.
A frozen pretrained FlyVis network probed linearly separates edited from clean patches only weakly (\cref{app:additional}), which is why we train the encoder end to end and probe it actively.

\section{Results on real benchmarks}
\label{sec:real}

\subsection{CASIA protocol}
\label{sec:cross}
On the small CASIA-only protocol, the response model reaches $\FullIndependentFone$ OOD $F_1$ against $\BaselineFone$ for RGB+residual (\cref{tab:crossdataset}; $\FullDelta$, 95\% CI $\FullCI$).
The two are within noise here, and pushing the fusion to use the response branch more (branch dropout, late fusion, a gate floor; \cref{app:fusion}) does not separate them.
On this small protocol RGB semantics and residual filters already provide strong cues; more data and a stronger backbone change the picture.

\begin{table}[!htbp]
\centering\small\setlength{\tabcolsep}{4pt}
\fittable{\textwidth}{\begin{tabular}{@{}l c ccccc c@{}}
\toprule
Model (train: CASIA v2) & $n$ & CASIA v1$^\dagger$ & Columbia & Coverage & IMD2020 & CocoGlide & OOD avg. \\
\midrule
RGB + Residual (baseline) & 3 & 0.407{\scriptsize$\pm$0.004} & 0.574{\scriptsize$\pm$0.053} & 0.378{\scriptsize$\pm$0.028} & 0.430{\scriptsize$\pm$0.007} & 0.359{\scriptsize$\pm$0.025} & 0.435{\scriptsize$\pm$0.016} \\
+ CRF, recurrent, fly graph & 3 & 0.405{\scriptsize$\pm$0.014} & 0.551{\scriptsize$\pm$0.033} & 0.385{\scriptsize$\pm$0.022} & 0.433{\scriptsize$\pm$0.010} & 0.358{\scriptsize$\pm$0.018} & 0.432{\scriptsize$\pm$0.019} \\
+ CRF, recurrent, degree null & 2 & \textbf{0.421{\scriptsize$\pm$0.003}} & 0.564{\scriptsize$\pm$0.017} & 0.388{\scriptsize$\pm$0.054} & 0.424{\scriptsize$\pm$0.014} & 0.368{\scriptsize$\pm$0.048} & 0.436{\scriptsize$\pm$0.033} \\
+ CRF, static (no micro-saccades) & 3 & 0.400{\scriptsize$\pm$0.005} & 0.572{\scriptsize$\pm$0.025} & 0.378{\scriptsize$\pm$0.059} & 0.431{\scriptsize$\pm$0.012} & 0.348{\scriptsize$\pm$0.023} & 0.432{\scriptsize$\pm$0.028} \\
+ CRF, independent micro-saccades & 3 & 0.403{\scriptsize$\pm$0.006} & \textbf{0.596{\scriptsize$\pm$0.039}} & 0.392{\scriptsize$\pm$0.028} & 0.428{\scriptsize$\pm$0.001} & 0.352{\scriptsize$\pm$0.023} & 0.442{\scriptsize$\pm$0.020} \\
+ CRF + reference flow & 1 & 0.401 & 0.550 & \textbf{0.437} & \textbf{0.443} & \textbf{0.373} & \textbf{0.451} \\
+ CRF + micro-saccade flow & 1 & 0.391 & 0.532 & 0.378 & 0.442 & 0.357 & 0.427 \\
\bottomrule
\end{tabular}}
\caption{\textbf{Cross-dataset pixel $F_1$}, CASIA\,v2 training. The OOD average weights four datasets equally and excludes CASIA\,v1$^\dagger$. Bold: largest mean; flow rows are single runs.}
\label{tab:crossdataset}
\end{table}

\subsection{Broader training data: Protocol B}
\label{sec:protb}
We train on CASIA\,v2, FantasticReality, IMD2020, tampCOCO and compRAISE and test on $\PBVarDatasets$ masked datasets, applying every change to an RGB+Res and a three-frame \crf model (three runs each), so no gain is credited to the response branch alone.
A Lovász loss~\citep{berman2018lovasz} gives a significant gain in both, $\LovRGBDelta$ $\LovRGBCI$ without and a larger $\LovCRFDelta$ $\LovCRFCI$ with the response branch.
Attention variants, DINOv2~\citep{oquab2024dinov2}, a mask-aware image head and hard negatives were also tested and did not improve the macro mean (\cref{app:pbvariants}).
In our first Protocol B comparison the \crf model is $\ProtocolBDelta$ $\ProtocolBCI$ above RGB+residual over 13 datasets; the interval just includes zero and, with the corrected optimizer, the two are within 0.003, so this comparison shows neither a gain nor equivalence (\cref{app:protb}).

\subsection{Protocol C improvement ladder}
\label{sec:ladder}
A cumulative ladder (\cref{tab:ladder}) trains on all sources at $512^2$ for 60k iterations, two runs per step, and tests on the eight held-out sets.
Each step is named by what it adds: post-processing augmentation (+Aug.), the diverse Protocol C sources (+Data), a frozen noise fingerprint (+Noise), self-correlation and global attention (+Attn.), a PVT-v2-B3 backbone~\citep{wang2022pvtv2} (+PVT) and the five-frame \crf branch (+CRF); full details are in \cref{app:ladder}.
Data diversity gives the largest step ($\LadderThreeDelta$, 95\% CI $\LadderThreeCI$) and PVT-v2-B3 adds $\LadderSixDelta$.
Post-processing augmentation lowers clean $F_1$ ($\LadderTwoDelta$); its robustness benefit was not measured.
After an implementation audit corrected a sampler and a positional-encoding issue (\cref{app:audit}), we retrained the last two steps, four runs each. Adding the \crf branch to this strongest mixture-trained model then gives $\AuditCRFFixDelta$ $\AuditCRFFixCI$ held-out $F_1$ and a consistent $\AuditCRFFixSeenDelta$ $\AuditCRFFixSeenCI$ on seen generators.
With crop-level labels and the frozen Noiseprint++ fingerprint of TruFor, our mixture-trained model reaches $\ExtNppHO$ held-out $F_1$ (\cref{app:ladderext}).

\begin{table}[!htbp]
\centering\small
\fittable{0.9\textwidth}{\begin{tabular}{@{}l c c c@{}}
\toprule
Model & Held-out F1 & $\Delta$ [95\% CI] & Seen-gen. \\
\midrule
RGB+Res baseline, 512 px & 0.389{\scriptsize$\pm$0.009} & -- & 0.175 \\
+ post-proc.\ aug. & 0.338{\scriptsize$\pm$0.005} & $-0.051$ {\scriptsize[-0.065, -0.036]} & 0.107 \\
+ diverse data & 0.524{\scriptsize$\pm$0.003} & $+0.186$ {\scriptsize[+0.173, +0.200]} & 0.509 \\
+ noise fingerprint & 0.518{\scriptsize$\pm$0.007} & $-0.006$ {\scriptsize[-0.015, +0.004]} & 0.512 \\
+ self-corr./attn. & 0.511{\scriptsize$\pm$0.003} & $-0.007$ {\scriptsize[-0.017, +0.002]} & 0.508 \\
PVT-v2-B3 & 0.535{\scriptsize$\pm$0.000} & $+0.023$ {\scriptsize[+0.012, +0.035]} & 0.496 \\
+ CRF ($K{=}5$) & 0.537{\scriptsize$\pm$0.004} & $+0.002$ {\scriptsize[-0.005, +0.009]} & 0.504 \\
\midrule
+PVT, ens.\ + TTA & 0.538 & $+0.003$ {\scriptsize[-0.001, +0.007]} & 0.499 \\
+CRF, ens.\ + TTA & 0.537 & $-0.000$ {\scriptsize[-0.006, +0.007]} & 0.508 \\
\bottomrule
\end{tabular}}
\caption{\textbf{Protocol C ladder}, cumulative steps, two runs each. Held-out: eight sets with unseen generators (CocoGlide source overlap: \cref{app:leaks}); seen-gen.: five image-disjoint sets of training generators. $\Delta$: paired bootstrap versus the previous row. The +CRF row predates the audit; with both steps retrained after it the \crf step is $\AuditCRFFixDelta$ held-out and $\AuditCRFFixSeenDelta$ seen (text).}
\label{tab:ladder}
\end{table}

\subsection{Comparison with leading localizers}
\label{sec:external}
We score the official TruFor~\citep{guillaro2023trufor}, IML-ViT~\citep{ma2023imlvit}, Mesorch~\citep{zhu2025mesorch} and SparseViT~\citep{su2025sparsevit} checkpoints with our evaluator and each model's own test resizing (\cref{tab:baselines}).
On the Protocol B sources (the CAT-Net mixture of the released checkpoints) our model reaches $\ExtOursBHO$, level with IML-ViT ($\ExtIMLViTHO$) and above Mesorch and SparseViT; TruFor reaches $\ExtTruForHO$.
To compare architectures on equal footing, we retrain TruFor and IML-ViT on our Protocol C data with our pipeline (\cref{app:retrained}).
Retrained TruFor reaches $\RetTruForHO$, level with our ConvNeXt data-step model ($\RetTruForOursThreeDelta$, $\RetTruForOursThreeCI$), and our mixture-trained model exceeds it by $\SotaNppDelta$ $\SotaNppCI$ held-out $F_1$, winning on $\AllHONppWinsTruFor$ of $\AllHOCount$ sets; retrained IML-ViT reaches $\RetIMLViTHO$.
TruFor keeps the higher pixel AP ($\SotaTruForAP$ vs.\ $\SotaNppAP$), so our $F_1$ lead reflects a stronger operating point at threshold 0.5 rather than better pixel ranking.
Our model shares TruFor's frozen Noiseprint++; without it, it reaches $\ExtLblHO$, still above retrained TruFor.

\begin{table}[!htbp]
\centering\small
\setlength{\tabcolsep}{4pt}\fittable{0.85\textwidth}{\begin{tabular}{@{}l l c c c@{}}
\toprule
Model & Data & Held-out & $\Delta$ vs.\ TruFor & Seen-gen. \\
\midrule
TruFor & Prot.\,B & 0.449 & -- & 0.399 \\
IML-ViT & Prot.\,B & 0.420 & $-0.029$ & 0.148 \\
Mesorch & Prot.\,B & 0.379 & $-0.070$ & 0.104 \\
SparseViT & Prot.\,B & 0.359 & $-0.090$ & 0.090 \\
\midrule
Ours RGB+Res & Prot.\,B & 0.396 & $-0.053$ & 0.174 \\
Ours + CRF + Lovász & Prot.\,B & 0.421 & $-0.028$ & 0.200 \\
Ours, ladder +CRF & Prot.\,C & 0.537 & $+0.088$ & 0.504 \\
\bottomrule
\end{tabular}}
\caption{\textbf{Released localizers under our evaluator}, pixel $F_1$. Test groups as in \cref{tab:ladder}, unseen by all checkpoints; released ones use the CAT-Net mixture behind Protocol B. $\Delta$: paired bootstrap; our per-image $F_1$ is stricter than some published protocols (\cref{app:external}).}
\label{tab:baselines}
\end{table}

\subsection{Training on every image}
\label{sec:fulldata}
The 480k-crop sampler covers about a quarter of the 1.2M Protocol C images; two epochs over every image (\cref{tab:best}) raise held-out $F_1$ from $\ScaleMixHO$ to $\ScaleFullHO$ ($\ScaleDelta$, 95\% CI $\ScaleCI$), with the two runs at $\FullSeedMin$ and $\FullSeedMax$.
The gain is broad: $F_1$ rises on $\FullWinsMix$/$\AllHOCount$ held-out sets and AP on $\FullWinsMixAP$; seen-generator $F_1$ goes from $\ScaleMixSeen$ to $\ScaleFullSeen$ and image AUC from $\ScaleMixAUC$ to $\ScaleFullAUC$, with authentic false positives nearly unchanged ($\ScaleMixFPR\to\FdOursHOFPR$).

TruFor retrained the same way (two epochs over every image, same schedule) reaches $\FdTruforHOFone$, and our model stays ahead by $\FdOursVsTruforHODelta$ $\FdOursVsTruforHOCI$ held-out and $\FdOursVsTruforSeenDelta$ $\FdOursVsTruforSeenCI$ seen, with higher $F_1$ on $\FdOursWinsTrufor$ of $\AllHOCount$ held-out sets (\cref{tab:fullcontrols}).
The equal-data comparison therefore confirms the lead found at an equal sampling budget.
TruFor keeps a slightly higher held-out pixel AP ($\FdTruforHOPixAP$ vs.\ $\FdOursHOPixAP$) and fewer false-positive pixels on authentic images ($\FdTruforHOFPR$ vs.\ $\FdOursHOFPR$).
Removing the \crf branch from the every-image model gives $\FdNoCrfHOFone$ held-out; the branch adds $\FdOursVsNoCrfHODelta$ $\FdOursVsNoCrfHOCI$, the same size as in the ladder, not resolved with two runs.
Per-dataset scores are in \cref{tab:fulldatads}, and every model on every test set in \cref{app:all}.

\begin{table}[!htbp]
\centering\small
\setlength{\tabcolsep}{3pt}\fittable{0.85\textwidth}{\begin{tabular}{@{}l c c c c c c@{}}
\toprule
Model, training images & Held-out & $\Delta$ [95\% CI] & Wins & Seen & AP & AUC \\
\midrule
TruFor, mixture & 0.523 & -- & -- & 0.555 & 0.734 & 0.833 \\
Ours, mixture & 0.573 & $+0.050$ [+0.037, +0.063] & 5/8 & 0.558 & 0.693 & 0.851 \\
\midrule
TruFor, every image & 0.536 & -- & -- & 0.568 & 0.729 & 0.823 \\
Ours, every image & 0.607 & $+0.071$ [+0.060, +0.083] & 6/8 & 0.594 & 0.719 & 0.864 \\
\bottomrule
\end{tabular}}
\caption{\textbf{Ours vs.\ TruFor retrained on Protocol C}, two runs each: pixel $F_1$ (held-out, seen-gen.), held-out pixel AP, image AUC. Mixture: 480k crops; every image: 2 epochs over 1.2M. $\Delta$, wins: vs.\ TruFor trained alike.}
\label{tab:best}
\end{table}

\begin{table}[!htbp]
\centering\small
\fittable{\textwidth}{\begin{tabular}{@{}l c c c c c c c c l@{}}
\toprule
 & & \multicolumn{5}{c}{Held-out generators} & \multicolumn{2}{c}{Seen generators} & \\ \cmidrule(lr){3-7}\cmidrule(lr){8-9}
Model (every Protocol C image) & Runs & Pixel F1 & Pixel AP & Pixel AUC & Image AUC & Auth.\ FPR & Pixel F1 & Pixel AUC & Ours $-$ model, held-out F1 \\
\midrule
Ours & 2 & 0.607 & 0.719 & 0.897 & 0.864 & 0.036 & 0.594 & 0.919 & -- \\
Ours without the CRF branch & 2 & 0.601 & 0.720 & 0.896 & 0.871 & 0.036 & 0.590 & 0.921 & $+0.006$ [-0.006, +0.019] \\
TruFor (retrained) & 2 & 0.536 & 0.729 & 0.891 & 0.823 & 0.012 & 0.568 & 0.900 & $+0.071$ [+0.060, +0.083] \\
\bottomrule
\end{tabular}}
\caption{\textbf{Controls on every Protocol C image}: no \crf branch and TruFor, same two-epoch schedule, two runs each; held-out (8 sets) and seen-generator (5 sets) means. $\Delta$: ours minus the row, paired bootstrap 95\% CI.}
\label{tab:fullcontrols}
\end{table}

\subsection{Scene text and real text edits}
\label{sec:text}
Initialized from the \crf checkpoint, the text model matches RGB+Res in word $F_1$ on held-out SRNet and UDiffText ($0.920$/$0.863$ vs.\ $0.919$/$0.861$) and trails on AnyText ($0.612$ vs.\ $0.652$; single runs, ground-truth boxes).
A full leave-one-generator-out grid over all nine OSTF generators, two seeds each, reaches mean word $F_1$ $\TextZeroWordFone$ with supplied boxes and up to $\TextThreeRegionFone$ with boxes from a text-region network (\cref{app:text}).
Scored on its pixel heatmap alone, without word boxes, the scene-text model reaches $F_1$ $\OstfSTOne$ (AP $\OstfSTOneAP$) on the generator it never saw; among models not trained on text, ours has the higher $F_1$ ($\OstfNpp$ vs.\ $\OstfTruFor$ for retrained TruFor).

\begin{figure}[!htbp]
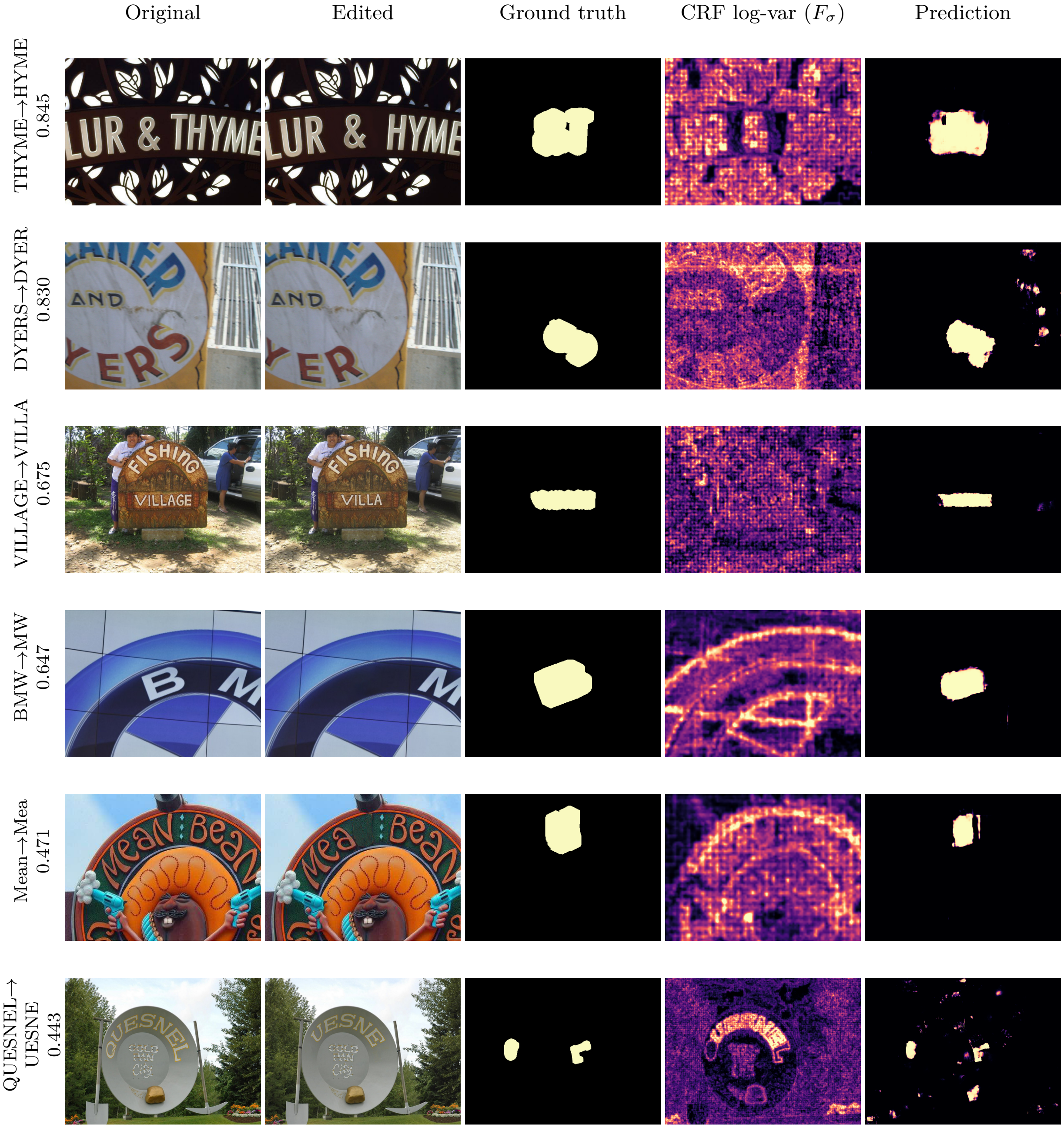

\centering
\setlength{\tabcolsep}{1pt}\renewcommand{\arraystretch}{0}%
\newcommand{\timg}[2]{\includegraphics[width=0.18\textwidth,height=0.135\textwidth]{fig/textsleuth/#1_#2}}%
\newcommand{\trow}[2]{\rotatebox{90}{\parbox{0.165\textwidth}{\centering\scriptsize #2}} & \timg{#1}{original} & \timg{#1}{rgb} & \timg{#1}{gt} & \timg{#1}{crf} & \timg{#1}{pred}}%
\begin{tabular}{@{}cccccc@{}}
 & {\footnotesize Original} & {\footnotesize Edited} & {\footnotesize Ground truth} & {\footnotesize \crf log-var ($F_\sigma$)} & {\footnotesize Prediction} \\[3pt]
\trow{img21}{THYME$\to$HYME\\0.845} \\[2pt]
\trow{img214}{DYERS$\to$DYER\\0.830} \\[2pt]
\trow{img419}{VILLAGE$\to$VILLA\\0.675} \\[2pt]
\trow{img125}{BMW$\to$MW\\0.647} \\[2pt]
\trow{img1364}{Mean$\to$Mea\\0.471} \\[2pt]
\trow{img394}{QUESNEL$\to$\\UESNE\\0.443} \\
\end{tabular}
\caption{\textbf{Removed characters in TextSleuth}~\citep{pandey2024textsleuth}, localized by the independent probe of \cref{fig:qualitative}, which was trained only on synthetic splice, copy-move and inpainting edits and never saw text. Left: edit and whole-image pixel $F_1$. Each row is cropped to the same window around the edit; inference runs on the whole image. These are selected high-scoring examples (ranks 1, 2, 7, 9, 15 and 16 by $F_1$) of the 91 TextSleuth images whose edits remove characters or words, not typical cases (mean pixel $F_1$ over all 91: 0.179).}
\label{fig:textsleuthremoved}
\end{figure}

TextSleuth~\citep{pandey2024textsleuth} contains real text edits made by people, none of which enter training. Our generic model and retrained TruFor reach a similar pixel $F_1$ there ($\TextEditNppFone$ vs.\ $\TextEditTruForFone$), and real text edits remain hard for every model.
The independent probe of \cref{sec:dynamics}, trained only on synthetic photographic edits, also localizes characters that people removed from words in its better cases (\cref{fig:textsleuthremoved}; mean pixel $F_1$ 0.179 over all 91 images), consistent with the response measuring how pixels were processed rather than what they depict.

\subsection{Qualitative results}
\label{sec:qual}
\begin{figure}[!htbp]
\centering
\includegraphics[width=0.92\textwidth]{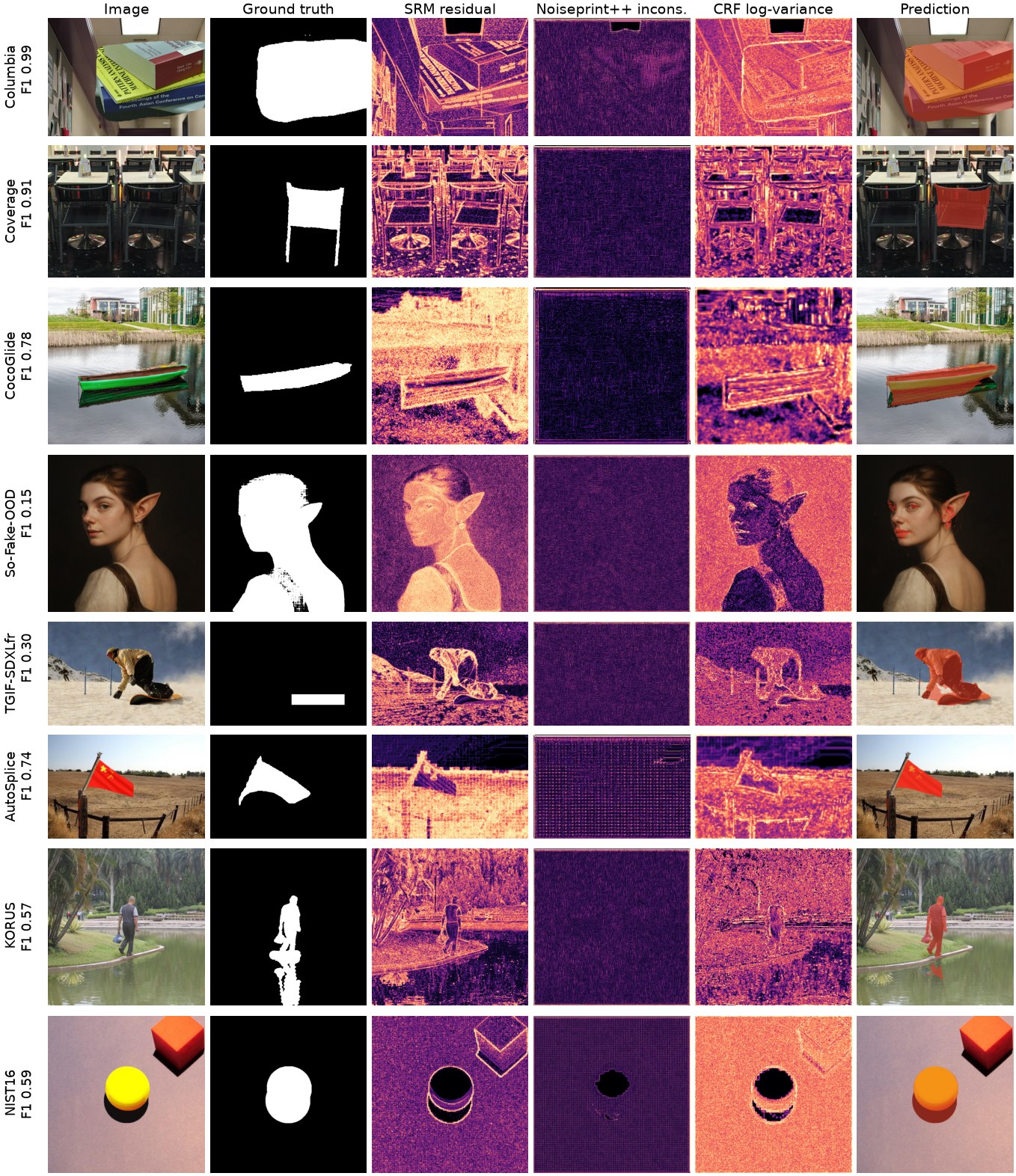}
\caption{\textbf{Median case per held-out set} (our mixture-trained model, seed 0, threshold 0.5): image, ground truth, SRM residual, Noiseprint++ inconsistency, \crf log-variance response, prediction. Images larger than 1024\,px are shown as a 1024-px crop centred on the edit; row labels give pixel $F_1$ on the full image.}
\label{fig:qualmedian}
\end{figure}

\Cref{fig:qualmedian} shows, for each held-out set, the image with the median pixel $F_1$ of our mixture-trained model together with three of its evidence maps: the SRM residual, the Noiseprint++ inconsistency and the \crf log-variance response.
On NIST16 both the Noiseprint++ and \crf maps outline the inserted object, and on Columbia the \crf response traces the splice boundary; elsewhere the evidence maps are dominated by texture and the prediction relies on the learned fusion of all branches.
Best and worst cases and same-image comparisons with retrained TruFor are in \cref{app:qual}.

\subsection{Cost}
\label{sec:cost}
Our final model (77M parameters) takes $\CostNppSmall$\,ms per $512^2$ image on an L40, against $\CostTruForSmall$\,ms for retrained TruFor, and $\CostNppEndToEnd$\,ms from a $\CostNppEndToEndSize$ JPEG on disk to a binary mask.
The five-frame response branch accounts for $\CostNppCrfShare$\% of the forward time, because its encoder runs on five frames at full resolution; only the small connectome encoder is run per frame, and the frames are batched together (\cref{app:cost}).

\section{How much more of the fly brain helps?}
\label{sec:flybrain}
The encoder of \cref{sec:encoder} keeps the fly-derived part of the model deliberately small: an ON/OFF stem, a 65-type signed graph and micro-saccadic probing.
We also asked whether more of the biology helps, adding FlyVis neuron dynamics, a second eye, fly-style decision stages and, at the largest scale, the complete male central brain (\cref{app:flybrain}).
On the held-out editing families, which measure transfer, none of these additions reaches the simple independent probe ($\FlyRefHO$ held-out $F_1$ on the four families unaffected by the text-colour error of \cref{app:families}), and on real images the probe-scale variants stay within a few hundredths of it.
Wherever the wiring could be tested, sign- and degree-preserving rewirings matched the measured circuit on real images.
Both observations support our central conclusion: the transferable ingredient is how the image is probed, and the method does not depend on a specific wiring diagram.

The experiments also serve as a feasibility study of how far the biological model can be taken.
A neuron-level FlyVis compound eye driving circuit v2 of the male CNS connectome~\citep{berg2026malecns} (every right-eye visual-projection type, all 6,767 central-brain types and every descending-neuron type; 43M measured synapses) trains stably end to end and improves on a 360-type circuit on seen ($\WbScaleSeenDelta$), held-out ($\WbScaleHODelta$) and real images ($\WbScaleRealDelta$ $\WbScaleRealCI$). Its accuracy stays low ($0.154$ real-image $F_1$, against $0.247$ for the simple probe with twice the training schedule), and its pixel AUC does not exceed a position prior.
A layer-level causal audit of $\WbAuditRuns$ trained models locates the decision in the visual projection layer: silencing that layer reduces pixel $F_1$ to zero, whereas exchanging central and descending activity between images leaves pixel $F_1$ unchanged to three decimals.
The audit traces this to global glomerular pooling, and a follow-up that runs the central circuit per visual-field sector gives it image-specific input, again with measured and rewired circuits performing alike.
We report all of these experiments in full in \cref{app:flybrain}.

\section{Discussion}
\label{sec:discussion}
\paragraph{What the fly contributes.}
The fly contributes its probing strategy, which carries the transfer gain; its exact wiring is replaceable.
Of the four ingredients in \cref{fig:pipeline}c, eye movement is the one that carries over to unseen edits: moving the image and measuring how the features answer turns an ordinary encoder into a curvature probe.
Signed type mixing and the ON/OFF stem help the recurrent encoder, but measured, rewired and graph-free encoders perform alike with independent probing, as in null-model controls~\citep{dhiman2026topological}. A circuit that is frozen rather than trained is more sensitive to rewiring~\citep{kuklev2026drawings}, which suggests that training lets the encoder adapt to whichever graph it is given.
The probe is also not tied to our encoder: independent frames add $\RnIndStaHODelta$ held-out-family $F_1$ to a ResNet-18.
The gains are largest on blur, noise and JPEG, the edits that \cref{prop:curvature} suggests the probe sees best. Image-level detection improves as well (AUC $0.61\to0.90$), and five frames are enough.
In practice this is an advantage: the method should apply to other backbones that keep strided feature maps.

\paragraph{What carries real-benchmark accuracy.}
On real benchmarks our model scales well with data and backbone.
Covering every training image instead of a sampled quarter adds $\ScaleDelta$ held-out $F_1$, more than any architectural step in the ladder, and places our model $\FdOursVsTruforHODelta$ ahead of retrained TruFor.
This lead is broad: it holds on $\FdOursWinsTrufor$ of $\AllHOCount$ held-out sets, it is $\SotaNppDelta$ when both models see the identical training stream, and on CocoGlide images with no training overlap our mixture-trained model scores $\LeakNppClean$ against $\LeakTruForClean$.
Retrained on the same Protocol C data, TruFor matches our model at the data step, so our later lead comes from the subsequent steps rather than from a data advantage.
The response branch accounts for little of it: without the branch the every-image model scores $\FdNoCrfHOFone$.
In the mixture-trained model the response branch adds a consistent $\AuditCRFFixSeenDelta$ (95\% CI $\AuditCRFFixSeenCI$) on generators seen in training. The full model runs at $\CostNppSmall$\,ms per $512^2$ image.

\paragraph{From synthetic to real edits.}
The held-out synthetic families (blur, noise, resampling, local JPEG) are the signal-level edits the curvature result points to.
Real benchmarks also contain semantic splices, generative inpainting and heavy post-processing, where RGB semantics and residual filters already provide strong cues. The response branch complements them rather than replacing them: on no image-manipulation protocol does it cost accuracy beyond run-to-run noise, but the large synthetic gain does not carry over in size, and on the held-out real sets the branch is within noise.

\paragraph{Scaling the biology.}
The whole-brain experiments show that a complete measured central-brain circuit can be trained end to end for a dense prediction task and audited layer by layer.
The audit located localization in the visual projection layer and traced the inactive central brain to global glomerular pooling, which motivated the sector-wise model. Once the central circuit receives image-specific input, its measured wiring still performs on par with sign- and degree-preserving nulls, so for this task the connectome's contribution is its coarse structure rather than its specific partners, the same conclusion the probe experiments reach.

\section{Limitations}
\label{sec:limitations}
\begin{itemize}
\item \textbf{Runs.} Most comparisons rest on two to four runs per configuration and several follow-ups on one; the ladder follows one step order. The corrected \crf step gives a consistent gain on seen generators in the mixture-trained model; on held-out sets and in the every-image model it is within noise.
\item \textbf{Metric dependence.} Our models lead retrained TruFor in $F_1$, while TruFor keeps the higher pixel AP and fewer false positives on authentic images; released TruFor is stronger at equal Protocol B data. $\LeakSources$/$\LeakSourcesTotal$ CocoGlide sources have TGIF edits in training; clean-row scores are reported separately (\cref{app:leaks}).
\item \textbf{Architecture and theory.} The shared ON/OFF stem and cross-type GroupNorm also couple cell types, and the stem drives all 65 types rather than only R1--R8. The proposition covers the linear case.
\item \textbf{Robustness.} CASIA-trained variants are sensitive to strong global JPEG recompression; the Protocol C models were not stress-tested.
\item \textbf{Fly-brain studies.} FlyVis-style dynamics lower the probe score; the whole-brain models use one connectome and one eye and train for 3,000 or 6,000 iterations.
\item \textbf{Text.} Supplied-box results measure conditional word localization, and synthetic text training does not yet transfer to real text edits.
\end{itemize}

\section{Conclusion}
\label{sec:conclusion}
Fixational eye movements, borrowed from the fly, yield a simple forensic signal: exact one-pixel micro-saccades lift held-out-family $F_1$ from $\StaticFone$ to $\IndependentFone$, a curvature argument helps explain why, and the gain lies in the probing, not the wiring.
Because the probe needs only integer shifts and re-alignment, it adds no interpolation artifacts of its own and carries over to other encoders, adding $\RnIndStaHODelta$ to a ResNet-18.
Its response statistics are a compact, interpretable evidence channel that plugs into a standard fusion decoder, and five frames already suffice.
On real benchmarks our final model reaches $\ScaleFullHO$ held-out $F_1$ on eight sets whose generators it never saw, $\FdOursVsTruforHODelta$ above TruFor retrained on the same images, higher on $\FdOursWinsTrufor$ of $\AllHOCount$ sets, and ahead of every released localizer we evaluated.
A whole-central-brain circuit can also be trained end to end and audited layer by layer, although it does not improve accuracy over the simple probe.
Together, these results show that how a model looks at an image can matter as much as how it is wired, and they make active probing a promising new tool for localizing edits made by tools never seen in training.

\paragraph{Broader impact.}
Manipulation maps support media inspection but may also help adversaries test their edits. A predicted map is a cue for an analyst, not proof of manipulation.

\paragraph{Reproducibility.}
The result tables, plots and most numbers in the text are generated by scripts from saved per-image predictions, with SHA-256 hashes of the inputs recorded in a results snapshot; the bootstrap checks every prediction file against its saved summary.
Each run directory stores its configuration, git commit, source-tree hash, environment and dataset-manifest hashes.
Code, manifests and predictions will be released with the paper.

\paragraph{Use of large language models.}
We used large language models (Claude, ChatGPT) to help edit the text, write and debug code, including figure scripts, and check the manuscript. The authors take full responsibility for the content.

{\small
\bibliographystyle{plainnat}
\bibliography{refs}

\begin{thebibliography}{72}
\providecommand{\natexlab}[1]{#1}
\providecommand{\url}[1]{\texttt{#1}}
\expandafter\ifx\csname urlstyle\endcsname\relax
  \providecommand{\doi}[1]{doi: #1}\else
  \providecommand{\doi}{doi: \begingroup \urlstyle{rm}\Url}\fi

\bibitem[Azulay and Weiss(2019)]{azulay2019deep}
Aharon Azulay and Yair Weiss.
\newblock Why do deep convolutional networks generalize so poorly to small
  image transformations?
\newblock \emph{Journal of Machine Learning Research}, 20\penalty0
  (184):\penalty0 1--25, 2019.

\bibitem[Bautista and Atienza(2022)]{bautista2022parseq}
Darwin Bautista and Rowel Atienza.
\newblock Scene text recognition with permuted autoregressive sequence models.
\newblock In \emph{ECCV}, 2022.

\bibitem[Bayar and Stamm(2018)]{bayar2018constrained}
Belhassen Bayar and Matthew~C. Stamm.
\newblock Constrained convolutional neural networks: A new approach towards
  general purpose image manipulation detection.
\newblock \emph{IEEE Transactions on Information Forensics and Security},
  13\penalty0 (11):\penalty0 2691--2706, 2018.

\bibitem[Berg et~al.(2026)Berg, Beckett, Costa, Schlegel, Januszewski, Marin,
  Nern, Preibisch, Qiu, Takemura, et~al.]{berg2026malecns}
Stuart Berg, Isabella~R. Beckett, Marta Costa, Philipp Schlegel, Micha{\l}
  Januszewski, Elizabeth~C. Marin, Aljoscha Nern, Stephan Preibisch, Wei Qiu,
  Shin-ya Takemura, et~al.
\newblock Sexual dimorphism in the complete {Drosophila} male central nervous
  system connectome.
\newblock \emph{Cell}, 189\penalty0 (18):\penalty0 5504--5526, 2026.
\newblock \doi{10.1016/j.cell.2026.08.015}.

\bibitem[Berman et~al.(2018)Berman, Triki, and Blaschko]{berman2018lovasz}
Maxim Berman, Amal~Rannen Triki, and Matthew~B. Blaschko.
\newblock The {Lov\'asz}-softmax loss: A tractable surrogate for the
  optimization of the intersection-over-union measure in neural networks.
\newblock In \emph{CVPR}, pages 4413--4421, 2018.

\bibitem[Cozzolino and Verdoliva(2020)]{cozzolino2020noiseprint}
Davide Cozzolino and Luisa Verdoliva.
\newblock Noiseprint: A {CNN}-based camera model fingerprint.
\newblock \emph{IEEE Transactions on Information Forensics and Security},
  15:\penalty0 144--159, 2020.

\bibitem[Dang-Nguyen et~al.(2015)Dang-Nguyen, Pasquini, Conotter, and
  Boato]{dangnguyen2015raise}
Duc-Tien Dang-Nguyen, Cecilia Pasquini, Valentina Conotter, and Giulia Boato.
\newblock {RAISE}: A raw images dataset for digital image forensics.
\newblock In \emph{ACM Multimedia Systems Conference}, pages 219--224, 2015.
\newblock \doi{10.1145/2713168.2713194}.

\bibitem[de~Carvalho et~al.(2013)de~Carvalho, Riess, Angelopoulou, Pedrini, and
  Rocha]{decarvalho2013dso}
Tiago~Jos{\'e} de~Carvalho, Christian Riess, Elli Angelopoulou, H{\'e}lio
  Pedrini, and Anderson de~Rezende Rocha.
\newblock Exposing digital image forgeries by illumination color
  classification.
\newblock \emph{IEEE Transactions on Information Forensics and Security},
  8\penalty0 (7):\penalty0 1182--1194, 2013.
\newblock \doi{10.1109/TIFS.2013.2265677}.

\bibitem[Deng et~al.(2009)Deng, Dong, Socher, Li, Li, and
  Fei-Fei]{deng2009imagenet}
Jia Deng, Wei Dong, Richard Socher, Li-Jia Li, Kai Li, and Li~Fei-Fei.
\newblock {ImageNet}: A large-scale hierarchical image database.
\newblock In \emph{CVPR}, pages 248--255, 2009.

\bibitem[Dhiman(2026)]{dhiman2026topological}
Nalin Dhiman.
\newblock Topological sensitivity in connectome-constrained neural networks.
\newblock \emph{arXiv preprint arXiv:2604.04033}, 2026.

\bibitem[Dong et~al.(2013)Dong, Wang, and Tan]{dong2013casia}
Jing Dong, Wei Wang, and Tieniu Tan.
\newblock {CASIA} image tampering detection evaluation database.
\newblock In \emph{IEEE China Summit and International Conference on Signal and
  Information Processing (ChinaSIP)}, pages 422--426, 2013.

\bibitem[Dorkenwald et~al.(2024)Dorkenwald, Matsliah, Sterling,
  et~al.]{dorkenwald2024flywire}
Sven Dorkenwald, Arie Matsliah, Amy~R. Sterling, et~al.
\newblock Neuronal wiring diagram of an adult brain.
\newblock \emph{Nature}, 634:\penalty0 124--138, 2024.

\bibitem[Efron and Tibshirani(1994)]{efron1994bootstrap}
Bradley Efron and Robert~J. Tibshirani.
\newblock \emph{An Introduction to the Bootstrap}.
\newblock Chapman \& Hall/CRC, 1994.

\bibitem[Fridrich and Kodovsk{\'y}(2012)]{fridrich2012rich}
Jessica Fridrich and Jan Kodovsk{\'y}.
\newblock Rich models for steganalysis of digital images.
\newblock \emph{IEEE Transactions on Information Forensics and Security},
  7\penalty0 (3):\penalty0 868--882, 2012.

\bibitem[Guan et~al.(2019)Guan, Kozak, Robertson, Lee, Yates, Delgado, Zhou,
  Kheyrkhah, Smith, and Fiscus]{guan2019mfc}
Haiying Guan, Mark Kozak, Eric Robertson, Yooyoung Lee, Amy~N. Yates, Andrew
  Delgado, Daniel Zhou, Timothee Kheyrkhah, Jeff Smith, and Jonathan Fiscus.
\newblock {MFC} datasets: Large-scale benchmark datasets for media forensic
  challenge evaluation.
\newblock In \emph{IEEE Winter Applications of Computer Vision Workshops
  (WACVW)}, pages 63--72, 2019.
\newblock \doi{10.1109/WACVW.2019.00018}.

\bibitem[Guillaro et~al.(2023)Guillaro, Cozzolino, Sud, Dufour, and
  Verdoliva]{guillaro2023trufor}
Fabrizio Guillaro, Davide Cozzolino, Avneesh Sud, Nicholas Dufour, and Luisa
  Verdoliva.
\newblock {TruFor}: Leveraging all-round clues for trustworthy image forgery
  detection and localization.
\newblock In \emph{CVPR}, 2023.

\bibitem[He et~al.(2016)He, Zhang, Ren, and Sun]{he2016resnet}
Kaiming He, Xiangyu Zhang, Shaoqing Ren, and Jian Sun.
\newblock Deep residual learning for image recognition.
\newblock In \emph{CVPR}, pages 770--778, 2016.

\bibitem[He et~al.(2022)He, Chen, Xie, Li, Doll{\'a}r, and Girshick]{he2022mae}
Kaiming He, Xinlei Chen, Saining Xie, Yanghao Li, Piotr Doll{\'a}r, and Ross
  Girshick.
\newblock Masked autoencoders are scalable vision learners.
\newblock In \emph{CVPR}, pages 15979--15988, 2022.

\bibitem[Holm(1979)]{holm1979simple}
Sture Holm.
\newblock A simple sequentially rejective multiple test procedure.
\newblock \emph{Scandinavian Journal of Statistics}, 6\penalty0 (2):\penalty0
  65--70, 1979.

\bibitem[Hsu and Chang(2006)]{hsu2006columbia}
Yu-Feng Hsu and Shih-Fu Chang.
\newblock Detecting image splicing using geometry invariants and camera
  characteristics consistency.
\newblock In \emph{IEEE International Conference on Multimedia and Expo
  (ICME)}, 2006.

\bibitem[Hu et~al.(2020)Hu, Zhang, Jiang, Chaudhuri, Yang, and
  Nevatia]{hu2020span}
Xuefeng Hu, Zhihan Zhang, Zhenye Jiang, Syomantak Chaudhuri, Zhenheng Yang, and
  Ram Nevatia.
\newblock {SPAN}: Spatial pyramid attention network for image manipulation
  localization.
\newblock In \emph{ECCV}, 2020.

\bibitem[Huang et~al.(2025)Huang, Li, Yang, Peng, Huang, Wu, Tao, Yang, and
  Cheng]{huang2025sofake}
Zhenglin Huang, Xiangtai Li, Xi~Yang, Bei Peng, Xiaowei Huang, Baoyuan Wu,
  Dacheng Tao, Ming-Hsuan Yang, and Guangliang Cheng.
\newblock {So-Fake}: Benchmarking and explaining social media image forgery
  detection.
\newblock \emph{arXiv preprint arXiv:2505.18660}, 2025.

\bibitem[Jia et~al.(2023)Jia, Huang, Zhou, Ju, Cai, and Lyu]{jia2023autosplice}
Shan Jia, Mingzhen Huang, Zhou Zhou, Yan Ju, Jialing Cai, and Siwei Lyu.
\newblock {AutoSplice}: A text-prompt manipulated image dataset for media
  forensics.
\newblock In \emph{CVPR Workshops}, pages 893--903, 2023.

\bibitem[Kniaz et~al.(2019)Kniaz, Knyaz, and Remondino]{kniaz2019fantastic}
Vladimir~V. Kniaz, Vladimir Knyaz, and Fabio Remondino.
\newblock The point where reality meets fantasy: Mixed adversarial generators
  for image splice detection.
\newblock In \emph{Advances in Neural Information Processing Systems},
  volume~32, 2019.

\bibitem[Korus and Huang(2017)]{korus2017multiscale}
Pawe{\l} Korus and Jiwu Huang.
\newblock Multi-scale analysis strategies in {PRNU}-based tampering
  localization.
\newblock \emph{IEEE Transactions on Information Forensics and Security},
  12\penalty0 (4):\penalty0 809--824, 2017.
\newblock \doi{10.1109/TIFS.2016.2636089}.

\bibitem[Kuklev(2026)]{kuklev2026drawings}
Dmitry Kuklev.
\newblock What survives on real drawings: Active sampling, connectome wiring,
  and matched baselines in architectural document vision.
\newblock \emph{arXiv preprint arXiv:2609.24565}, 2026.

\bibitem[Kwon et~al.(2022)Kwon, Nam, Yu, Lee, and Kim]{kwon2022catnet}
Myung-Joon Kwon, Seung-Hun Nam, In-Jae Yu, Heung-Kyu Lee, and Changick Kim.
\newblock Learning {JPEG} compression artifacts for image manipulation
  detection and localization.
\newblock \emph{International Journal of Computer Vision}, 130:\penalty0
  1875--1895, 2022.

\bibitem[Lappalainen et~al.(2024)Lappalainen, Tschopp, Prakhya, McGill, Nern,
  Shinomiya, Takemura, Gruntman, Macke, and Turaga]{lappalainen2024connectome}
Janne~K. Lappalainen, Fabian~D. Tschopp, Sridhama Prakhya, Mason McGill,
  Aljoscha Nern, Kazunori Shinomiya, Shin-ya Takemura, Eyal Gruntman, Jakob~H.
  Macke, and Srinivas~C. Turaga.
\newblock Connectome-constrained networks predict neural activity across the
  fly visual system.
\newblock \emph{Nature}, 634:\penalty0 1132--1140, 2024.

\bibitem[Li et~al.(2026)Li, Yamauchi, Liu, Rao, and Guo]{li2026flyvision}
Zongyu Li, Akito Yamauchi, Huaizhi Liu, Vishwanatha Rao, and Jia Guo.
\newblock From the {Drosophila} visual connectome to general-purpose computer
  vision.
\newblock \emph{arXiv preprint arXiv:2610.08418}, 2026.

\bibitem[Liao et~al.(2020)Liao, Wan, Yao, Chen, and Bai]{liao2020dbnet}
Minghui Liao, Zhaoyi Wan, Cong Yao, Kai Chen, and Xiang Bai.
\newblock Real-time scene text detection with differentiable binarization.
\newblock In \emph{AAAI}, 2020.

\bibitem[Lin et~al.(2017{\natexlab{a}})Lin, Doll{\'a}r, Girshick, He,
  Hariharan, and Belongie]{lin2017fpn}
Tsung-Yi Lin, Piotr Doll{\'a}r, Ross Girshick, Kaiming He, Bharath Hariharan,
  and Serge Belongie.
\newblock Feature pyramid networks for object detection.
\newblock In \emph{CVPR}, 2017{\natexlab{a}}.

\bibitem[Lin et~al.(2017{\natexlab{b}})Lin, Goyal, Girshick, He, and
  Doll{\'a}r]{lin2017focal}
Tsung-Yi Lin, Priya Goyal, Ross Girshick, Kaiming He, and Piotr Doll{\'a}r.
\newblock Focal loss for dense object detection.
\newblock In \emph{ICCV}, 2017{\natexlab{b}}.

\bibitem[Liu et~al.(2022{\natexlab{a}})Liu, Liu, Chen, and Liu]{liu2022psccnet}
Xiaohong Liu, Yaojie Liu, Jun Chen, and Xiaoming Liu.
\newblock {PSCC-Net}: Progressive spatio-channel correlation network for image
  manipulation detection and localization.
\newblock \emph{IEEE Transactions on Circuits and Systems for Video
  Technology}, 32\penalty0 (11):\penalty0 7505--7517, 2022{\natexlab{a}}.

\bibitem[Liu et~al.(2022{\natexlab{b}})Liu, Mao, Wu, Feichtenhofer, Darrell,
  and Xie]{liu2022convnext}
Zhuang Liu, Hanzi Mao, Chao-Yuan Wu, Christoph Feichtenhofer, Trevor Darrell,
  and Saining Xie.
\newblock A {ConvNet} for the 2020s.
\newblock In \emph{CVPR}, 2022{\natexlab{b}}.

\bibitem[Loshchilov and Hutter(2019)]{loshchilov2019adamw}
Ilya Loshchilov and Frank Hutter.
\newblock Decoupled weight decay regularization.
\newblock In \emph{ICLR}, 2019.

\bibitem[Luo et~al.(2025)Luo, Liu, Yang, Liu, Zeng, Zhou, and Bai]{luo2025rtm}
Dongliang Luo, Yuliang Liu, Rui Yang, Xianjin Liu, Jishen Zeng, Yu~Zhou, and
  Xiang Bai.
\newblock Toward real text manipulation detection: New dataset and new
  solution.
\newblock \emph{Pattern Recognition}, 157:\penalty0 110828, 2025.
\newblock \doi{10.1016/j.patcog.2024.110828}.

\bibitem[Ma et~al.(2023)Ma, Du, Jiang, Du, Al~Hammadi, and Zhou]{ma2023imlvit}
Xiaochen Ma, Bo~Du, Zhuohang Jiang, Xia Du, Ahmed~Y. Al~Hammadi, and Jizhe
  Zhou.
\newblock {IML-ViT}: Benchmarking image manipulation localization by vision
  transformer.
\newblock \emph{arXiv preprint arXiv:2307.14863}, 2023.

\bibitem[Ma et~al.(2024)Ma, Zhu, Su, Du, Jiang, Tong, Lei, Yang, Pun, Lv, and
  Zhou]{ma2024imdlbenco}
Xiaochen Ma, Xuekang Zhu, Lei Su, Bo~Du, Zhuohang Jiang, Bingkui Tong, Zeyu
  Lei, Xinyu Yang, Chi-Man Pun, Jiancheng Lv, and Jizhe Zhou.
\newblock {IMDL-BenCo}: A comprehensive benchmark and codebase for image
  manipulation detection \& localization.
\newblock In \emph{NeurIPS Datasets and Benchmarks Track}, 2024.

\bibitem[Mahfoudi et~al.(2019)Mahfoudi, Tajini, Retraint, Morain-Nicolier,
  Dugelay, and Pic]{mahfoudi2019defacto}
Ga{\"e}l Mahfoudi, Badr Tajini, Florent Retraint, Fr{\'e}d{\'e}ric
  Morain-Nicolier, Jean~Luc Dugelay, and Marc Pic.
\newblock {DEFACTO}: Image and face manipulation dataset.
\newblock In \emph{European Signal Processing Conference (EUSIPCO)}, 2019.

\bibitem[Mareen et~al.(2024)Mareen, Karageorgiou, Van~Wallendael, Lambert, and
  Papadopoulos]{mareen2024tgif}
Hannes Mareen, Dimitrios Karageorgiou, Glenn Van~Wallendael, Peter Lambert, and
  Symeon Papadopoulos.
\newblock {TGIF}: Text-guided inpainting forgery dataset.
\newblock In \emph{IEEE International Workshop on Information Forensics and
  Security}, 2024.

\bibitem[Martinez-Conde et~al.(2004)Martinez-Conde, Macknik, and
  Hubel]{martinezconde2004microsaccades}
Susana Martinez-Conde, Stephen~L. Macknik, and David~H. Hubel.
\newblock The role of fixational eye movements in visual perception.
\newblock \emph{Nature Reviews Neuroscience}, 5\penalty0 (3):\penalty0
  229--240, 2004.

\bibitem[Maslov and Sneppen(2002)]{maslov2002specificity}
Sergei Maslov and Kim Sneppen.
\newblock Specificity and stability in topology of protein networks.
\newblock \emph{Science}, 296\penalty0 (5569):\penalty0 910--913, 2002.

\bibitem[Nern et~al.(2025)Nern, Loesche, Takemura, et~al.]{nern2025optic}
Aljoscha Nern, Frank Loesche, Shin-ya Takemura, et~al.
\newblock Connectome-driven neural inventory of a complete visual system.
\newblock \emph{Nature}, 641:\penalty0 1225--1237, 2025.
\newblock \doi{10.1038/s41586-025-08746-0}.

\bibitem[Nichol et~al.(2021)Nichol, Dhariwal, Ramesh, Shyam, Mishkin, McGrew,
  Sutskever, and Chen]{nichol2021glide}
Alex Nichol, Prafulla Dhariwal, Aditya Ramesh, Pranav Shyam, Pamela Mishkin,
  Bob McGrew, Ilya Sutskever, and Mark Chen.
\newblock {GLIDE}: Towards photorealistic image generation and editing with
  text-guided diffusion models.
\newblock \emph{arXiv preprint arXiv:2112.10741}, 2021.

\bibitem[Novoz{\'a}msk{\'y} et~al.(2020)Novoz{\'a}msk{\'y}, Mahdian, and
  Saic]{novozamsky2020imd2020}
Adam Novoz{\'a}msk{\'y}, Babak Mahdian, and Stanislav Saic.
\newblock {IMD2020}: A large-scale annotated dataset tailored for detecting
  manipulated images.
\newblock In \emph{IEEE Winter Conference on Applications of Computer Vision
  Workshops (WACVW)}, 2020.

\bibitem[Oquab et~al.(2024)Oquab, Darcet, Moutakanni, et~al.]{oquab2024dinov2}
Maxime Oquab, Timoth{\'e}e Darcet, Th{\'e}o Moutakanni, et~al.
\newblock {DINOv2}: Learning robust visual features without supervision.
\newblock \emph{Transactions on Machine Learning Research}, 2024.

\bibitem[Pandey et~al.(2024)Pandey, Chang, and Li]{pandey2024textsleuth}
Abhineet~Kumar Pandey, Ming-Ching Chang, and Xin Li.
\newblock {TextSleuth}: A new dataset and baseline for scene text manipulation
  detection.
\newblock In \emph{IEEE International Conference on Multimedia Information
  Processing and Retrieval (MIPR)}, pages 362--368, 2024.
\newblock \doi{10.1109/MIPR62202.2024.00064}.

\bibitem[Popescu and Farid(2005)]{popescu2005resampling}
Alin~C. Popescu and Hany Farid.
\newblock Exposing digital forgeries by detecting traces of resampling.
\newblock \emph{IEEE Transactions on Signal Processing}, 53\penalty0
  (2):\penalty0 758--767, 2005.

\bibitem[Qu et~al.(2024)Qu, Zhong, Liu, Xu, Peng, Guo, and Jin]{qu2024miml}
Chenfan Qu, Yiwu Zhong, Chongyu Liu, Guitao Xu, Dezhi Peng, Fengjun Guo, and
  Lianwen Jin.
\newblock Towards modern image manipulation localization: A large-scale dataset
  and novel methods.
\newblock In \emph{CVPR}, 2024.

\bibitem[Qu et~al.(2025)Qu, Zhong, Guo, and Jin]{qu2025ostf}
Chenfan Qu, Yiwu Zhong, Fengjun Guo, and Lianwen Jin.
\newblock Revisiting tampered scene text detection in the era of generative
  {AI}.
\newblock In \emph{AAAI}, 2025.

\bibitem[Qu et~al.(2026)Qu, Zhong, Zhu, Li, Jiang, Liu, and
  Jin]{qu2026dancetext}
Chenfan Qu, Yiwu Zhong, Xuekang Zhu, Junchi Li, Changjiang Jiang, Jian Liu, and
  Lianwen Jin.
\newblock Detect any {AI}-counterfeited text image.
\newblock In \emph{CVPR}, pages 35437--35450, 2026.

\bibitem[Ronneberger et~al.(2015)Ronneberger, Fischer, and
  Brox]{ronneberger2015unet}
Olaf Ronneberger, Philipp Fischer, and Thomas Brox.
\newblock {U-Net}: Convolutional networks for biomedical image segmentation.
\newblock In \emph{MICCAI}, 2015.

\bibitem[Rucci and Victor(2015)]{rucci2015unsteady}
Michele Rucci and Jonathan~D. Victor.
\newblock The unsteady eye: An information-processing stage, not a bug.
\newblock \emph{Trends in Neurosciences}, 38\penalty0 (4):\penalty0 195--206,
  2015.

\bibitem[Su et~al.(2025)Su, Ma, Zhu, Niu, Lei, and Zhou]{su2025sparsevit}
Lei Su, Xiaochen Ma, Xuekang Zhu, Chaoqun Niu, Zeyu Lei, and Ji-Zhe Zhou.
\newblock Can we get rid of handcrafted feature extractors? {SparseViT}:
  Nonsemantics-centered, parameter-efficient image manipulation localization
  through spare-coding transformer.
\newblock In \emph{AAAI}, 2025.

\bibitem[Takemura et~al.(2013)Takemura, Bharioke, Lu, Nern, Vitaladevuni,
  Rivlin, Katz, Olbris, Plaza, Winston, et~al.]{takemura2013visual}
Shin-ya Takemura, Arjun Bharioke, Zhiyuan Lu, Aljoscha Nern, Shiv Vitaladevuni,
  Patricia~K. Rivlin, William~T. Katz, Donald~J. Olbris, Stephen~M. Plaza,
  Philip Winston, et~al.
\newblock A visual motion detection circuit suggested by {Drosophila}
  connectomics.
\newblock \emph{Nature}, 500:\penalty0 175--181, 2013.

\bibitem[Teed and Deng(2020)]{teed2020raft}
Zachary Teed and Jia Deng.
\newblock {RAFT}: Recurrent all-pairs field transforms for optical flow.
\newblock In \emph{ECCV}, 2020.

\bibitem[Touvron et~al.(2021)Touvron, Cord, Sablayrolles, Synnaeve, and
  J{\'e}gou]{touvron2021cait}
Hugo Touvron, Matthieu Cord, Alexandre Sablayrolles, Gabriel Synnaeve, and
  Herv{\'e} J{\'e}gou.
\newblock Going deeper with image transformers.
\newblock In \emph{ICCV}, pages 32--42, 2021.

\bibitem[van~den Oord et~al.(2018)van~den Oord, Li, and Vinyals]{oord2018cpc}
Aaron van~den Oord, Yazhe Li, and Oriol Vinyals.
\newblock Representation learning with contrastive predictive coding.
\newblock \emph{arXiv preprint arXiv:1807.03748}, 2018.

\bibitem[Wang et~al.(2022{\natexlab{a}})Wang, Wu, Chen, Han, Shrivastava, Lim,
  and Jiang]{wang2022objectformer}
Junke Wang, Zuxuan Wu, Jingjing Chen, Xintong Han, Abhinav Shrivastava, Ser-Nam
  Lim, and Yu-Gang Jiang.
\newblock {ObjectFormer} for image manipulation detection and localization.
\newblock In \emph{CVPR}, 2022{\natexlab{a}}.

\bibitem[Wang et~al.(2022{\natexlab{b}})Wang, Xie, Li, Fan, Song, Liang, Lu,
  Luo, and Shao]{wang2022pvtv2}
Wenhai Wang, Enze Xie, Xiang Li, Deng-Ping Fan, Kaitao Song, Ding Liang, Tong
  Lu, Ping Luo, and Ling Shao.
\newblock {PVT} v2: Improved baselines with pyramid vision transformer.
\newblock \emph{Computational Visual Media}, 8\penalty0 (3):\penalty0 415--424,
  2022{\natexlab{b}}.

\bibitem[Wang et~al.(2022{\natexlab{c}})Wang, Xie, Xing, Wang, Zhu, and
  Zhang]{wang2022tamperedtext}
Yuxin Wang, Hongtao Xie, Mengting Xing, Jing Wang, Shenggao Zhu, and Yongdong
  Zhang.
\newblock Detecting tampered scene text in the wild.
\newblock In \emph{ECCV}, 2022{\natexlab{c}}.

\bibitem[Wen et~al.(2016)Wen, Zhu, Subramanian, Ng, Shen, and
  Winkler]{wen2016coverage}
Bihan Wen, Ye~Zhu, Ramanathan Subramanian, Tian-Tsong Ng, Xuanjing Shen, and
  Stefan Winkler.
\newblock {COVERAGE} -- a novel database for copy-move forgery detection.
\newblock In \emph{IEEE International Conference on Image Processing (ICIP)},
  2016.

\bibitem[Wiederman et~al.(2008)Wiederman, Shoemaker, and
  O'Carroll]{wiederman2008estmd}
Steven~D. Wiederman, Patrick~A. Shoemaker, and David~C. O'Carroll.
\newblock A model for the detection of moving targets in visual clutter
  inspired by insect physiology.
\newblock \emph{PLoS ONE}, 3\penalty0 (7):\penalty0 e2784, 2008.

\bibitem[Wu et~al.(2019)Wu, AbdAlmageed, and Natarajan]{wu2019mantra}
Yue Wu, Wael AbdAlmageed, and Premkumar Natarajan.
\newblock {ManTra-Net}: Manipulation tracing network for detection and
  localization of image forgeries with anomalous features.
\newblock In \emph{CVPR}, 2019.

\bibitem[Xie et~al.(2021)Xie, Wang, Yu, Anandkumar, Alvarez, and
  Luo]{xie2021segformer}
Enze Xie, Wenhai Wang, Zhiding Yu, Anima Anandkumar, Jose~M. Alvarez, and Ping
  Luo.
\newblock {SegFormer}: Simple and efficient design for semantic segmentation
  with transformers.
\newblock In \emph{NeurIPS}, 2021.

\bibitem[Xie et~al.(2019)Xie, Kirillov, Girshick, and He]{xie2019randwire}
Saining Xie, Alexander Kirillov, Ross Girshick, and Kaiming He.
\newblock Exploring randomly wired neural networks for image recognition.
\newblock In \emph{ICCV}, 2019.

\bibitem[Yang et~al.(2024)Yang, Kang, Huang, Zhao, Xu, Feng, and
  Zhao]{yang2024depthanythingv2}
Lihe Yang, Bingyi Kang, Zilong Huang, Zhen Zhao, Xiaogang Xu, Jiashi Feng, and
  Hengshuang Zhao.
\newblock Depth anything {V2}.
\newblock \emph{arXiv preprint arXiv:2406.09414}, 2024.

\bibitem[Zhang(2019)]{zhang2019shiftinvariant}
Richard Zhang.
\newblock Making convolutional networks shift-invariant again.
\newblock In \emph{ICML}, 2019.

\bibitem[{zhipeixu}(2025)]{xu2025sdinpaint}
{zhipeixu}.
\newblock {SD\_inpaint\_dataset}.
\newblock Hugging Face dataset, 2025.
\newblock URL
  \url{https://huggingface.co/datasets/zhipeixu/SD_inpaint_dataset}.
\newblock Evaluation split.

\bibitem[Zhou et~al.(2018)Zhou, Han, Morariu, and Davis]{zhou2018rgbn}
Peng Zhou, Xintong Han, Vlad~I. Morariu, and Larry~S. Davis.
\newblock Learning rich features for image manipulation detection.
\newblock In \emph{CVPR}, 2018.

\bibitem[Zhu et~al.(2025)Zhu, Ma, Su, et~al.]{zhu2025mesorch}
Xuekang Zhu, Xiaochen Ma, Lei Su, et~al.
\newblock Mesoscopic insights: Orchestrating multi-scale \& hybrid architecture
  for image manipulation localization.
\newblock In \emph{AAAI}, 2025.

\bibitem[Zhu et~al.(2026)Zhu, Zhou, Feng, Qu, Wang, Wang, Zhou, and
  Liu]{zhu2026rita}
Xuekang Zhu, Ji-Zhe Zhou, Kaiwen Feng, Chenfan Qu, Xiwen Wang, Yunfei Wang,
  Liting Zhou, and Jian Liu.
\newblock Revisiting image manipulation localization under realistic
  manipulation scenarios.
\newblock In \emph{CVPR Findings}, pages 7198--7207, 2026.

\end{thebibliography}
}

\clearpage
\appendix
\section*{Supplementary material}
\addcontentsline{toc}{section}{Supplementary material}
The appendices below contain the complete supplementary material: the proof of \cref{prop:curvature}, protocol and implementation details, every additional and per-dataset result, the implementation and train--test overlap audits, qualitative examples, the full set of fly-brain experiments, cost measurements and metric definitions.

\section{Proof of Proposition~\ref{prop:curvature}}
\label{app:proof}
Let $z=h*x$ and $y[n]=z[sn]$. The shifted input $x_1[m]=x[m-1]$ gives $z_1[m]=z[m-1]$ by linearity and shift-equivariance of convolution, hence $y_1[n]=z[sn-1]$.
Inverse alignment shifts $y_1$ by $-1/s$ cells, so the aligned value at cell $n$ is $y_1$ read at position $n+1/s$, between $y_1[n]$ and $y_1[n+1]$. Linear interpolation with weight $f=1-1/s$ on $y_1[n]$ gives
\begin{equation}
\tilde y_1[n]=(1-f)\,y_1[n+1]+f\,y_1[n]=\tfrac1s\,z[sn+s-1]+\big(1-\tfrac1s\big)\,z[sn-1].
\end{equation}
The right-hand side is the linear interpolant $p$ of $z$ through the nodes $a=sn-1$ and $b=sn+s-1$, evaluated at $t=sn$, because $t-a=1$ and $b-a=s$.
For $z\in C^2$ the classical interpolation-error formula gives $z(t)-p(t)=\tfrac12 z''(\xi)(t-a)(t-b)$ for some $\xi\in(a,b)$, so
\begin{equation}
e[n]=\tilde y_1[n]-y[n]=p(t)-z(t)=-\tfrac12z''(\xi)\cdot1\cdot\big(-(s-1)\big)=\tfrac{s-1}{2}\,z''(\xi).
\end{equation}
For $s=2$ the interpolant is the midpoint average and $e[n]=\frac12(z[2n+1]+z[2n-1])-z[2n]=\frac12(\Delta^2z)[2n]$ exactly.
A shift by $-1$ is symmetric. $\square$

\paragraph{Scope of the result.}
The finite-difference identity is exact for the stated linear single-stride model. The differentiable-extension assumption is needed only for the continuous interpolation-error expression. Our nonlinear multi-stage encoder includes normalization and accumulated subsampling error, so the proposition supplies an interpretation rather than a complete model of its response. Statistics pool across directions and retain no explicit directional index.

\paragraph{Recurrence as a possible confound.}
An unaligned state carried across frames can introduce a term proportional to displacement times the feature gradient. The observed independent/recurrent gap is consistent with such contamination, but no intervention isolates this mechanism; the experiment establishes a regime effect rather than its cause.

\section{Null-graph generation}
\label{app:nulls}
\begin{figure}[!htbp]
\centering
\includegraphics[width=0.86\textwidth]{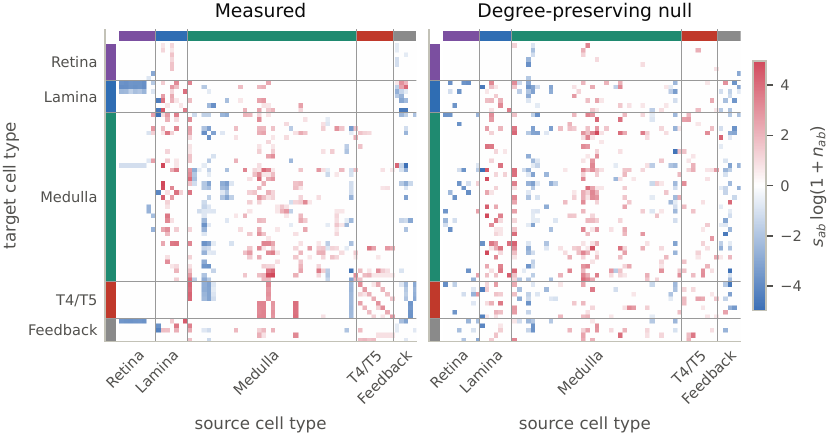}
\caption{Signed cell-type connectome $s_{ab}\log(1{+}n_{ab})$ (red excitatory, blue inhibitory; cell types ordered by module as in \cref{fig:pipeline}b) and a degree-preserving null with identical signed in/out-degrees.}
\label{fig:adjacency}
\end{figure}
All nulls start from the signed matrix $W$ (65$\times$65, 605 edges, 377 positive, 228 negative, 24 self-loops) and are normalized with \cref{eq:graph}.
\textbf{Degree-preserving.} Following signed double-edge swaps~\citep{maslov2002specificity}, for each sign separately we repeat $10\,|E_\pm|$ times: draw two edges $(a,b),(c,d)$; reject if $a{=}c$, $b{=}d$, or if $(a,d)$ or $(c,b)$ already exists in either sign set; otherwise replace them by $(a,d),(c,b)$, carrying their magnitudes. Every node's signed in- and out-degree is preserved exactly, the edge count stays 605, and reciprocity falls from $0.463$ to $0.20$--$0.22$.
\textbf{Edge-random.} 605 positions drawn uniformly without replacement from all $65^2$ entries, filled with a permutation of the biological signed weights (reciprocity $0.15$).
\textbf{Sign-/weight-shuffled.} Biological edge set; signs (respectively magnitudes) permuted among edges.
\textbf{Learned dense.} One free $65\times65$ matrix per stage, initialized from the dense control; four stages add 16,900 parameters. The graph-free encoder removes 85 latent-map parameters. The common stem and GroupNorm are retained, including cross-type normalization coupling.
\textbf{Hexagonal footprints.} Each typed edge's offsets $(u,v)$ with synapse counts are splatted to a $7{\times}7$ kernel via $x{=}u{+}v/2$, $y{=}v\sqrt3/2$ (bilinear), normalized to unit mass; for null edge sets the biological footprints are assigned by a seeded permutation.

\section{Datasets and splits}
\label{app:data}
Synthetic evaluation uses seed 777 and 200 ordered examples per family. Backgrounds are the first 200 entries in the 414-image authentic IMD2020 pool; donor selection can use the full pool. Each background is reused across families. Pixel metrics exclude ignore labels (255), but retain image borders. Training segmentation, boundary and auxiliary mask losses exclude a four-pixel border; the response-ranking term uses full feature maps.
The held-out experiment changes both operation and source dataset, so it does not isolate camera or source shift on its own.
CASIA\,v2 is split by union--find over the source identifiers in its file names, so all derivatives of a photograph fall into one split. Six misaligned Coverage masks are corrected by recovering their crop offsets (\cref{app:eval}).
Protocol B and Protocol C sources and splits are described in \cref{app:protb,app:ladder}.

\begin{table}[!htbp]
\centering\small
\fittable{\textwidth}{\begin{tabular}{@{}l l r r l@{}}
\toprule
Dataset & Manipulation type & \#Manip. & \#Auth. & Role \\
\midrule
CASIA v2 (train) & splice, copy-move & 4873 & 6842 & train \\
CASIA v2 (val) & splice, copy-move & 239 & 649 & val \\
CASIA v1$^\dagger$ & splice, copy-move & 920 & 790 & test \\
Columbia & splice (uncompressed) & 180 & 183 & test \\
Coverage & copy-move (similar objects) & 100 & 100 & test \\
IMD2020 & real-world, mixed & 2010 & 414 & test \\
CocoGlide & diffusion inpainting & 512 & 512 & test \\
Tampered-IC13 & scene text (box GT) & 178 & 55 & test \\
OSTF (9 generators) & scene-text editing & 971 & 1267 & leave-one-out test \\
\bottomrule
\end{tabular}}
\caption{Datasets for the synthetic and CASIA protocols: CASIA~\citep{dong2013casia}, Columbia~\citep{hsu2006columbia}, Coverage~\citep{wen2016coverage}, IMD2020~\citep{novozamsky2020imd2020}, CocoGlide~\citep{guillaro2023trufor}, Tampered-IC13~\citep{wang2022tamperedtext} and OSTF~\citep{qu2025ostf}. $^\dagger$CASIA\,v1 shares source photographs with CASIA\,v2.}
\label{tab:datasets}
\end{table}

\section{Interpolation control}
\label{app:interp}
Sub-pixel probes (Fourier or bicubic shifts) would themselves resample the image and could teach the model to detect the probe rather than the edit.
The main probes therefore use integer shifts with reflective padding, and inverse alignment interpolates only \emph{features}.
The half-pixel bicubic and Fourier variants are in \cref{tab:followup}; they also change the shift amplitude and the frame sequence, so they do not isolate the interpolation method on its own.

\section{Synthetic manipulation families}
\label{app:families}
Masks are a random ellipse, polygon (5--10 vertices) or rectangle covering 1--15\% of the crop, with optional Gaussian feathering (kernel 3/5/7).
\textbf{Splice}: donor crop from another photograph, optionally JPEG-re-encoded ($q\in[50,90]$) before blending.
\textbf{Copy--move}: the same image translated by up to a third of its size.
\textbf{Inpaint}: OpenCV Telea or Navier--Stokes inpainting of the mask.
\textbf{Resample}: region down/up-scaled by $\{0.5,0.7,1.4,2\}$ (bilinear) and back (bicubic).
\textbf{Blur}: Gaussian $\sigma\in[0.8,2]$.
\textbf{Noise}: Gaussian $\sigma\in[3,8]$ grey levels.
\textbf{Local JPEG}: region replaced by its $q\in[40,75]$ re-encoding.
\textbf{Text}: 2--7 random glyphs rendered in DejaVu Sans Bold with the local background colour; the mask is the dilated glyph mask. The edits behind the five-family scores had the red and blue channels of this colour swapped. Re-evaluated on corrected edits, the five-family held-out $F_1$ is $0.585$ for independent, $0.392$ for recurrent and $0.600$ for five-frame independent probing (reported: $0.617$, $0.432$, $0.633$); the static control was not re-evaluated. Over the four unaffected families the scores are $0.631$ (independent) and $0.190$ (static).
Benign perturbations for the edit-selectivity ratio (ESR): global JPEG 90, gamma $\in[0.9,1.1]$, blur $\sigma{=}0.5$, noise $\sigma{=}1$, $0.9\times$ resize round-trip.

\section{Hyper-parameters}
\label{app:hparams}
\Cref{tab:hparams} lists the settings shared by all runs of the synthetic probe, the CASIA-protocol full model and the scene-text model; Protocol B and C runs follow the schedules in \cref{app:protb,app:ladder}.
All use cosine decay, 5\% warm-up, weight decay 0.05, gradient clipping 1.0, EMA 0.999 and bf16 on NVIDIA A40/L40 GPUs.
\begin{table}[!htbp]
\centering\small
\fittable{\textwidth}{\begin{tabular}{@{}l l@{}}
\toprule
Encoder & $N{=}65$, $d{=}(1,2,4,8)$, $R{=}(1,2,2,2)$, gate init.\ $(\alpha,\beta,\gamma)=(1,0.25,0.5)$ \\
Probe decoder & widths (128,64,32,16), CRF channels (32,64,128,256) \\
Full model (CASIA prot.) & ConvNeXt-T~\citep{liu2022convnext}, channels (64,128,256,512), spatial gates \\
Optimizer & AdamW, wd 0.05, clip 1.0, cosine, 5\% warm-up \\
Probe & lr $10^{-3}$, 6k it., batch 16, $256^2$ \\
CASIA full & lr $2{\cdot}10^{-4}$ (backbone $2{\cdot}10^{-5}$), 15k it., batch 8, $384^2$ \\
Protocol B & as CASIA full, 24k it., $384^2$ \\
Protocol C & as CASIA full, 60k it., batch 8, $512^2$ \\
Text & init.\ from CASIA ckpt (nine-generator grid: mixture model), 8k it., batch 6, $384^2$, 2-layer TF, $d{=}256$ \\
Reference U-Net~\citep{ronneberger2015unet} & 20k it., masked-block reconstruction, authentic images only \\
EMA / precision & 0.999 / bf16 (metrics in fp32) \\
Loss weights & seg 1, bnd 0.3 (probe: 0), img 0.25, crf 0.3, rank 0.1, word/char 0.25 \\
\bottomrule
\end{tabular}}
\caption{Hyper-parameters.}
\label{tab:hparams}
\end{table}
\FloatBarrier

\section{Additional synthetic results}
\label{app:additional}
\Cref{tab:topologyfull} extends \cref{tab:topology} with seen-family scores, pixel AUC and the seen-to-held-out gap, and \cref{tab:dynamicsfull} extends \cref{tab:dynamics} with parameter counts, seen scores and two static controls on the null graphs. \Cref{tab:ablation} lists single-run ablations of the recurrent probe; replacing the ON/OFF stem with RGB input costs 0.067 held-out $F_1$, and biological hexagonal edge footprints and learnable magnitudes do not raise the observed mean.

\begin{figure}[!htbp]
\centering
\includegraphics[width=0.55\textwidth]{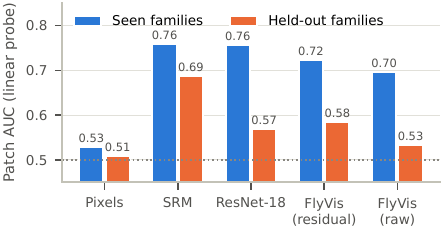}
\caption{Native FlyVis vs.\ frozen baselines (patch AUC, linear probe).}
\label{fig:phase1}
\end{figure}

\paragraph{Frozen FlyVis representations.}
Before training any localizer we checked, with frozen features and a linear probe, whether a pretrained FlyVis network~\citep{lappalainen2024connectome} separates edited from clean patches at all. Content-paired 31-pixel patches are mapped one pixel per ommatidium and summarized into 455-dimensional descriptors (\cref{fig:phase1,tab:phase1}). It does, but only weakly: on held-out families it matches an ImageNet ResNet-18 (patch AUC 0.585 vs.\ 0.569) and stays below SRM statistics~\citep{fridrich2012rich} (0.687). This motivated training the encoder end to end and probing it actively.

\begin{figure}[!htbp]
\centering
\includegraphics[width=\textwidth]{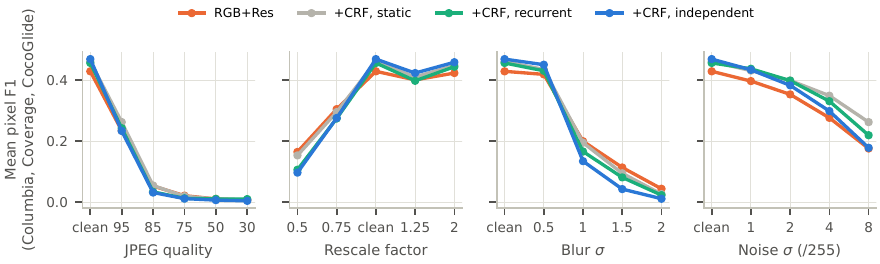}
\caption{\textbf{Whole-image test-time degradations} (mean pixel $F_1$ over Columbia, Coverage, CocoGlide; CASIA\,v2 training, seed 0; models as in \cref{tab:crossdataset}). These are global stress tests, not the local edits the probe is designed to expose. JPEG re-compression is catastrophic for every model. Under noise every model with a \crf branch stays at or above RGB+Res; under blur with $\sigma\ge1$ the independent model falls below it.}
\label{fig:robustness}
\end{figure}

\paragraph{Robustness and cost of the probes.}
\Cref{fig:robustness} shows whole-image test-time degradations for the CASIA-trained models: global JPEG re-compression reduces mean $F_1$ to about $0.05$ at quality 85 for every model, while under noise every model with a \crf branch stays at or above RGB+Res. \Cref{tab:efficiency} gives the cost of the probes: the recurrent full model takes 182\,ms versus 23\,ms per $512^2$ image for RGB+residual on an A40; the five-frame branch of the final model is far cheaper (\cref{app:cost}).
All image-manipulation results use threshold 0.5; validation-tuned thresholds are never substituted.

\begin{table}[!htbp]
\centering\small
\fittable{\textwidth}{\begin{tabular}{@{}l c ccc cc c@{}}
\toprule
Encoder graph & $n$ & Seen F1 & Held-out F1 & Held-out AUC & $\Delta$ vs.\ fly & $p_\text{Holm}$ & Gap$\downarrow$ \\
\midrule
Measured fly graph & 3 & 0.752{\scriptsize$\pm$0.046} & 0.432{\scriptsize$\pm$0.053} & 0.849 & -- & -- & 0.320 \\
Degree-preserving null & 3 & 0.729{\scriptsize$\pm$0.023} & 0.397{\scriptsize$\pm$0.046} & 0.831 & $-0.035$ & 1.000 & 0.332 \\
Edge-random null & 3 & 0.749{\scriptsize$\pm$0.041} & 0.415{\scriptsize$\pm$0.045} & 0.846 & $-0.017$ & 1.000 & 0.334 \\
Sign-shuffled & 2 & 0.731{\scriptsize$\pm$0.022} & 0.382{\scriptsize$\pm$0.071} & 0.824 & $-0.050$ & 1.000 & 0.349 \\
Weight-shuffled & 2 & 0.714{\scriptsize$\pm$0.001} & 0.374{\scriptsize$\pm$0.059} & 0.816 & $-0.058$ & 0.735 & 0.339 \\
Learned dense graph & 3 & 0.793{\scriptsize$\pm$0.052} & 0.468{\scriptsize$\pm$0.074} & 0.879 & $+0.036$ & 1.000 & 0.325 \\
\midrule
No graph ($\mathbf{W}{=}0$) & 2 & 0.713{\scriptsize$\pm$0.024} & 0.343{\scriptsize$\pm$0.042} & 0.799 & $-0.090$ & 0.021 & 0.370 \\
Dense CNN, param.-matched & 2 & 0.755{\scriptsize$\pm$0.002} & 0.299{\scriptsize$\pm$0.048} & 0.792 & $-0.134$ & 0.003 & 0.456 \\
Fly graph + bio. footprints & 1 & 0.734 & 0.354 & 0.799 & $-0.078$ & -- & 0.380 \\
Fly graph, learnable $|w|$ & 1 & 0.703 & 0.344 & 0.807 & $-0.088$ & -- & 0.359 \\
\bottomrule
\end{tabular}}
\caption{\textbf{Full recurrent graph controls}, including seen scores, pixel AUC and seen-to-held-out gap. Fixed graphs match parameters; learned dense and graph-free variants differ as described in \cref{sec:controls}.}
\label{tab:topologyfull}
\end{table}
\begin{table}[!htbp]
\centering\small
\fittable{\textwidth}{\begin{tabular}{@{}l c c c ccc c@{}}
\toprule
Probing regime & $K$ & $n$ & Params & Seen F1 & Held-out F1 & Held-out img.\ AUC & ESR \\
\midrule
Single frame ($K{=}1$), fly graph & 1 & 3 & 1.770M & 0.669{\scriptsize$\pm$0.050} & 0.229{\scriptsize$\pm$0.030} & 0.637 & 1.42 \\
9 identical frames (matched encoder budget) & 9 & 2 & 2.654M & 0.563{\scriptsize$\pm$0.004} & 0.199{\scriptsize$\pm$0.040} & 0.613 & 1.46 \\
\midrule
Recurrent micro-saccades, fly graph & 9 & 3 & 2.654M & 0.752{\scriptsize$\pm$0.046} & 0.432{\scriptsize$\pm$0.053} & 0.784 & 1.43 \\
\quad + shuffled temporal order & 9 & 1 & 2.654M & 0.722 & 0.373 & 0.734 & 1.33 \\
\quad + random $\pm$1 sequence (no return) & 9 & 1 & 2.654M & 0.716 & 0.353 & 0.738 & 1.49 \\
\midrule
Independent micro-saccades, fly graph & 9 & 3 & 2.654M & 0.851{\scriptsize$\pm$0.027} & 0.617{\scriptsize$\pm$0.045} & 0.897 & 1.30 \\
Independent micro-saccades, degree null & 9 & 3 & 2.654M & 0.855{\scriptsize$\pm$0.011} & 0.624{\scriptsize$\pm$0.008} & 0.898 & 1.33 \\
Independent micro-saccades, no graph & 9 & 2 & 2.653M & 0.863{\scriptsize$\pm$0.013} & 0.627{\scriptsize$\pm$0.019} & 0.908 & 1.18 \\
9 identical frames, degree null & 9 & 1 & 2.654M & 0.622 & 0.213 & 0.633 & 1.32 \\
9 identical frames, no graph & 9 & 1 & 2.653M & 0.616 & 0.214 & 0.620 & 1.33 \\
\bottomrule
\end{tabular}}
\caption{\textbf{Full probing-regime results.} Parameter counts come from saved model metadata. ESR (edit-selectivity ratio) is a descriptive edit-to-benign response ratio.}
\label{tab:dynamicsfull}
\end{table}
\begin{table}[!htbp]
\centering\small
\fittable{0.75\textwidth}{\begin{tabular}{@{}l c cc c@{}}
\toprule
Variant & $n$ & Seen F1 & Held-out F1 & $\Delta$ \\
\midrule
Full recurrent probe (fly graph, ON/OFF stem, 6 stats) & 3 & 0.752{\scriptsize$\pm$0.046} & 0.432{\scriptsize$\pm$0.053} & -- \\
\quad RGB stem instead of ON/OFF & 2 & 0.622{\scriptsize$\pm$0.024} & 0.365{\scriptsize$\pm$0.011} & $-0.067$ \\
\quad + biological hexagonal edge footprints & 1 & 0.734 & 0.354 & $-0.078$ \\
\quad + footprints on degree null & 1 & 0.681 & 0.324 & $-0.108$ \\
\quad learnable edge magnitudes (sign, mask fixed) & 1 & 0.703 & 0.344 & $-0.088$ \\
\quad + gradient-normalized response $F_\Delta/|\nabla F_0|$ & 1 & 0.728 & 0.370 & $-0.062$ \\
\quad + gradient-normalized response, degree null & 1 & 0.726 & 0.363 & $-0.069$ \\
\quad shuffled saccade order & 1 & 0.722 & 0.373 & $-0.059$ \\
\quad random $\pm1$ sequence & 1 & 0.716 & 0.353 & $-0.079$ \\
\bottomrule
\end{tabular}}
\caption{\textbf{Ablations} of the recurrent probe (held-out pixel $F_1$; single runs unless $n{>}1$).}
\label{tab:ablation}
\end{table}
\begin{table}[!htbp]
\centering\small
\fittable{0.8\textwidth}{\begin{tabular}{@{}l ccc c@{}}
\toprule
Frozen representation & Seen AUC & Held-out AUC & Text AUC & ESR \\
\midrule
Raw pixels (1024-d) & 0.530 & 0.509 & 0.530 & 6.79 \\
SRM statistics (90-d) & 0.759 & 0.687 & 0.645 & 1.42 \\
ResNet-18 ImageNet (512-d) & 0.758 & 0.569 & 0.646 & 3.42 \\
FlyVis model A, residual input (455-d) & 0.723 & 0.585 & 0.672 & 2.47 \\
FlyVis model B, residual input & 0.727 & 0.575 & 0.625 & 2.42 \\
FlyVis model A, raw input & 0.695 & 0.534 & 0.575 & 2.98 \\
FlyVis model B, raw input & 0.692 & 0.531 & 0.565 & 3.04 \\
\bottomrule
\end{tabular}}
\caption{\textbf{Frozen representations} on content-paired patches (logistic-regression probe; seen: splice, copy--move, inpaint; held-out: five families). ESR: edit-selectivity ratio.}
\label{tab:phase1}
\end{table}
\begin{table}[!htbp]
\centering\small
\fittable{\textwidth}{\begin{tabular}{@{}l c c c c@{}}
\toprule
Model & Params & Train step (s) & Peak mem.\ (GB) & Infer.\ 512$^2$ (ms) \\
\midrule
Probe, recurrent CRF ($K{=}9$) & 2.65M & 1.14 (16 @ 256$^2$) & 22.4 & 160 \\
Probe, independent CRF ($K{=}9$) & 2.65M & 1.26 (16 @ 256$^2$) & 21.4 & 75 \\
Probe, static ($K{=}1$) & 1.77M & 0.11 (16 @ 256$^2$) & 3.5 & 21 \\
RGB + Residual & 42.86M & 0.25 (6 @ 512$^2$) & 9.5 & 23 \\
RGB + Residual + CRF ($K{=}9$) & 48.54M & 1.93 (6 @ 512$^2$) & 41.6 & 182 \\
\bottomrule
\end{tabular}}
\caption{\textbf{Cost} of the probes on one A40 (bf16).}
\label{tab:efficiency}
\end{table}
\FloatBarrier

\section{Probing follow-ups}
\label{app:followup}
\Cref{tab:followup} collects the independent-probe follow-ups. The three-frame probe is $(0,+x,+y)$ and the five-frame probe $(0,+x,-x,+y,-y)$, with independent processing. The five-frame probe needs 5/9 of the encoder evaluations of the nine-frame one. The $\pm2$ and half-pixel variants use the same five-position pattern at different amplitudes. Canonical-plus-absolute-response and canonical-plus-log-variance use two statistics (1.946M parameters); the four-statistic variant without canonical content uses mean, log-variance, absolute response and maximum (2.300M) and scores $\NoCanonicalFone$. Both are smaller than the six-statistic reference (2.654M), so capacity changes along with the statistics.

The frozen-random control fixes the initialized encoder and trains the response projection and decoder. Anti-aliasing replaces stride-2 convolutions with stride-1 convolutions followed by a fixed binomial $[1,2,1]^2/16$ blur-and-subsample operator~\citep{zhang2019shiftinvariant}, retaining the learned parameter count. Their two-run held-out scores are $\FrozenFone$ and $\AntialiasFone$. Neither an untrained encoder nor smoother downsampling is enough: the encoder has to learn its shift sensitivity. With independent frames, edge-random and learned-dense graphs score 0.644 and 0.655 (two runs each) and the dense CNN 0.543 (one run).

\Cref{tab:resnetprobe} replaces our encoder with an ImageNet ResNet-18 and compares nine independent shifted frames with nine identical ones. Independent probing adds $\RnIndStaHODelta$ $\RnIndStaHOCI$ held-out $F_1$. This comparison uses the four held-out families of \cref{app:flybrain} (rendered text excluded), so its absolute scores are not comparable with the five-family scores above. Seen-family and real-image scores do not change detectably.
\begin{table}[!htbp]
\centering\small
\fittable{0.8\textwidth}{\begin{tabular}{@{}l c c cc@{}}
\toprule
Independent-probe variant & $K$ & $n$ & Seen F1 & Held-out F1 \\
\midrule
Integer $\pm1$, $K=9$ (reference) & 9 & 3 & 0.851{\scriptsize$\pm$0.027} & 0.617{\scriptsize$\pm$0.045} \\
Integer $+x,+y$, $K=3$ & 3 & 2 & 0.829{\scriptsize$\pm$0.023} & 0.586{\scriptsize$\pm$0.041} \\
Integer $\pm x,\pm y$, $K=5$ & 5 & 2 & 0.862{\scriptsize$\pm$0.000} & 0.633{\scriptsize$\pm$0.001} \\
Integer $\pm2$, $K=5$ & 5 & 1 & 0.789 & 0.435 \\
Bicubic $\pm0.5$, $K=5$ & 5 & 1 & 0.835 & 0.608 \\
Fourier $\pm0.5$, $K=5$ & 5 & 1 & 0.798 & 0.543 \\
Canonical + mean absolute response & 9 & 1 & 0.698 & 0.334 \\
Canonical + log-variance & 9 & 1 & 0.858 & 0.673 \\
Response statistics without canonical & 9 & 1 & 0.845 & 0.561 \\
Frozen random encoder & 9 & 2 & 0.426{\scriptsize$\pm$0.006} & 0.266{\scriptsize$\pm$0.006} \\
Anti-aliased downsampling & 9 & 2 & 0.740{\scriptsize$\pm$0.025} & 0.296{\scriptsize$\pm$0.001} \\
Independent, edge-random graph & 9 & 2 & 0.866{\scriptsize$\pm$0.022} & 0.644{\scriptsize$\pm$0.028} \\
Independent, learned dense graph & 9 & 2 & 0.867{\scriptsize$\pm$0.019} & 0.655{\scriptsize$\pm$0.023} \\
Independent, dense CNN & 9 & 1 & 0.853 & 0.543 \\
\bottomrule
\end{tabular}}
\caption{\textbf{Independent probing follow-ups.} Mean$\pm$sample standard deviation; $n$ counts completed runs.}
\label{tab:followup}
\end{table}
\begin{table}[!htbp]
\centering\small
\fittable{0.85\textwidth}{\begin{tabular}{@{}l c c c c@{}}
\toprule
ResNet-18 encoder & Runs & Held-out synthetic F1 & Seen synthetic F1 & Real F1 \\
\midrule
Independent frames ($K{=}9$) & 3 & 0.405 $\pm$ 0.028 & 0.920 $\pm$ 0.013 & 0.179 $\pm$ 0.010 \\
9 identical frames & 3 & 0.295 $\pm$ 0.011 & 0.915 $\pm$ 0.001 & 0.171 $\pm$ 0.010 \\
\midrule
Difference & & $+0.110$ [+0.080, +0.143] & $+0.006$ [-0.008, +0.019] & $+0.008$ [-0.007, +0.024] \\
\bottomrule
\end{tabular}}
\caption{\textbf{Probing with an ImageNet ResNet-18 encoder} (synthetic probe setup, three runs each, mean $\pm$ s.d.). Held-out synthetic: resample, blur, noise, local JPEG; seen: splice, copy-move, inpainting; real: Columbia, Coverage, CocoGlide. Difference: independent minus identical frames, 95\% bootstrap CI.}
\label{tab:resnetprobe}
\end{table}
\FloatBarrier

\section{Fusion interventions and gate measurement}
\label{app:fusion}
On the CASIA protocol, low response-gate values suggested that feature suppression might limit the response branch. Dropout independently zeros each branch per training example with probability 0.3, retaining at least one. Late fusion combines the ordinary fused mask logits and a separately supervised \crf-only decoder with equal weights; its additional pixel loss has weight 0.5. The gate-floor regularizer has weight 0.5 and target 0.2; it is a penalty rather than a hard constraint. These runs use independent probing and otherwise keep the CASIA training schedule. They reach $\DropoutFone$, $\LateFone$ and $\FloorFone$ (\cref{tab:gatefix}, per dataset in \cref{tab:gatefixds}); none of the remedies separates the response model from RGB+Res on this small protocol, and the gate-floor run has a near-one \crf gate without a higher score.
Training gates are sigmoid outputs at stride 16, averaged over logged minibatches in the final 1,000 training iterations. They describe training-time gate use, not the evaluation of the selected EMA checkpoint, and do not sum to one. Late fusion preserves an additional ungated \crf path.
\begin{table}[!htbp]
\centering\small
\fittable{0.8\textwidth}{\begin{tabular}{@{}l c c c c@{}}
\toprule
Configuration & $n$ & OOD F1 & $\Delta$ & CRF gate \\
\midrule
RGB+Res & 3 & 0.435{\scriptsize$\pm$0.016} & $+0.000$ & -- \\
+ independent CRF & 3 & 0.442{\scriptsize$\pm$0.020} & $+0.007$ & 0.333 \\
+ branch dropout ($p=0.3$) & 3 & 0.438{\scriptsize$\pm$0.034} & $+0.003$ & 0.273 \\
+ late fusion ($\alpha=0.5$) & 3 & 0.431{\scriptsize$\pm$0.003} & $-0.004$ & 0.374 \\
+ gate-floor penalty & 1 & 0.425 & $-0.011$ & 1.000 \\
RGB+Res + dropout & 1 & 0.432 & $-0.004$ & -- \\
\bottomrule
\end{tabular}}
\caption{\textbf{Completed fusion remedies.} OOD pixel $F_1$ and difference to RGB+Res. Gate is the mean training sigmoid at stride 16 over the final 1,000 iterations, averaged over runs; gates are independent, not normalized mixture weights. Late fusion bypasses this gate through an additional decoder.}
\label{tab:gatefix}
\end{table}
\begin{table}[!htbp]
\centering\small
\fittable{\textwidth}{\begin{tabular}{@{}l c ccccc c@{}}
\toprule
Model (train: CASIA v2) & $n$ & CASIA v1$^\dagger$ & Columbia & Coverage & IMD2020 & CocoGlide & OOD avg. \\
\midrule
RGB+Res & 3 & \textbf{0.407{\scriptsize$\pm$0.004}} & 0.574{\scriptsize$\pm$0.053} & 0.378{\scriptsize$\pm$0.028} & 0.430{\scriptsize$\pm$0.007} & 0.359{\scriptsize$\pm$0.025} & 0.435{\scriptsize$\pm$0.016} \\
+ independent CRF & 3 & 0.403{\scriptsize$\pm$0.006} & \textbf{0.596{\scriptsize$\pm$0.039}} & 0.392{\scriptsize$\pm$0.028} & 0.428{\scriptsize$\pm$0.001} & 0.352{\scriptsize$\pm$0.023} & \textbf{0.442{\scriptsize$\pm$0.020}} \\
+ branch dropout ($p=0.3$) & 3 & 0.390{\scriptsize$\pm$0.007} & 0.553{\scriptsize$\pm$0.012} & 0.380{\scriptsize$\pm$0.091} & 0.426{\scriptsize$\pm$0.002} & 0.393{\scriptsize$\pm$0.038} & 0.438{\scriptsize$\pm$0.034} \\
+ late fusion ($\alpha=0.5$) & 3 & 0.401{\scriptsize$\pm$0.024} & 0.537{\scriptsize$\pm$0.031} & 0.384{\scriptsize$\pm$0.043} & 0.425{\scriptsize$\pm$0.014} & 0.378{\scriptsize$\pm$0.019} & 0.431{\scriptsize$\pm$0.003} \\
+ gate-floor penalty & 1 & 0.399 & 0.513 & \textbf{0.404} & \textbf{0.437} & 0.344 & 0.425 \\
RGB+Res + dropout & 1 & 0.387 & 0.498 & 0.400 & 0.407 & \textbf{0.422} & 0.432 \\
\bottomrule
\end{tabular}}
\caption{Fusion remedies by dataset. Bold marks the largest observed mean, not statistical significance; two diagnostic configurations have one run.}
\label{tab:gatefixds}
\end{table}
\FloatBarrier

\section{Broader-data Protocol B comparison}
\label{app:protb}
Training sources follow the CAT-Net dataset mixture~\citep{kwon2022catnet}, including FantasticReality~\citep{kniaz2019fantastic} and compressed RAISE~\citep{dangnguyen2015raise}, with our own sampling and validation split. The additional test sources include AutoSplice~\citep{jia2023autosplice}, TGIF~\citep{mareen2024tgif}, So-Fake-OOD~\citep{huang2025sofake}, KORUS~\citep{korus2017multiscale}, RTM~\citep{luo2025rtm} and the SD-inpaint evaluation split~\citep{xu2025sdinpaint}. Our TGIF evaluation uses the original four subsets, not the later TGIF2 extension.
Concretely, Protocol B combines CASIA\,v2, FantasticReality, IMD2020, tampCOCO and authentic compRAISE images: 114,872 training and 4,170 validation manifest entries. CASIA retains its source-grouped split; the other sources use a deterministic 3\% group-hash validation split, with no shared manifest group IDs. IMD2020 is a training source here and is not a Protocol B test set. Both models train for 24k iterations with the main full-model optimizer and crop/batch settings. Three runs per model are complete on the same test images. The RGB+residual model has 42.86M parameters; adding independent \crf and its auxiliary losses raises this to 48.54M, so this comparison does not isolate response probing. Thirteen datasets have masked edits; the local DSO-1~\citep{decarvalho2013dso} copy lacks masks and is excluded from the pixel-$F_1$ macro average. CASIA\,v1 is retained descriptively, so this average is not a strictly source-disjoint OOD metric.

The equal-weighted mean across these thirteen datasets is $\ProtocolBBase$ for RGB+residual and $\ProtocolBCRF$ with independent \crf ($\Delta=\ProtocolBDelta$, 95\% hierarchical interval $\ProtocolBCI$). The bootstrap samples runs independently and then samples common manipulated-image IDs within each dataset. The interval just includes zero (\cref{tab:protb}). These are our first Protocol B runs (nine-frame \crf), trained before we stopped applying weight decay to one-dimensional parameters such as gates, normalization scales and biases; with the corrected optimizer, the three-frame reference models of \cref{app:pbvariants} place the two within 0.003 (0.340 vs.\ 0.337, \cref{tab:pblovasz}). On its own, this comparison shows neither a gain nor equivalence.
\begin{table}[!htbp]
\centering\small
\fittable{\textwidth}{\begin{tabular}{@{}l r c c c@{}}
\toprule
Dataset & Masked & RGB+Res & + independent CRF & $\Delta$ \\
\midrule
AutoSplice & 1200 & 0.309{\scriptsize$\pm$0.019} & 0.315{\scriptsize$\pm$0.026} & +0.007 \\
CASIA v1$^\dagger$ & 920 & 0.723{\scriptsize$\pm$0.007} & 0.736{\scriptsize$\pm$0.005} & +0.014 \\
CocoGlide & 512 & 0.432{\scriptsize$\pm$0.016} & 0.433{\scriptsize$\pm$0.027} & +0.001 \\
Columbia & 180 & 0.876{\scriptsize$\pm$0.002} & 0.875{\scriptsize$\pm$0.010} & -0.002 \\
Coverage & 100 & 0.576{\scriptsize$\pm$0.024} & 0.591{\scriptsize$\pm$0.017} & +0.015 \\
DSO-1 & 0 & -- & -- & -- \\
KORUS & 220 & 0.338{\scriptsize$\pm$0.009} & 0.344{\scriptsize$\pm$0.018} & +0.006 \\
RTM & 1203 & 0.069{\scriptsize$\pm$0.002} & 0.073{\scriptsize$\pm$0.004} & +0.004 \\
SD-inpaint & 1000 & 0.138{\scriptsize$\pm$0.010} & 0.145{\scriptsize$\pm$0.007} & +0.008 \\
So-Fake-OOD & 1198 & 0.193{\scriptsize$\pm$0.026} & 0.204{\scriptsize$\pm$0.021} & +0.011 \\
TGIF-PSsp & 600 & 0.425{\scriptsize$\pm$0.016} & 0.454{\scriptsize$\pm$0.022} & +0.029 \\
TGIF-SD2fr & 600 & 0.019{\scriptsize$\pm$0.003} & 0.019{\scriptsize$\pm$0.003} & +0.000 \\
TGIF-SD2sp & 600 & 0.197{\scriptsize$\pm$0.013} & 0.202{\scriptsize$\pm$0.017} & +0.005 \\
TGIF-SDXLfr & 600 & 0.077{\scriptsize$\pm$0.001} & 0.075{\scriptsize$\pm$0.006} & -0.002 \\
\bottomrule
\end{tabular}}
\caption{\textbf{Protocol B pixel $F_1$ by dataset.} Each model has three runs; entries are mean$\pm$sample standard deviation. $\Delta$ is the difference between model means. Masks are unavailable in the local DSO-1 copy, so its pixel $F_1$ is excluded from the thirteen-dataset macro average.}
\label{tab:protb}
\end{table}
\FloatBarrier

\section{Protocol B variants}
\label{app:pbvariants}
These runs use the Protocol B recipe above (24k iterations, $384^2$ crops, batch 8) with three runs per configuration. Each change is applied to both RGB+Res and an RGB+Res model with independent three-frame \crf ($(0,+x,+y)$), so a gain is not credited to the response branch alone. The study trains its own reference models, so its reference rows differ slightly from \cref{tab:protb}. Every variant is also evaluated on NIST16, giving $\PBVarDatasets$ masked datasets; CASIA\,v1 remains a near-ID descriptive set.

\emph{Attention.} Global self-attention applies two pre-norm transformer layers (8 heads) to the fused features at strides 8 and 16 with sinusoidal positions. Cross-branch attention fusion lets each branch's tokens attend to the other branches' tokens at each scale. Frame attention replaces fixed \crf statistics with a learned per-location softmax over aligned frames using $[\tilde\Hb_k, |\tilde\Hb_k-\tilde\Hb_0|]$. A first series added these modules through a zero-initialized scalar residual gate; the gate received no gradient while closed and stayed at zero under weight decay, and its models scored $\PBAMin$--$\PBAMax$. The reported series uses a per-channel LayerScale initialized at 0.1~\citep{touvron2021cait}.

\emph{Other changes.} DINOv2 ViT-B/14~\citep{oquab2024dinov2} replaces ConvNeXt-T; four evenly spaced blocks are read at the patch stride and resampled to strides 4--32. The Lovász hinge~\citep{berman2018lovasz} is added to the pixel objective with weight 0.5. The mask-aware image head pools average and maximum features together with the maximum, top-1\%/top-10\% mean logit and mean probability of the predicted mask. Hard negatives are the 20\% of authentic training images with the highest predicted-positive pixel fraction, ranked separately by the seed-0 RGB+Res and \crf checkpoints and rank-averaged, then oversampled threefold.

The paired bootstrap follows the Protocol B procedure and Holm adjustment covers the fourteen variant-versus-reference comparisons. Lovász is the only change with a positive Holm-adjusted difference for both models, and it helps the \crf model more ($\LovCRFDelta$ vs.\ $\LovRGBDelta$). DINOv2 reduces the macro mean for both ($\DinoRGBDelta$/$\DinoCRFDelta$) and hard negatives for RGB+Res; the mask-aware head changes it by $\MheadRGBDelta$/$\MheadCRFDelta$. Attention variants change it by $\AttnMinDelta$ to $\AttnMaxDelta$; the decrease from cross-branch fusion in RGB+Res survives adjustment, and no attention variant improves the \crf model detectably. Multi-scale test-time augmentation (scales 0.75/1/1.25) lowers the macro mean by about 0.024 in all six runs and is not used. \Cref{tab:pblovasz} breaks the Lovász gain down by dataset: it is largest on AutoSplice, CocoGlide and the TGIF splice subsets.
\begin{table}[!htbp]
\centering\small
\fittable{\textwidth}{\begin{tabular}{@{}l r c c c c c@{}}
\toprule
Variant & Params & $n$ & Masked F1 & $\Delta$ [95\% CI] & Pixel AUC & Image AUC \\
\midrule
\multicolumn{7}{@{}l}{\textit{RGB+Res}} \\
\quad reference & 42.9M & 3 & 0.340{\scriptsize$\pm$0.002} & -- & 0.807 & 0.730 \\
\quad + global self-attention & 48.1M & 3 & 0.333{\scriptsize$\pm$0.006} & $-0.007$ {\scriptsize[-0.014, -0.000]} & 0.799 & 0.727 \\
\quad + cross-branch attention fusion & 45.5M & 3 & 0.328{\scriptsize$\pm$0.008} & $-0.012$ {\scriptsize[-0.021, -0.005]}$^\ast$ & 0.796 & 0.726 \\
\quad + global + cross-branch attention & 50.8M & 3 & 0.333{\scriptsize$\pm$0.007} & $-0.007$ {\scriptsize[-0.015, -0.000]} & 0.799 & 0.730 \\
\quad DINOv2 ViT-B/14 backbone & 101.8M & 3 & 0.311{\scriptsize$\pm$0.002} & $-0.030$ {\scriptsize[-0.038, -0.022]}$^\ast$ & 0.803 & 0.683 \\
\quad + Lovász loss (0.5) & 42.9M & 3 & 0.356{\scriptsize$\pm$0.006} & $+0.015$ {\scriptsize[+0.009, +0.022]}$^\ast$ & 0.799 & 0.718 \\
\bottomrule
\end{tabular}}
\caption{\textbf{Protocol B variants}, three runs each. Masked F1 equally weights $\PBVarDatasets$ datasets; $\Delta$ is the paired-bootstrap difference to the branch reference with 95\% interval, and $^\ast$ marks Holm-adjusted $p<0.05$ over fourteen comparisons. Pixel and image AUC are dataset means.}
\label{tab:pbvariants}
\end{table}
\begin{table}[!htbp]
\centering\small
\fittable{0.8\textwidth}{\begin{tabular}{@{}l cc cc@{}}
\toprule
 & \multicolumn{2}{c}{RGB+Res} & \multicolumn{2}{c}{+ CRF ($K{=}3$)} \\
\cmidrule(lr){2-3}\cmidrule(l){4-5}
Dataset & reference & + Lovász & reference & + Lovász \\
\midrule
AutoSplice & 0.309{\scriptsize$\pm$0.017} & 0.364{\scriptsize$\pm$0.005} & 0.296{\scriptsize$\pm$0.033} & 0.394{\scriptsize$\pm$0.012} \\
CASIA v1$^\dagger$ & 0.730{\scriptsize$\pm$0.007} & 0.749{\scriptsize$\pm$0.008} & 0.733{\scriptsize$\pm$0.009} & 0.753{\scriptsize$\pm$0.009} \\
CocoGlide & 0.429{\scriptsize$\pm$0.023} & 0.460{\scriptsize$\pm$0.011} & 0.420{\scriptsize$\pm$0.035} & 0.487{\scriptsize$\pm$0.003} \\
Columbia & 0.880{\scriptsize$\pm$0.007} & 0.872{\scriptsize$\pm$0.015} & 0.882{\scriptsize$\pm$0.011} & 0.885{\scriptsize$\pm$0.005} \\
Coverage & 0.593{\scriptsize$\pm$0.019} & 0.606{\scriptsize$\pm$0.028} & 0.569{\scriptsize$\pm$0.030} & 0.608{\scriptsize$\pm$0.011} \\
KORUS & 0.340{\scriptsize$\pm$0.007} & 0.350{\scriptsize$\pm$0.012} & 0.334{\scriptsize$\pm$0.015} & 0.358{\scriptsize$\pm$0.007} \\
\bottomrule
\end{tabular}}
\caption{Per-dataset pixel $F_1$ of the Lovász variants, three runs each.}
\label{tab:pblovasz}
\end{table}
\FloatBarrier

\section{Protocol C improvement ladder}
\label{app:ladder}
Every step trains for 60k iterations at $512^2$ (batch 8, 480k samples) with the full-model optimizer and two runs. The baseline uses all Protocol B sources with the mixture weights CASIA\,v2 0.15, FantasticReality 0.15, IMD2020 0.08, tampCOCO 0.45 and compRAISE 0.17. The augmentation step adds whole-image post-processing after manipulation: resizing ($p=0.3$, scale 0.5--1.5), JPEG ($p=0.5$, quality 50--100), Gaussian blur ($p=0.15$, $\sigma$ 0.3--1.2) and noise ($p=0.15$, std 1--5). The data step adds MIML~\citep{qu2024miml}, DEFACTO~\citep{mahfoudi2019defacto} and the official training splits of SD-inpaint, RTM and the TGIF SD2 and Photoshop subsets; TGIF SDXL, GLIDE~\citep{nichol2021glide} (CocoGlide), So-Fake and all classical test sets stay out of training. TGIF test images share no source-image group with TGIF training images. The noise step adds the frozen self-supervised noise fingerprint of \cref{sec:full}. The attention step adds stride-16 copy--move self-correlation and global self-attention. The PVT step replaces the backbone by PVT-v2-B3~\citep{wang2022pvtv2}. The \crf step adds an independent \crf with $K=5$, canonical plus log-variance statistics and auxiliary weights 0.3/0.1. Ensembles average the two runs' logits with horizontal-flip test-time averaging; they do not change held-out $F_1$ detectably.

\Cref{tab:ladderfull} adds seen-generator differences and CASIA\,v1 to \cref{tab:ladder}, and \cref{tab:ladderdatasets} gives every dataset. The order is fixed, so each $\Delta$ measures one addition given the earlier ones. Augmentation was evaluated only on clean test images. Training gates (\cref{tab:laddergates}) vary by orders of magnitude between runs of the same step, so no single run's gate pattern is representative. The \crf gate is near-closed in one original \crf-step run, and after the audit it is fully open in two of the four retrained runs.

\paragraph{Module usage.} Saved checkpoints confirm that every ladder module is present and trained: the noise network stays at its pretrained weights (maximum drift $1.8\times10^{-5}$, from EMA rounding) and the context modules learn non-zero per-channel scales (\cref{tab:ladderscales}).
Their learned scales are modest: from the attention step to the corrected \crf model, global-attention scales are 0.04--0.07 at stride 8 and at most 0.024 at stride 16, and self-correlation scales 0.007--0.019. At stride 16, the only logged level, the RGB gate is near one and the residual and noise gates are below 0.03 in most runs; lower-level gates, where the response statistics enter at finer strides, were not logged. This is consistent with the held-out effects of these steps in \cref{tab:ladder}.
\begin{table}[!htbp]
\centering\small
\fittable{\linewidth}{\begin{tabular}{@{}l r c c c c c c c@{}}
\toprule
Model & Params & $n$ & Held-out F1 & $\Delta$ held-out [95\% CI] & Seen-gen.\ F1 & $\Delta$ seen-gen.\ [95\% CI] & CASIA v1$^\dagger$ & Image AUC \\
\midrule
RGB+Res baseline; all Protocol B sources, 512 px, 60k it. & 43M & 2 & 0.389{\scriptsize$\pm$0.009} & -- & 0.175{\scriptsize$\pm$0.000} & -- & 0.728 & 0.727 \\
+ global post-processing augmentation & 43M & 2 & 0.338{\scriptsize$\pm$0.005} & $-0.051$ {\scriptsize[-0.065, -0.036]} & 0.107{\scriptsize$\pm$0.003} & $-0.068$ {\scriptsize[-0.075, -0.061]} & 0.782 & 0.699 \\
+ MIML, DEFACTO, SD-inpaint, TGIF, RTM train & 43M & 2 & 0.524{\scriptsize$\pm$0.003} & $+0.186$ {\scriptsize[+0.173, +0.200]} & 0.509{\scriptsize$\pm$0.000} & $+0.402$ {\scriptsize[+0.392, +0.412]} & 0.776 & 0.847 \\
+ frozen self-supervised noise fingerprint & 48M & 2 & 0.518{\scriptsize$\pm$0.007} & $-0.006$ {\scriptsize[-0.015, +0.004]} & 0.512{\scriptsize$\pm$0.001} & $+0.004$ {\scriptsize[+0.000, +0.008]} & 0.772 & 0.847 \\
+ self-correlation, global self-attention & 56M & 2 & 0.511{\scriptsize$\pm$0.003} & $-0.007$ {\scriptsize[-0.017, +0.002]} & 0.508{\scriptsize$\pm$0.008} & $-0.004$ {\scriptsize[-0.013, +0.004]} & 0.769 & 0.841 \\
PVT-v2-B3 backbone & 73M & 2 & 0.535{\scriptsize$\pm$0.000} & $+0.023$ {\scriptsize[+0.012, +0.035]} & 0.496{\scriptsize$\pm$0.004} & $-0.012$ {\scriptsize[-0.023, -0.001]} & 0.807 & 0.843 \\
+ independent CRF ($K{=}5$, canonical + log-var.) & 77M & 2 & 0.537{\scriptsize$\pm$0.004} & $+0.002$ {\scriptsize[-0.005, +0.009]} & 0.504{\scriptsize$\pm$0.002} & $+0.009$ {\scriptsize[+0.003, +0.014]} & 0.812 & 0.845 \\
\midrule
+PVT, two-run ensemble + flip TTA & 146M & 1 & 0.538 & $+0.003$ {\scriptsize[-0.001, +0.007]} & 0.499 & $+0.003$ {\scriptsize[-0.002, +0.008]} & 0.817 & 0.853 \\
+CRF, two-run ensemble + flip TTA & 154M & 1 & 0.537 & $-0.000$ {\scriptsize[-0.006, +0.007]} & 0.508 & $+0.003$ {\scriptsize[+0.000, +0.007]} & 0.819 & 0.855 \\
\bottomrule
\end{tabular}}
\caption{\textbf{Protocol C ladder} with seen-generator differences and CASIA\,v1. Paired bootstrap as in \cref{tab:pbvariants}; Holm adjustment covers the six sequential steps within each dataset group. Rows from +Data on use the original (pre-audit) sampler; see \cref{app:audit}.}
\label{tab:ladderfull}
\end{table}
\begin{table}[!htbp]
\centering\small
\fittable{\textwidth}{\begin{tabular}{@{}l ccccccccc@{}}
\toprule
Dataset & Baseline & +Aug. & +Data & +Noise & +Attn. & +PVT & +CRF & +PVT ens. & +CRF ens. \\
\midrule
\multicolumn{10}{@{}l}{\textit{Held-out}} \\
Columbia & 0.898 & 0.906 & 0.887 & 0.884 & 0.881 & 0.939 & 0.941 & \textbf{0.947} & 0.941 \\
Coverage & 0.594 & 0.519 & 0.663 & 0.637 & 0.605 & 0.666 & 0.664 & \textbf{0.686} & 0.671 \\
CocoGlide & 0.398 & 0.248 & \textbf{0.644} & 0.633 & 0.635 & 0.598 & 0.590 & 0.594 & 0.586 \\
So-Fake-OOD & 0.199 & 0.101 & 0.253 & 0.246 & 0.246 & 0.321 & 0.304 & \textbf{0.321} & 0.307 \\
TGIF-SDXLfr & 0.056 & 0.067 & \textbf{0.302} & 0.284 & 0.279 & 0.244 & 0.255 & 0.242 & 0.250 \\
AutoSplice & 0.226 & 0.204 & 0.522 & \textbf{0.538} & 0.506 & 0.502 & 0.523 & 0.494 & 0.507 \\
KORUS & 0.340 & 0.275 & 0.426 & 0.431 & 0.426 & 0.474 & \textbf{0.484} & 0.474 & 0.483 \\
NIST16 & 0.403 & 0.387 & 0.494 & 0.492 & 0.510 & 0.532 & 0.534 & 0.543 & \textbf{0.549} \\
\multicolumn{10}{@{}l}{\textit{Seen generator (Protocol C)}} \\
SD-inpaint & 0.144 & 0.130 & 0.738 & 0.743 & 0.745 & 0.740 & 0.760 & 0.746 & \textbf{0.766} \\
RTM & 0.067 & 0.067 & 0.134 & 0.140 & 0.138 & 0.176 & 0.183 & 0.178 & \textbf{0.190} \\
TGIF-PSsp & 0.429 & 0.181 & 0.780 & \textbf{0.788} & 0.783 & 0.758 & 0.758 & 0.761 & 0.760 \\
TGIF-SD2sp & 0.224 & 0.143 & 0.785 & \textbf{0.789} & 0.782 & 0.718 & 0.729 & 0.730 & 0.738 \\
TGIF-SD2fr & 0.010 & 0.014 & \textbf{0.107} & 0.102 & 0.092 & 0.087 & 0.092 & 0.080 & 0.085 \\
\multicolumn{10}{@{}l}{\textit{Near-ID}} \\
CASIA v1$^\dagger$ & 0.728 & 0.782 & 0.776 & 0.772 & 0.769 & 0.807 & 0.812 & 0.817 & \textbf{0.819} \\
\bottomrule
\end{tabular}}
\caption{Protocol C pixel $F_1$ by dataset, mean over runs. Bold marks the largest observed mean, not significance.}
\label{tab:ladderdatasets}
\end{table}
\begin{table}[!htbp]
\centering\small
\fittable{\linewidth}{\begin{tabular}{@{}l c c c c@{}}
\toprule
Model & RGB & Residual & Noise & CRF \\
\midrule
Baseline & 0.17 / 0.90 & $1.7{\times}10^{-9}$ / $1.4{\times}10^{-5}$ & -- & -- \\
+Aug. & 0.87 / 0.93 & $1.0{\times}10^{-6}$ / $7.7{\times}10^{-7}$ & -- & -- \\
+Data & 0.89 / 0.96 & $1.2{\times}10^{-5}$ / $1.8{\times}10^{-3}$ & -- & -- \\
+Noise & 0.93 / 0.96 & $3.5{\times}10^{-6}$ / $2.2{\times}10^{-5}$ & $3.3{\times}10^{-4}$ / 0.02 & -- \\
+Attn. & 0.91 / 0.93 & $7.8{\times}10^{-3}$ / $4.8{\times}10^{-3}$ & $3.7{\times}10^{-3}$ / $4.7{\times}10^{-4}$ & -- \\
+PVT & 0.99 / 1.00 & 1.00 / 0.02 & 0.03 / $1.4{\times}10^{-4}$ & -- \\
+CRF & 1.00 / 1.00 & $4.3{\times}10^{-7}$ / 0.97 & $4.3{\times}10^{-4}$ / 0.03 & $4.6{\times}10^{-6}$ / 0.03 \\
+CRF (audited) & 1.00 / 0.94 / 0.99 / 0.99 & $3.0{\times}10^{-6}$ / $1.1{\times}10^{-7}$ / $4.8{\times}10^{-6}$ / $2.3{\times}10^{-5}$ & 1.00 / $9.8{\times}10^{-4}$ / $1.3{\times}10^{-3}$ / $2.1{\times}10^{-7}$ & 1.00 / 1.00 / $7.6{\times}10^{-7}$ / $5.8{\times}10^{-7}$ \\
+CRF + Lovász (audited) & 1.00 / 1.00 & $1.3{\times}10^{-7}$ / $3.9{\times}10^{-8}$ & $5.8{\times}10^{-5}$ / 0.08 & $2.9{\times}10^{-7}$ / $1.1{\times}10^{-8}$ \\
\bottomrule
\end{tabular}}
\caption{Mean stride-16 training gate over the final 1,000 iterations, run 0 / run 1. Gates are independent sigmoids, not mixture weights.}
\label{tab:laddergates}
\end{table}
\begin{table}[!htbp]
\centering\small
\fittable{0.85\textwidth}{\begin{tabular}{@{}l c c c c@{}}
\toprule
Model & Global attn.\ (s8) & Global attn.\ (s16) & Self-corr.\ (s16) & Noise-net drift \\
\midrule
+Attn. & 0.065 / 0.060 & 0.024 / 0.021 & 0.016 / 0.017 & $1.8{\times}10^{-5}$ \\
+PVT & 0.059 / 0.056 & 0.004 / 0.006 & 0.008 / 0.007 & $1.8{\times}10^{-5}$ \\
+CRF & 0.050 / 0.058 & 0.008 / 0.006 & 0.008 / 0.008 & $1.8{\times}10^{-5}$ \\
+CRF (audited) & 0.050 / 0.056 / 0.055 / 0.042 & 0.006 / 0.004 / 0.006 / 0.006 & 0.012 / 0.019 / 0.008 / 0.009 & $1.8{\times}10^{-5}$ \\
+CRF + Lovász (audited) & 0.032 / 0.024 & 0.015 / 0.007 & 0.013 / 0.008 & $1.8{\times}10^{-5}$ \\
\bottomrule
\end{tabular}}
\caption{Mean absolute LayerScale of the context modules (run 0 / run 1; initialized at 0.1) and maximum drift of the frozen noise network from its pretrained weights, read from the saved EMA checkpoints.}
\label{tab:ladderscales}
\end{table}
\FloatBarrier

\section{Implementation audit and corrected reruns}
\label{app:audit}
A code audit found two issues that affect only the Protocol B variant study and the Protocol C ladder.
\begin{enumerate}
\item \textbf{Repeated draws reused one augmentation.} With source-mixture sampling, each Protocol C run draws 480k samples with replacement within one sampler pass, and the crop and augmentation seed depended only on the image index, so repeated draws of an image (about 10 for IMD2020, 4 for CASIA\,v2) reused the same crop. A sampler wrapper now encodes the draw count so each repeat gets a fresh crop. Protocol B and CASIA runs sample without replacement and are unaffected.
\item \textbf{Positional term in attention values.} The global and cross-branch attention modules added the positional encoding to their value stream, so a content-independent positional term entered the fused features; trained LayerScale values were small (mean 0.006--0.08). Positions now route attention only (queries and keys).
\end{enumerate}
Both are corrected for new runs; saved checkpoints reproduce their reported predictions exactly with the legacy settings.
The audit found no issue in shift and inverse-alignment signs, type-major grouping and source$\to$target mixing, the Lovász implementation (checked against the reference), other losses, Bayar-filter stability, noise-fingerprint freezing, DINOv2/PVT stride handling, mask alignment, tiling or metrics.

\Cref{tab:ladderaudit} compares the corrected reruns with the original rows. The data step has no attention module, so its rerun isolates the sampler: held-out $F_1$ changes by $\AuditThreeDelta$ $\AuditThreeCI$ and seen-generator $F_1$ by a similarly small amount, so the conclusions for the first three steps are unaffected. The \crf model with both corrections improves on the original by $\AuditSevenDelta$ $\AuditSevenCI$ held-out $F_1$, and a Lovász loss (weight 0.5) adds $\AuditSevenLovDelta$ $\AuditSevenLovCI$ over it. To isolate the \crf step, the PVT model was also retrained with both corrections (held-out $F_1$ $\AuditSixFixHO$); with four runs of each, the \crf step is then $\AuditCRFFixDelta$ $\AuditCRFFixCI$ held-out ($p=\AuditCRFFixP$) and $\AuditCRFFixSeenDelta$ $\AuditCRFFixSeenCI$ on seen generators. Against the original PVT model the step is $\AuditCRFDelta$ $\AuditCRFCI$.
\begin{table}[!htbp]
\centering\small
\fittable{\textwidth}{\begin{tabular}{@{}l c c c c c c@{}}
\toprule
Model & $n$ & Held-out F1 & $\Delta$ vs.\ original [95\% CI] & Seen-gen.\ F1 & $\Delta$ seen-gen.\ [95\% CI] & Image AUC \\
\midrule
+Data, sampler fix & 2 & 0.522{\scriptsize$\pm$0.009} & $-0.002$ {\scriptsize[-0.014, +0.009]} & 0.516{\scriptsize$\pm$0.014} & $+0.007$ {\scriptsize[-0.006, +0.020]} & 0.855 \\
+CRF, sampler + attention fix & 4 & 0.544{\scriptsize$\pm$0.011} & $+0.007$ {\scriptsize[-0.004, +0.019]} & 0.507{\scriptsize$\pm$0.002} & $+0.003$ {\scriptsize[-0.001, +0.007]} & 0.841 \\
+CRF (audited) + Lovász (0.5) & 2 & 0.569{\scriptsize$\pm$0.004} & $+0.025$ {\scriptsize[+0.013, +0.037]} & 0.503{\scriptsize$\pm$0.001} & $-0.004$ {\scriptsize[-0.009, +0.000]} & 0.841 \\
\bottomrule
\end{tabular}}
\caption{\textbf{Corrected Protocol C reruns} ($n$ runs each) versus the original row (paired bootstrap as in \cref{tab:pbvariants}; the Lovász row is compared with the corrected \crf model).}
\label{tab:ladderaudit}
\end{table}
\FloatBarrier

\section{Ladder extension}
\label{app:ladderext}
\Cref{tab:ladderext} continues the corrected ladder. Crop-level image labels (a training crop missing the edit is labelled authentic; 4.1\% of manipulated crops, 19\% for RTM, were mislabelled) change held-out $F_1$ by $\ExtLblDelta$ $\ExtLblCI$. The frozen Noiseprint++ released with TruFor~\citep{guillaro2023trufor} gives the best mixture-trained model ($\ExtNppHO$) with held-out gain $\ExtNppDelta$ $\ExtNppCI$ and seen-generator gain $\ExtNppSeenDelta$, mainly on the TGIF splice subsets; it carries TruFor's pretraining. Against the corrected \crf model, a frozen monocular depth branch (Depth-Anything-V2-S~\citep{yang2024depthanythingv2}), a grid self-anomaly module, both together and per-branch auxiliary heads change held-out $F_1$ by $\ExtDepthDelta$, $\ExtGridDelta$, $\ExtNineDelta$ and $\ExtAcDelta$ $\ExtAcCI$. A gradient-boosting screen of 19 hand-crafted forensic feature groups on top of the backbone features finds no group that adds more than about 0.01 overall AUC.
\begin{table}[!htbp]
\centering\small
\fittable{\textwidth}{\begin{tabular}{@{}l c c c c c c@{}}
\toprule
Model & $n$ & Held-out F1 & $\Delta$ vs.\ ref.\ [95\% CI] & Seen-gen.\ F1 & Held-out AP & Image AUC \\
\midrule
+CRF (audited), reference & 4 & 0.544{\scriptsize$\pm$0.011} & -- & 0.507 & 0.710 & 0.841 \\
+ Lovász hinge (0.5) & 2 & 0.569{\scriptsize$\pm$0.004} & $+0.025$ {\scriptsize[+0.013, +0.037] (ref.)} & 0.503 & 0.693 & 0.841 \\
+ crop-level image labels & 2 & 0.566{\scriptsize$\pm$0.005} & $-0.003$ {\scriptsize[-0.011, +0.005] (prev.)} & 0.499 & 0.690 & 0.848 \\
+ frozen Noiseprint++ (= ours, mixture) & 2 & 0.573{\scriptsize$\pm$0.003} & $+0.007$ {\scriptsize[-0.002, +0.014] (prev.)} & 0.558 & 0.693 & 0.851 \\
\midrule
Reference + per-branch auxiliary heads (anti-collapse) & 2 & 0.534{\scriptsize$\pm$0.002} & $-0.011$ {\scriptsize[-0.022, +0.001] (ref.)} & 0.498 & 0.693 & 0.835 \\
Reference + grid self-anomaly fusion & 2 & 0.542{\scriptsize$\pm$0.006} & $-0.003$ {\scriptsize[-0.015, +0.010] (ref.)} & 0.504 & 0.701 & 0.845 \\
Reference + monocular depth branch & 2 & 0.543{\scriptsize$\pm$0.003} & $-0.002$ {\scriptsize[-0.013, +0.010] (ref.)} & 0.508 & 0.706 & 0.842 \\
Reference + depth + grid & 2 & 0.549{\scriptsize$\pm$0.003} & $+0.004$ {\scriptsize[-0.007, +0.016] (ref.)} & 0.499 & 0.703 & 0.840 \\
Reference + depth + grid + anti-collapse & 2 & 0.548{\scriptsize$\pm$0.003} & $-0.001$ {\scriptsize[-0.009, +0.006] (depth + grid)} & 0.488 & 0.698 & 0.828 \\
\bottomrule
\end{tabular}}
\caption{\textbf{Ladder extension}, $n$ runs each; $\Delta$ versus the reference in parentheses (paired bootstrap). Held-out AP is the per-image pixel average precision.}
\label{tab:ladderext}
\end{table}
\FloatBarrier

\section{Released localizers}
\label{app:external}
Official checkpoints: TruFor~\citep{guillaro2023trufor} (authors' release), IML-ViT~\citep{ma2023imlvit} (CAT-Net-protocol checkpoint of 4 Nov 2023), Mesorch~\citep{zhu2025mesorch} (full model) and SparseViT~\citep{su2025sparsevit}, the last three through the IMDL-BenCo implementations~\citep{ma2024imdlbenco}. All load with exact parameter-name matches. Each keeps its own test preprocessing: TruFor processes the image at native resolution in 1024-pixel tiles with its reference input scaling; IML-ViT zero-pads to $1024^2$ and larger images are tiled; Mesorch and SparseViT resize to $512^2$ and their logits are resized back. TruFor's detection logit is its image score; the other three have no image head and use the maximum pixel logit. All are scored by our per-image $F_1$ at threshold 0.5 without map inversion. On CocoGlide, taking the better of each TruFor map and its inverse gives 0.521, close to the published 0.523, whereas our metric gives 0.362; differences from published tables therefore reflect metric definitions, not implementation errors.
With the same Protocol B training sources, our best Protocol B model (\crf + Lovász) reaches $\ExtOursBHO$ held-out $F_1$, versus $\ExtTruForHO$ for TruFor ($\Delta=\ExtOursBDelta$, 95\% CI $\ExtOursBCI$); our Protocol C \crf-step model exceeds released TruFor by $\ExtSevenDelta$ $\ExtSevenCI$ with more training data. The IML-ViT checkpoint trained on CASIA\,v2 only reaches $\ExtIMLViTCasia$ on the four OOD datasets of \cref{tab:crossdataset}, slightly above our CASIA-trained RGB+Res and \crf models. \Cref{tab:baselinesfull} adds run counts, intervals and image AUC to \cref{tab:baselines}, and \cref{tab:baselinesds} lists every dataset.
\begin{table}[!htbp]
\centering\small
\fittable{\textwidth}{\begin{tabular}{@{}l l c c c c c@{}}
\toprule
Model & Train & $n$ & Held-out F1 & $\Delta$ vs.\ TruFor [95\% CI] & Seen-gen. & Image AUC \\
\midrule
TruFor~\cite{guillaro2023trufor} & CAT-Net & 1 & 0.449 & -- & 0.399 & 0.722 \\
IML-ViT~\cite{ma2023imlvit} & CAT-Net & 1 & 0.420 & $-0.029$ {\scriptsize[-0.041, -0.017]} & 0.148 & 0.726 \\
Mesorch~\cite{zhu2025mesorch} & CAT-Net & 1 & 0.379 & $-0.070$ {\scriptsize[-0.083, -0.056]} & 0.104 & 0.679 \\
SparseViT~\cite{su2025sparsevit} & CAT-Net & 1 & 0.359 & $-0.090$ {\scriptsize[-0.104, -0.075]} & 0.090 & 0.672 \\
\midrule
Ours RGB+Res & Prot.\,B & 3 & 0.396{\scriptsize$\pm$0.006} & $-0.053$ {\scriptsize[-0.067, -0.039]} & 0.174 & 0.705 \\
Ours CRF + Lovász & Prot.\,B & 3 & 0.421{\scriptsize$\pm$0.004} & $-0.028$ {\scriptsize[-0.041, -0.015]} & 0.200 & 0.698 \\
Ours, ladder +CRF & Prot.\,C & 2 & 0.537{\scriptsize$\pm$0.004} & $+0.088$ {\scriptsize[+0.075, +0.101]} & 0.504 & 0.845 \\
Ours, ladder +CRF, ens.\ + TTA & Prot.\,C & 1 & 0.537 & $+0.088$ {\scriptsize[+0.075, +0.100]} & 0.508 & 0.855 \\
\bottomrule
\end{tabular}}
\caption{\textbf{Released localizers} with run counts, paired-bootstrap intervals versus TruFor (held-out F1) and held-out image AUC.}
\label{tab:baselinesfull}
\end{table}
\begin{table}[!htbp]
\centering\small
\fittable{\textwidth}{\begin{tabular}{@{}l cccccc@{}}
\toprule
Dataset & TruFor & IML-ViT & Mesorch & SparseViT & Ours, Prot.\,B & Ours, Prot.\,C \\
\midrule
\multicolumn{7}{@{}l}{\textit{Held-out}} \\
Columbia & 0.845 & 0.940 & 0.881 & \textbf{0.943} & 0.885 & 0.941 \\
Coverage & 0.532 & 0.643 & 0.584 & 0.513 & 0.608 & \textbf{0.664} \\
CocoGlide & 0.362 & 0.315 & 0.455 & 0.395 & 0.487 & \textbf{0.590} \\
So-Fake-OOD & \textbf{0.345} & 0.232 & 0.085 & 0.070 & 0.200 & 0.304 \\
TGIF-SDXLfr & 0.186 & 0.209 & 0.167 & 0.124 & 0.105 & \textbf{0.255} \\
AutoSplice & 0.513 & 0.239 & 0.247 & 0.241 & 0.394 & \textbf{0.523} \\
KORUS & 0.368 & 0.438 & 0.192 & 0.204 & 0.358 & \textbf{0.484} \\
NIST16 & 0.441 & 0.343 & 0.421 & 0.383 & 0.329 & \textbf{0.534} \\
\multicolumn{7}{@{}l}{\textit{Seen generator in Protocol C}} \\
SD-inpaint & 0.189 & 0.136 & 0.110 & 0.133 & 0.166 & \textbf{0.760} \\
RTM & 0.098 & 0.055 & 0.016 & 0.017 & 0.078 & \textbf{0.183} \\
TGIF-PSsp & \textbf{0.801} & 0.274 & 0.187 & 0.158 & 0.486 & 0.758 \\
TGIF-SD2sp & \textbf{0.839} & 0.254 & 0.164 & 0.130 & 0.242 & 0.729 \\
TGIF-SD2fr & 0.070 & 0.023 & 0.040 & 0.012 & 0.027 & \textbf{0.092} \\
\multicolumn{7}{@{}l}{\textit{Near-ID}} \\
CASIA v1$^\dagger$ & 0.687 & 0.811 & \textbf{0.840} & 0.820 & 0.753 & 0.812 \\
\bottomrule
\end{tabular}}
\caption{Released localizers and our models by dataset (pixel $F_1$, threshold 0.5). Ours, Prot.\,B: RGB+Res+CRF with Lovász, three runs; Ours, Prot.\,C: \crf step of the ladder, two runs.}
\label{tab:baselinesds}
\end{table}
\FloatBarrier

\section{Released architectures retrained on Protocol C data}
\label{app:retrained}
To separate architecture from training data, TruFor and IML-ViT are retrained from their published initializations (TruFor localization phase from ImageNet MiT-B2~\citep{xie2021segformer} with the released Noiseprint++; IML-ViT from MAE~\citep{he2022mae}) on the Protocol C data with our pipeline: the same sources and mixture, post-processing augmentation, $512^2$ crops, 480k training samples, EMA and validation-based checkpoint selection, with each model's own loss. TruFor uses batch 8 for 60k iterations; IML-ViT needs $1024^2$ inputs and uses batch 4 for 120k iterations. Both use the corrected sampler and are compared with our ConvNeXt model after the data step (same data and sampler) and with the original \crf model (legacy sampler, additional modules). Retrained TruFor reaches $\RetTruForHO$ held-out $F_1$; our data-step model minus TruFor is $\RetTruForOursThreeDelta$ $\RetTruForOursThreeCI$ and the \crf model minus TruFor is $\RetTruForOursSevenDelta$ $\RetTruForOursSevenCI$. On the seen-generator sets TruFor is higher ($\RetTruForSeen$ versus $\AuditThreeSeen$ for the data-step model). Retrained IML-ViT reaches $\RetIMLViTHO$; its validation $F_1$ was still rising at 120k iterations, so it is probably under-trained (\cref{tab:retrained}).

Trained on the same sampled stream, our mixture-trained model exceeds retrained TruFor by $\SotaNppDelta$ $\SotaNppCI$ in held-out $F_1$, but TruFor has the higher held-out pixel AP ($\SotaTruForAP$ vs.\ $\SotaNppAP$) and fewer false-positive pixels on authentic images ($\SotaTruForFPR$ vs.\ $\SotaNppFPR$; \cref{tab:sota,tab:sotads}): the $F_1$ lead comes from the operating point at threshold 0.5. By dataset ours is ahead on Coverage, TGIF-SDXLfr, CocoGlide, KORUS and AutoSplice, level on Columbia, and behind on NIST16 and So-Fake. Trained on every Protocol C image, the same architecture reaches $\ScaleFullHO$ (\cref{tab:datascale}); TruFor retrained on every Protocol C image with the same schedule reaches $\FdTruforHOFone$, $\FdOursVsTruforHODelta$ $\FdOursVsTruforHOCI$ below ours (\cref{tab:fullcontrols}). Our model uses TruFor's released Noiseprint++ (frozen) as its noise branch; without it, it reaches $\ExtLblHO$.

\paragraph{Real text edits.}
We use 970 edited and 970 original TextSleuth images. Pixel scores average the 894 edited images with a non-empty mask; the other 76 have an empty mask and count only towards image AUC. The masks come with the dataset, and 11 of them cover more than half of the image although the edit is small; leaving these out changes pixel $F_1$ by at most 0.004 for every generic model. Edited images were re-saved after editing, so image AUC may partly reflect recompression. Because three external models have no image head, image AUC is computed from the maximum pixel probability for every model.
Our model and retrained TruFor have similar pixel $F_1$ (\cref{sec:text}), and TruFor has the higher pixel AP ($\TextEditTruForAP$ vs.\ $\TextEditNppAP$; \cref{tab:textedits}).

\paragraph{Latency.}
\Cref{tab:latency} gives the latency of our model and the scene-text model across image sizes on two GPUs: $\LatencyCSmall$\,ms for a $512^2$ image on an L40 (median of ten CUDA-synchronised passes, bf16, image already on the GPU; images above 1024\,px are processed as overlapping 1024-px tiles). These timings come from a separate session from those in \cref{app:cost} and agree with them to within about 1\%.
\begin{table}[!htbp]
\centering\small
\fittable{\textwidth}{\begin{tabular}{@{}l r c c c c c c@{}}
\toprule
Model (Protocol C data) & Params & $n$ & Held-out F1 & +Data $-$ model & +CRF $-$ model & Seen-gen.\ F1 & Image AUC \\
\midrule
TruFor & 69M & 2 & 0.523{\scriptsize$\pm$0.007} & $-0.001$ {\scriptsize[-0.017, +0.016]} & $+0.014$ {\scriptsize[+0.001, +0.028]} & 0.555 & 0.833 \\
IML-ViT & 92M & 2 & 0.397{\scriptsize$\pm$0.002} & $+0.125$ {\scriptsize[+0.110, +0.140]} & $+0.140$ {\scriptsize[+0.127, +0.152]} & 0.272 & 0.727 \\
\midrule
Ours, ladder +Data & 43M & 2 & 0.522{\scriptsize$\pm$0.009} & -- & -- & 0.516 & 0.855 \\
Ours, ladder +CRF & 77M & 2 & 0.537{\scriptsize$\pm$0.004} & -- & -- & 0.504 & 0.845 \\
\bottomrule
\end{tabular}}
\caption{\textbf{Released architectures retrained on the Protocol C data} (two runs each). Differences are ours minus the retrained model on held-out $F_1$ (paired bootstrap, 95\% interval).}
\label{tab:retrained}
\end{table}
\begin{table}[!htbp]
\centering\small
\fittable{0.85\textwidth}{\begin{tabular}{@{}l c c c c c@{}}
\toprule
Model (Protocol C data) & $n$ & Held-out F1 & Held-out pixel AP & Image AUC & Authentic FP rate \\
\midrule
IML-ViT (retrained) & 2 & 0.397 & 0.602 & 0.727 & 0.042 \\
TruFor (retrained) & 2 & 0.523 & 0.734 & 0.833 & 0.009 \\
Ours, ladder +CRF & 2 & 0.537 & 0.692 & 0.845 & 0.016 \\
Ours, mixture & 2 & 0.573 & 0.693 & 0.851 & 0.035 \\
\bottomrule
\end{tabular}}
\caption{\textbf{Same Protocol C training data}: held-out pixel $F_1$, pixel AP, image AUC and authentic false-positive rate (fraction of authentic pixels above 0.5).}
\label{tab:sota}
\end{table}
\begin{table}[!htbp]
\centering\small
\fittable{0.6\textwidth}{\begin{tabular}{@{}l c c c@{}}
\toprule
Held-out dataset & Ours, mixture & TruFor (retrained) & $\Delta$ \\
\midrule
Columbia & 0.937 & 0.939 & $-0.002$ \\
Coverage & 0.700 & 0.523 & $+0.177$ \\
CocoGlide & 0.646 & 0.550 & $+0.097$ \\
So-Fake-OOD & 0.337 & 0.379 & $-0.042$ \\
TGIF-SDXLfr & 0.293 & 0.125 & $+0.167$ \\
AutoSplice & 0.621 & 0.604 & $+0.018$ \\
KORUS & 0.507 & 0.456 & $+0.051$ \\
NIST16 & 0.538 & 0.604 & $-0.066$ \\
\bottomrule
\end{tabular}}
\caption{Held-out pixel $F_1$ by dataset: our mixture-trained model versus retrained TruFor (two runs each).}
\label{tab:sotads}
\end{table}
\begin{table}[!htbp]
\centering\small
\fittable{\textwidth}{\begin{tabular}{@{}l c c c c c@{}}
\toprule
 & & \multicolumn{4}{c}{TextSleuth} \\
\cmidrule(lr){3-6}
Model & $n$ & Pixel F1 & Pixel AP & Image AUC & Auth.\ FP$\downarrow$ \\
\midrule
TruFor (released) & 1 & 0.302 & 0.460 & 0.783 & 0.078 \\
IML-ViT (released) & 1 & 0.119 & 0.189 & 0.552 & 0.037 \\
Mesorch (released) & 1 & 0.055 & 0.154 & 0.533 & 0.033 \\
SparseViT (released) & 1 & 0.080 & 0.189 & 0.531 & 0.033 \\
\midrule
TruFor (retrained, Prot.\,C) & 2 & 0.303{\scriptsize$\pm$0.019} & 0.478{\scriptsize$\pm$0.028} & 0.742{\scriptsize$\pm$0.015} & 0.029{\scriptsize$\pm$0.003} \\
IML-ViT (retrained, Prot.\,C) & 2 & 0.126{\scriptsize$\pm$0.004} & 0.218{\scriptsize$\pm$0.007} & 0.604{\scriptsize$\pm$0.003} & 0.043{\scriptsize$\pm$0.001} \\
Ours, mixture & 2 & 0.294{\scriptsize$\pm$0.002} & 0.406{\scriptsize$\pm$0.004} & 0.741{\scriptsize$\pm$0.005} & 0.065{\scriptsize$\pm$0.001} \\
Ours, scene-text model (region boxes)$^\ddagger$ & 18 & 0.183{\scriptsize$\pm$0.018} & 0.280{\scriptsize$\pm$0.033} & 0.666{\scriptsize$\pm$0.026} & 0.003{\scriptsize$\pm$0.001} \\
\bottomrule
\end{tabular}}
\caption{\textbf{Real text edits (TextSleuth).} Released checkpoints (one run), models retrained on Protocol C data (two runs) and our scene-text model, which uses text-region-network boxes and never ground-truth boxes ($^\ddagger$mean over nine held-out generators $\times$ two runs). Auth.\ FP: fraction of authentic-image pixels above 0.5.}
\label{tab:textedits}
\end{table}
\begin{table}[!htbp]
\centering\small
\fittable{0.85\textwidth}{\begin{tabular}{@{}l c cc cc c@{}}
\toprule
Size & MP & Ours, mixture (L40) & Ours, mixture (A40) & Scene text (L40) & Scene text (A40) & Peak GB \\
\midrule
512$\times$512 & 0.26 & 60 & 123 & 85 & 173 & 1.6 \\
1024$\times$768 & 0.79 & 180 & 311 & 248 & 440 & 3.0 \\
1280$\times$960 & 1.23 & 459 & 771 & 417 & 688 & 4.1 \\
1600$\times$1075 & 1.72 & 990 & 1649 & 615 & 982 & 5.4 \\
1920$\times$1080 & 2.07 & 1489 & 2474 & 1811 & 3079 & 3.7 \\
2048$\times$2048 & 4.19 & 2246 & 3713 & 2853 & 4756 & 4.8 \\
440$\times$330 & 0.14 & 40 & 87 & 58 & 118 & 1.5 \\
\bottomrule
\end{tabular}}
\caption{\textbf{Per-image latency} (ms) of our model and the scene-text model (including its text-region network) on an NVIDIA L40 and an A40.}
\label{tab:latency}
\end{table}
\FloatBarrier

\section{Train--test overlap check}
\label{app:leaks}
Our lead over retrained TruFor holds on CocoGlide images whose sources never enter training ($\LeakNppClean$ vs.\ $\LeakTruForClean$), and no TGIF test image shares a source with training. SHA-256 and perceptual-hash comparisons between each test set and the training sources sharing its provenance find the known CASIA\,v1/v2 overlap ($\LeakCasia$ of 1,710 images; removing them changes $F_1$ by less than 0.003) and no TGIF overlap. Comparing COCO source identifiers shows that $\LeakRows$ of $\LeakRowsTotal$ CocoGlide rows (edited and authentic; $\LeakSources$ of $\LeakSourcesTotal$ source photographs, often the same object) come from images whose TGIF edits enter training with the diverse data; the hash audit cannot detect this because GLIDE regenerates the image. The data-step model scores no higher on the overlapping rows ($\LeakThreeGap$), but stronger models do (ours $\LeakNppGap$; \cref{tab:leaks}). GLIDE itself remains unseen.
\begin{table}[!htbp]
\centering\small
\fittable{0.8\textwidth}{\begin{tabular}{@{}l c c c c@{}}
\toprule
Model & CocoGlide F1 (all) & Overlapping rows & Clean rows & Gap \\
\midrule
Ladder +Aug. (no generative data) & 0.248 & 0.254 & 0.244 & $+0.010$ \\
Ladder +Data (+ TGIF train) & 0.644 & 0.626 & 0.655 & $-0.028$ \\
Ladder +PVT & 0.598 & 0.648 & 0.570 & $+0.078$ \\
Ours, mixture & 0.646 & 0.676 & 0.629 & $+0.047$ \\
TruFor (retrained) & 0.550 & 0.588 & 0.528 & $+0.059$ \\
\bottomrule
\end{tabular}}
\caption{\textbf{CocoGlide pixel $F_1$} on rows whose COCO source is (overlapping) or is not (clean) in the TGIF training split; mean of two runs.}
\label{tab:leaks}
\end{table}
\FloatBarrier

\section{Scene-text results}
\label{app:text}
\paragraph{Initial study.} \Cref{tab:text} lists the initial single-run OSTF comparisons; validation used the held-out generator's own training split, and Tampered-IC13 duplicates the OSTF SRNet test set (233/233 SHA-256 matches), so it is not an independent benchmark.

\paragraph{Full leave-one-generator-out grid.} We therefore repeated the study for all nine OSTF generators, two seeds each, initialized from our mixture-trained model, with validation drawn from a source-grouped split of the eight training generators only (\cref{tab:textst}).
The first model is the baseline word/character head.
The second (+ instances) treats each word as a separate small object: a separate text-region network (ConvNeXt + FPN, trained on word boxes of the training generators only) supplies a frozen text prior and word instances, and an instance head ROI-aligns the native-resolution stride-2/4/8 fused features of each word (a feature-space zoom; resizing pixels would destroy the forensic trace), re-segments it and scores it.
The third (+ context) adds a transformer that compares each word with the other words of the image, and the fourth (+ small target) adds a fixed centre--surround small-target branch inspired by insect small-target motion detectors~\citep{wiederman2008estmd}.
The fixed protocol alone improves on the initial study (AnyText 0.652$\to$0.696; \cref{tab:text,tab:textst}).
Mean word $F_1$ with supplied boxes is $\TextZeroWordFone$, $\TextOneWordFone$, $\TextTwoWordFone$ and $\TextThreeWordFone$ for the four models; with boxes from the text-region network it is $\TextZeroRegionFone$ to $\TextThreeRegionFone$.
TextOCR, whose dense scenes hold about 67 words per image, is the hardest generator.
On real text manipulations (RTM), the text-trained models reach at most $\TextZeroRTM$ pixel $F_1$, below the generic model (0.132), so synthetic text training does not yet transfer to real edits.

\begin{figure}[!htbp]
\centering
\includegraphics[width=\textwidth]{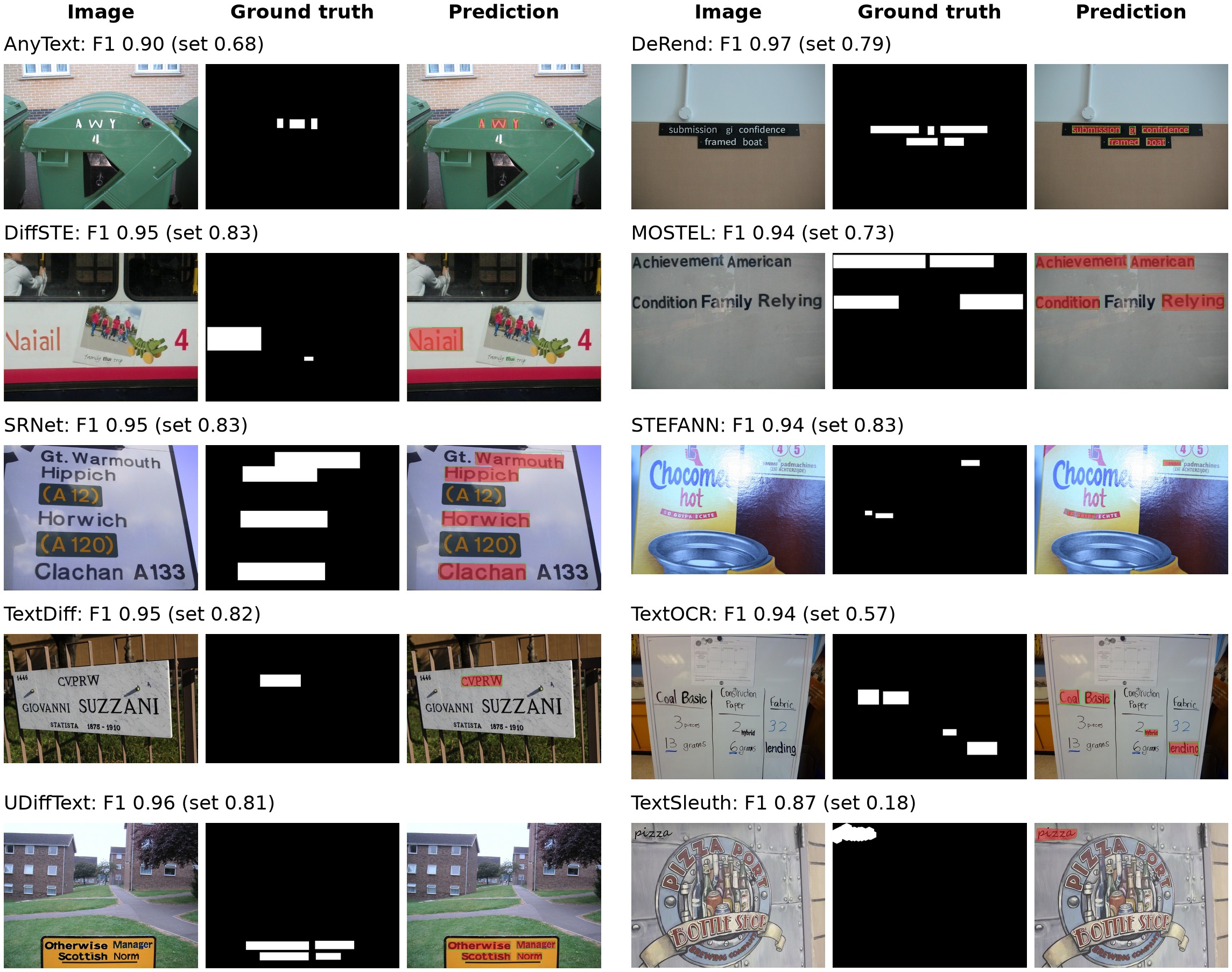}
\caption{\textbf{Scene-text examples}: the scene-text model on the generator it did not train on (supplied boxes of every word, edited or not) and on TextSleuth (region-network boxes). Each is the median of the 30 highest-$F_1$ exports of its set, so a typical good case; ``set'' gives the mean $F_1$ over the whole set. Prediction at each model's validation threshold in red, ground-truth outline in green.}
\label{fig:qualtext}
\end{figure}

\begin{figure}[!htbp]
\centering
\includegraphics[width=0.85\textwidth]{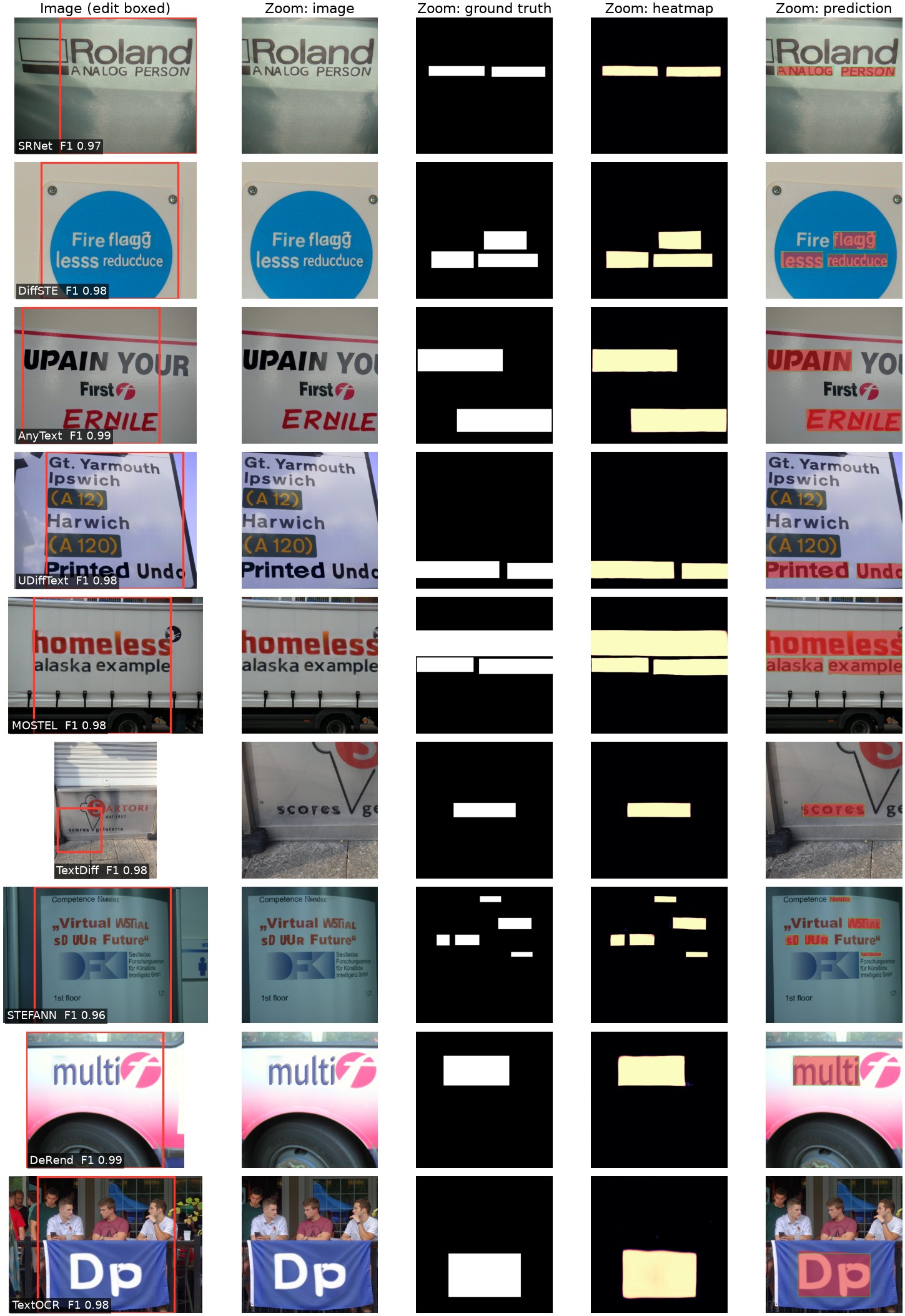}
\caption{\textbf{Best scene-text cases}, one per held-out OSTF generator: the highest-$F_1$ image of the scene-text model that never saw that generator (supplied word boxes), among images whose edit covers at least 0.3\% of the image and each from a different source photograph (one candidate was skipped for its generated word). Left: full image with the edit boxed; right: zoom on the edited words. Prediction at each model's validation threshold in red, ground-truth outline in green. Typical cases are in \cref{fig:qualtext}.}
\label{fig:qualtextbest}
\end{figure}

\paragraph{Every scene-text test set, without word boxes.}
The word-level results condition on supplied or detected word boxes, which external localizers do not use. \Cref{tab:everytext,tab:ostfgens} therefore score every model on its pixel heatmap alone, over the full test split of each OSTF generator, on TextSleuth and on RTM.
Released, retrained and our generic models never saw OSTF and are zero-shot here; the scene-text model is evaluated on the generator it did not train on (two seeds), with its text prior from its own region network trained on the other eight generators. A perceptual-hash check (SRNet, AnyText, TextOCR) found no held-out test image among the training images of the other generators.
It reaches pixel $F_1$ $\OstfSTOne$ (AP $\OstfSTOneAP$) with an authentic false-positive rate of 0.003; among zero-shot models ours has the higher $F_1$ ($\OstfNpp$ vs.\ $\OstfTruFor$) and retrained TruFor the higher AP ($\OstfTruForAP$ vs.\ $\OstfNppAP$). All models drop sharply on real text edits: the best pixel $F_1$ on TextSleuth is about 0.30. \Cref{fig:qualtext} shows typical good cases and \cref{fig:qualtextbest} the best case per generator.
\begin{table}[!htbp]
\centering\small
\fittable{0.9\textwidth}{\begin{tabular}{@{}l l cccc@{}}
\toprule
Held-out generator & Init.\ / head & Word F1 & Word AUC & Char.\ F1$^\ast$ & Text-px F1 \\
\midrule
UDiffText (diffusion) & RGB+Res & 0.861 & 0.936 & 0.880 & 0.853 \\
 & +CRF, context & 0.863 & 0.936 & 0.876 & 0.861 \\
\midrule
SRNet (GAN) & RGB+Res & 0.919 & 0.976 & 0.930 & 0.876 \\
 & +CRF, context & 0.920 & 0.981 & 0.926 & 0.873 \\
\midrule
AnyText (diffusion) & RGB+Res & 0.652 & 0.896 & 0.633 & 0.700 \\
 & +CRF, context & 0.612 & 0.899 & 0.599 & 0.672 \\
 & +CRF, no context & 0.639 & 0.913 & 0.657 & 0.704 \\
\bottomrule
\end{tabular}}
\caption{\textbf{OSTF leave-one-generator-out results (initial study)}, one run each, ground-truth word boxes. Character $F_1^\ast$ uses mask-derived pseudo-labels.}
\label{tab:text}
\end{table}
\begin{table}[!htbp]
\centering\small
\fittable{0.75\textwidth}{\begin{tabular}{@{}l cccc@{}}
\toprule
Held-out generator & Word head & + instances & + context & + small target \\
\midrule
AnyText & 0.696 & 0.708 & 0.689 & \textbf{0.711} \\
MOSTEL & 0.818 & \textbf{0.820} & 0.802 & 0.806 \\
SRNet & 0.934 & \textbf{0.943} & 0.940 & 0.940 \\
DiffSTE & 0.846 & \textbf{0.872} & 0.865 & 0.870 \\
UDiffText & 0.844 & 0.858 & \textbf{0.860} & 0.844 \\
DeRend & 0.895 & \textbf{0.912} & 0.888 & 0.903 \\
STEFANN & 0.891 & 0.884 & 0.902 & \textbf{0.908} \\
TextDiff & 0.852 & 0.891 & 0.889 & \textbf{0.898} \\
TextOCR & \textbf{0.472} & 0.426 & 0.327 & 0.353 \\
\midrule
Mean: Word F1, GT boxes & 0.805 & 0.813 & 0.796 & 0.804 \\
Mean: Word AUC, GT boxes & 0.950 & 0.941 & 0.942 & 0.944 \\
Mean: Word F1, region boxes & 0.819 & 0.829 & 0.819 & 0.833 \\
Mean: Text-region pixel F1 & 0.807 & 0.808 & 0.806 & 0.815 \\
Mean: RTM pixel F1 (real edits) & 0.085 & 0.078 & 0.075 & 0.076 \\
\bottomrule
\end{tabular}}
\caption{\textbf{Full OSTF grid}: word $F_1$ per held-out generator (supplied boxes, two seeds) and means over nine generators. Region boxes: word instances from the separate text-region network; RTM: pixel $F_1$ on real text manipulations.}
\label{tab:textst}
\end{table}
\begin{table}[!htbp]
\centering\small
\fittable{0.95\textwidth}{\begin{tabular}{@{}l cc cc cc c@{}}
\toprule
 & \multicolumn{2}{c}{OSTF (9 gen.)} & \multicolumn{2}{c}{TextSleuth} & \multicolumn{2}{c}{Auth.\ FP$\downarrow$} & RTM \\
\cmidrule(lr){2-3}\cmidrule(lr){4-5}\cmidrule(lr){6-7}
Model & F1 & AP & F1 & AP & OSTF & TextS. & F1 \\
\midrule
TruFor (released) & 0.447 & 0.569 & 0.302 & 0.460 & 0.104 & 0.078 & 0.098 \\
IML-ViT (released) & 0.325 & 0.459 & 0.119 & 0.189 & 0.055 & 0.037 & 0.055 \\
Mesorch (released) & 0.121 & 0.359 & 0.055 & 0.154 & 0.026 & 0.033 & 0.016 \\
SparseViT (released) & 0.223 & 0.387 & 0.080 & 0.189 & 0.037 & 0.033 & 0.017 \\
\midrule
TruFor (retrained, Prot.\,C) & 0.554 & 0.732 & 0.303 & 0.478 & 0.019 & 0.029 & 0.158 \\
IML-ViT (retrained, Prot.\,C) & 0.417 & 0.581 & 0.126 & 0.218 & 0.029 & 0.043 & 0.032 \\
\midrule
Ours, mixture & 0.567 & 0.691 & 0.294 & 0.406 & 0.065 & 0.065 & 0.132 \\
Ours, scene-text model (held-out gen.)$^\ddagger$ & 0.764 & 0.851 & 0.183 & 0.280 & 0.003 & 0.003 & 0.078 \\
\bottomrule
\end{tabular}}
\caption{\textbf{Every scene-text test set}, pixel heatmap only. OSTF: mean over the nine generators. $^\ddagger$Scene-text model: held-out-generator models (nine $\times$ two seeds); region-network boxes on TextSleuth.}
\label{tab:everytext}
\end{table}
\begin{table}[!htbp]
\centering\small
\fittable{\linewidth}{\begin{tabular}{@{}l ccccccccc|cccc@{}}
\toprule
 & \multicolumn{9}{c|}{Pixel F1 per OSTF generator} & \multicolumn{4}{c}{Mean over the nine} \\
Model & AnyText & DeRend & DiffSTE & MOSTEL & SRNet & STEFANN & TextDiff & TextOCR & UDiffText & F1 & AP & Auth.\ FP$\downarrow$ & Img AUC \\
\midrule
TruFor (released) & 0.270 & 0.371 & 0.476 & 0.374 & 0.573 & 0.580 & 0.580 & 0.312 & 0.487 & 0.447 & 0.569 & 0.104 & 0.689 \\
IML-ViT (released) & 0.178 & 0.332 & 0.387 & 0.350 & 0.420 & 0.458 & 0.347 & 0.193 & 0.258 & 0.325 & 0.459 & 0.055 & 0.624 \\
Mesorch (released) & 0.074 & 0.127 & 0.207 & 0.082 & 0.110 & 0.083 & 0.268 & 0.048 & 0.090 & 0.121 & 0.359 & 0.026 & 0.567 \\
SparseViT (released) & 0.097 & 0.206 & 0.303 & 0.227 & 0.293 & 0.310 & 0.291 & 0.097 & 0.180 & 0.223 & 0.387 & 0.037 & 0.662 \\
\midrule
TruFor (retrained, Prot.\,C) & 0.377 & 0.594 & 0.573 & 0.471 & 0.686 & 0.707 & 0.671 & 0.349 & 0.561 & 0.554 & 0.732 & 0.019 & 0.865 \\
IML-ViT (retrained, Prot.\,C) & 0.231 & 0.475 & 0.416 & 0.319 & 0.452 & 0.616 & 0.613 & 0.231 & 0.400 & 0.417 & 0.581 & 0.029 & 0.742 \\
\midrule
Ours, mixture & 0.433 & 0.607 & 0.571 & 0.536 & 0.700 & 0.718 & 0.630 & 0.337 & 0.574 & 0.567 & 0.691 & 0.065 & 0.815 \\
Ours, scene-text model (held-out gen.) & \textbf{0.663} & \textbf{0.802} & \textbf{0.833} & \textbf{0.724} & \textbf{0.830} & \textbf{0.815} & \textbf{0.822} & \textbf{0.571} & \textbf{0.821} & 0.764 & 0.851 & 0.003 & 0.945 \\
\bottomrule
\end{tabular}}
\caption{\textbf{OSTF per generator, no word boxes}: pixel $F_1$ per generator and means of $F_1$, AP, authentic false positives and image AUC.}
\label{tab:ostfgens}
\end{table}
\FloatBarrier

\section{Complete results on every image-manipulation test set}
\label{app:all}
\Cref{tab:alldsf1,tab:alldsap,tab:alldsauc} list every model on every image-manipulation test set: the four released checkpoints, TruFor and IML-ViT retrained on our Protocol C data, our \crf ladder model, our mixture-trained model and the same model trained on every Protocol C image. \Cref{tab:fullmetrics} gives the held-out means of every stored metric (definitions in \cref{app:metrics}).
Matched training data are essential for a fair comparison: retrained TruFor exceeds released TruFor by 0.07 held-out $F_1$, so architectures are compared on the same data. The ranking depends on the metric: our mixture-trained model leads in held-out $F_1$ ($\AllHONpp$ vs.\ $\AllHOTruForCthree$), IoU, recall and image-level detection; retrained TruFor leads in pixel AP, pixel AUC and authentic false-positive rate, and has the higher AP on all but $\AllHONppWinsTruForAP$ of the $\AllHOCount$ held-out sets. Trained on every image, our model reaches $\AllHOFull$ held-out $F_1$ and beats the mixture-trained TruFor in AP on $\FullWinsTruForAP$ of the $\AllHOCount$ sets. \Cref{tab:fulldatads} compares it per dataset with TruFor and with our model without the \crf branch, all trained on every image: ours has the higher $F_1$ on $\FdOursWinsTrufor$ of the $\AllHOCount$ held-out sets, while TruFor has the higher AP on most sets.

\paragraph{Training on every Protocol C image.}
The every-image model is our mixture-trained model with the source mixture removed: a distributed sampler draws every one of the 1.2M Protocol C training images once per epoch without replacement, for two epochs (42.8k iterations). It runs on seven L40 GPUs with batch 8 per GPU (global 56, versus 8 for the mixture run); the learning rates are raised 2.5-fold (base $5\cdot10^{-4}$, backbone $5\cdot10^{-5}$), close to square-root scaling for the seven-fold larger batch, with the same warm-up fraction, cosine decay, EMA and validation set, and validation every 2k iterations. The test protocol, threshold and checkpoint-selection rule are unchanged. The mixture run sees 480k weighted draws, so the comparison changes both the number and the distribution of training samples (\cref{tab:datascale}). Against TruFor retrained on the source mixture the every-image model leads by $\FullVsTruForDelta$ $\FullVsTruForCI$; the same-schedule TruFor control and the no-\crf control are in \cref{tab:fullcontrols,tab:fulldatads}.
\begin{table}[!htbp]
\centering\small
\fittable{\textwidth}{\begin{tabular}{@{}l r cccc|cc|ccc@{}}
\toprule
 & & \multicolumn{4}{c|}{Released (CAT-Net data)} & \multicolumn{2}{c|}{Retrained (Prot.\,C data)} & \multicolumn{3}{c}{Ours (Prot.\,C data)} \\
Dataset & $N$ & TruFor & IML-ViT & Mesorch & SparseViT & TruFor & IML-ViT & +CRF & Mixture & Every image \\
\midrule
\multicolumn{11}{@{}l}{\textit{Held-out generators}} \\
Columbia & 180 & 0.845 & 0.940 & 0.881 & 0.943 & 0.939 & 0.927 & 0.941 & 0.937 & \textbf{0.956} \\
Coverage & 100 & 0.532 & 0.643 & 0.584 & 0.513 & 0.523 & 0.320 & 0.664 & 0.700 & \textbf{0.730} \\
CocoGlide & 512 & 0.362 & 0.315 & 0.455 & 0.395 & 0.550 & 0.409 & 0.590 & 0.646 & \textbf{0.679} \\
So-Fake-OOD & 1198 & 0.345 & 0.232 & 0.085 & 0.070 & 0.379 & 0.130 & 0.304 & 0.337 & \textbf{0.415} \\
TGIF-SDXLfr & 600 & 0.186 & 0.209 & 0.167 & 0.124 & 0.125 & 0.207 & 0.255 & \textbf{0.293} & 0.285 \\
\bottomrule
\end{tabular}}
\caption{\textbf{Pixel $F_1$ on every test set} (per image, threshold 0.5, no map inversion). $N$: manipulated images with masks. Released: one run, CAT-Net training data, so the seen-generator sets are unseen for them; retrained and ours: two runs, Protocol C data; every image: our model trained on every Protocol C image. CocoGlide shares source photographs with TGIF training from the data step on (\cref{app:leaks}). Bold: best per row.}
\label{tab:alldsf1}
\end{table}
\begin{table}[!htbp]
\centering\small
\fittable{\textwidth}{\begin{tabular}{@{}l r cccc|cc|ccc@{}}
\toprule
 & & \multicolumn{4}{c|}{Released (CAT-Net data)} & \multicolumn{2}{c|}{Retrained (Prot.\,C data)} & \multicolumn{3}{c}{Ours (Prot.\,C data)} \\
Dataset & $N$ & TruFor & IML-ViT & Mesorch & SparseViT & TruFor & IML-ViT & +CRF & Mixture & Every image \\
\midrule
\multicolumn{11}{@{}l}{\textit{Held-out generators}} \\
Columbia & 180 & 0.879 & 0.959 & 0.917 & 0.965 & 0.958 & 0.953 & 0.953 & 0.955 & \textbf{0.972} \\
Coverage & 100 & 0.696 & 0.756 & 0.747 & 0.730 & 0.760 & 0.477 & 0.784 & 0.770 & \textbf{0.799} \\
CocoGlide & 512 & 0.698 & 0.617 & 0.748 & 0.698 & \textbf{0.830} & 0.593 & 0.780 & 0.786 & 0.810 \\
So-Fake-OOD & 1198 & 0.549 & 0.512 & 0.484 & 0.473 & \textbf{0.599} & 0.457 & 0.498 & 0.520 & 0.577 \\
TGIF-SDXLfr & 600 & 0.256 & 0.329 & 0.357 & 0.311 & \textbf{0.418} & 0.376 & 0.387 & 0.365 & 0.357 \\
\bottomrule
\end{tabular}}
\caption{\textbf{Pixel average precision on every test set} (mean of per-image AP). Columns as in \cref{tab:alldsf1}.}
\label{tab:alldsap}
\end{table}
\begin{table}[!htbp]
\centering\small
\fittable{\textwidth}{\begin{tabular}{@{}l r cccc|cc|ccc@{}}
\toprule
 & & \multicolumn{4}{c|}{Released (CAT-Net data)} & \multicolumn{2}{c|}{Retrained (Prot.\,C data)} & \multicolumn{3}{c}{Ours (Prot.\,C data)} \\
Dataset & $N$ & TruFor & IML-ViT & Mesorch & SparseViT & TruFor & IML-ViT & +CRF & Mixture & Every image \\
\midrule
\multicolumn{11}{@{}l}{\textit{Held-out generators}} \\
Columbia & 180 & 0.996 & 0.996 & 0.999 & 0.994 & 0.998 & 0.996 & \textbf{1.000} & 0.999 & 0.998 \\
Coverage & 100 & 0.757 & 0.778 & 0.761 & 0.756 & 0.810 & 0.663 & \textbf{0.825} & 0.807 & \textbf{0.825} \\
CocoGlide & 512 & 0.753 & 0.633 & 0.728 & 0.666 & \textbf{0.884} & 0.654 & 0.867 & \textbf{0.885} & 0.883 \\
So-Fake-OOD & 1198 & 0.572 & 0.656 & 0.405 & 0.390 & 0.674 & 0.664 & 0.725 & 0.735 & \textbf{0.746} \\
TGIF-SDXLfr & 600 & 0.385 & 0.535 & 0.622 & 0.606 & 0.667 & 0.622 & 0.807 & 0.819 & \textbf{0.892} \\
\bottomrule
\end{tabular}}
\caption{\textbf{Image AUC on every test set} (image head, otherwise maximum pixel logit). DSO-1~\citep{decarvalho2013dso} has no masks and appears only here.}
\label{tab:alldsauc}
\end{table}
\begin{table}[!htbp]
\centering\small
\fittable{\linewidth}{\begin{tabular}{@{}l l cccccccccccc@{}}
\toprule
Model & Train & Pixel F1 & IoU & Prec. & Rec. & Pixel AP & Pixel AUC & BF1@3px & Auth.\ FP$\downarrow$ & Img AUC & Img AP & Bal.\ acc. & ECE$\downarrow$ \\
\midrule
TruFor & CAT-Net & 0.449 & 0.376 & 0.591 & 0.464 & 0.626 & 0.848 & 0.246 & 0.039 & 0.722 & 0.793 & 0.680 & 0.223 \\
IML-ViT & CAT-Net & 0.420 & 0.354 & 0.604 & 0.433 & 0.620 & 0.841 & 0.278 & 0.039 & 0.726 & 0.786 & 0.501 & 0.403 \\
Mesorch & CAT-Net & 0.379 & 0.334 & 0.544 & 0.364 & 0.623 & 0.849 & 0.222 & 0.019 & 0.679 & 0.747 & 0.596 & 0.259 \\
SparseViT & CAT-Net & 0.359 & 0.315 & 0.542 & 0.353 & 0.599 & 0.838 & 0.229 & 0.017 & 0.672 & 0.734 & 0.572 & 0.281 \\
\midrule
TruFor & Prot.\,C & 0.523 & 0.471 & 0.624 & 0.513 & \textbf{0.734} & \textbf{0.900} & 0.332 & \textbf{0.009} & 0.833 & 0.887 & 0.739 & 0.137 \\
IML-ViT & Prot.\,C & 0.397 & 0.339 & 0.551 & 0.397 & 0.602 & 0.855 & 0.250 & 0.042 & 0.727 & 0.779 & 0.608 & 0.175 \\
\midrule
Ladder +CRF & Prot.\,C & 0.537 & 0.469 & 0.674 & 0.539 & 0.692 & 0.879 & 0.340 & 0.016 & 0.845 & 0.897 & 0.722 & 0.150 \\
Ours, mixture & Prot.\,C & 0.573 & 0.496 & 0.674 & 0.587 & 0.693 & 0.883 & 0.336 & 0.035 & 0.851 & 0.898 & \textbf{0.750} & \textbf{0.135} \\
Ours, every image & Prot.\,C, all & \textbf{0.607} & \textbf{0.531} & \textbf{0.691} & \textbf{0.631} & 0.719 & 0.897 & \textbf{0.353} & 0.036 & \textbf{0.864} & \textbf{0.906} & 0.729 & 0.143 \\
\bottomrule
\end{tabular}}
\caption{\textbf{Every stored metric}, mean over the eight held-out sets. BF1@3px: boundary $F_1$ with 3-pixel tolerance; Auth.\ FP: authentic pixels above 0.5; Bal.\ acc.: image-level balanced accuracy at 0.5; ECE: 15-bin calibration error of the image score.}
\label{tab:fullmetrics}
\end{table}
\begin{table}[!htbp]
\centering\small
\fittable{0.9\textwidth}{\begin{tabular}{@{}l c c c c c c c@{}}
\toprule
Training images (ours) & Images seen & $n$ & Held-out F1 & $\Delta$ [95\% CI] & Seen F1 & Held-out AP & Auth.\ FP$\downarrow$ \\
\midrule
Source mixture (Prot.\ C) & 480k draws ($\approx$26\% of images) & 2 & 0.573{\scriptsize$\pm$0.003} & -- & 0.558 & 0.693 & 0.035 \\
Every Protocol C image, 2 epochs & 2.4M (every image twice) & 2 & 0.607{\scriptsize$\pm$0.004} & $+0.034$ [+0.026, +0.044] & 0.594 & 0.719 & 0.036 \\
\bottomrule
\end{tabular}}
\caption{\textbf{Source mixture versus every Protocol C image} (our model, two runs each; $\Delta$: paired bootstrap on held-out $F_1$).}
\label{tab:datascale}
\end{table}
\begin{table}[!htbp]
\centering\small
\fittable{0.8\textwidth}{\begin{tabular}{@{}l r ccc cc@{}}
\toprule
 & & \multicolumn{3}{c}{Pixel F1} & \multicolumn{2}{c}{Pixel AP} \\ \cmidrule(lr){3-5}\cmidrule(l){6-7}
Dataset & $N$ & Ours & Ours, no CRF & TruFor & Ours & TruFor \\
\midrule
\multicolumn{7}{@{}l}{\textit{Held-out generators}} \\
Columbia & 180 & \textbf{0.956} & 0.952 & 0.891 & \textbf{0.972} & 0.916 \\
Coverage & 100 & 0.730 & \textbf{0.734} & 0.583 & \textbf{0.799} & 0.793 \\
CocoGlide & 512 & \textbf{0.679} & 0.672 & 0.551 & 0.810 & \textbf{0.819} \\
So-Fake-OOD & 1198 & \textbf{0.415} & 0.409 & 0.365 & 0.577 & \textbf{0.589} \\
TGIF-SDXLfr & 600 & 0.285 & \textbf{0.286} & 0.113 & 0.357 & \textbf{0.398} \\
AutoSplice & 1200 & 0.678 & 0.653 & \textbf{0.689} & 0.912 & \textbf{0.947} \\
KORUS & 220 & 0.550 & \textbf{0.552} & 0.474 & 0.635 & \textbf{0.636} \\
NIST16 & 564 & 0.562 & 0.549 & \textbf{0.622} & 0.689 & \textbf{0.735} \\
\textit{Mean} & & 0.607 & 0.601 & 0.536 & 0.719 & 0.729 \\
\midrule
\multicolumn{7}{@{}l}{\textit{Generator seen in Protocol C training (image-disjoint test split)}} \\
SD-inpaint & 1000 & 0.857 & \textbf{0.862} & 0.848 & 0.922 & \textbf{0.931} \\
RTM & 1203 & \textbf{0.142} & 0.139 & 0.125 & 0.159 & \textbf{0.212} \\
TGIF-PSsp & 600 & 0.892 & 0.887 & \textbf{0.910} & 0.936 & \textbf{0.960} \\
TGIF-SD2sp & 600 & 0.914 & 0.906 & \textbf{0.927} & 0.959 & \textbf{0.971} \\
TGIF-SD2fr & 600 & \textbf{0.165} & 0.156 & 0.031 & 0.166 & \textbf{0.185} \\
\textit{Mean} & & 0.594 & 0.590 & 0.568 & 0.628 & 0.652 \\
\bottomrule
\end{tabular}}
\caption{\textbf{Every Protocol C image, by dataset}: our model, our model without the \crf branch and retrained TruFor, same two-epoch schedule, mean of two runs each. Bold: best per row within each metric. Means equal the held-out and seen-generator columns of \cref{tab:fullcontrols}.}
\label{tab:fulldatads}
\end{table}
\FloatBarrier

\section{Qualitative examples}
\label{app:qual}
\begin{figure}[!htbp]
\centering
\includegraphics[width=\textwidth]{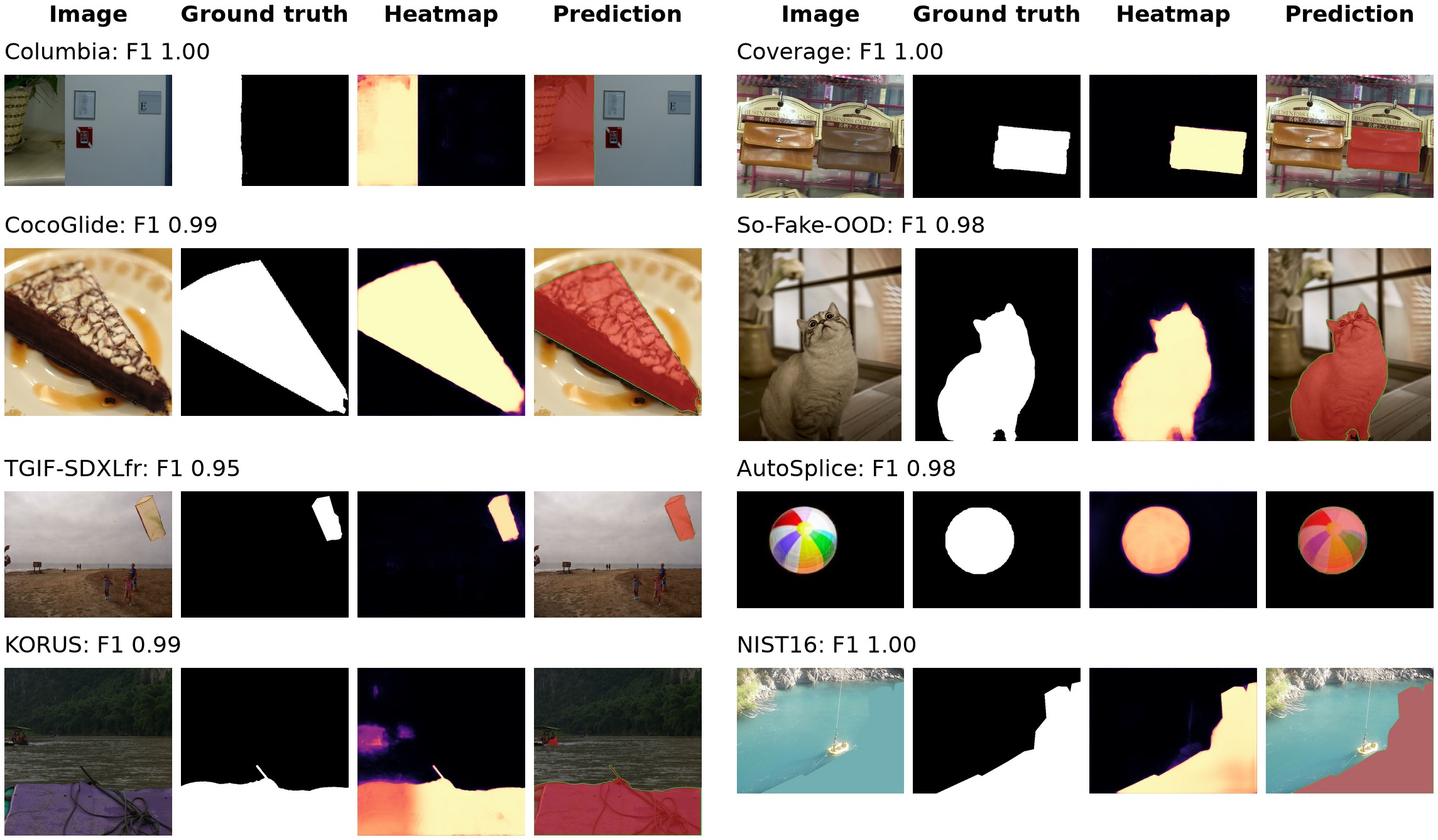}
\caption{\textbf{Best case per held-out set}: the highest-$F_1$ edited image of our mixture-trained model (seed 0) among images whose edit covers 1--50\% of the image (CocoGlide: rows without TGIF source overlap). Columns: image, ground truth, probability heatmap, prediction at threshold 0.5 (red) with the ground-truth outline (green). Selected by $F_1$, so these show the model at its best; typical and failure cases are in \cref{fig:qualmedian,fig:qualworst}.}
\label{fig:qualbest}
\end{figure}

\begin{figure}[!htbp]
\centering
\includegraphics[width=0.92\textwidth]{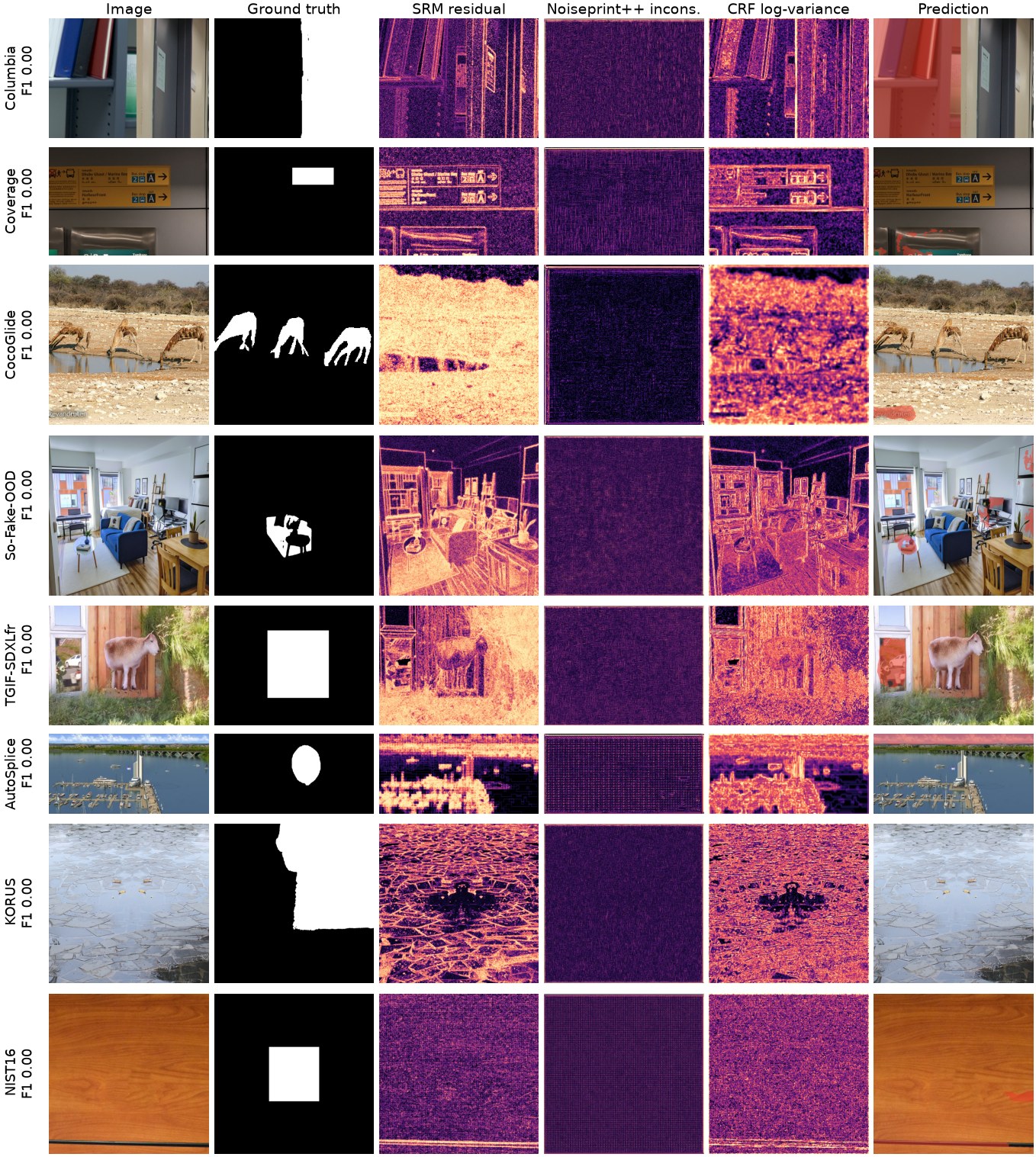}
\caption{\textbf{Worst case per held-out set} (lowest pixel $F_1$), columns as in \cref{fig:qualmedian}.}
\label{fig:qualworst}
\end{figure}

\begin{figure}[!htbp]
\centering
\includegraphics[width=\textwidth]{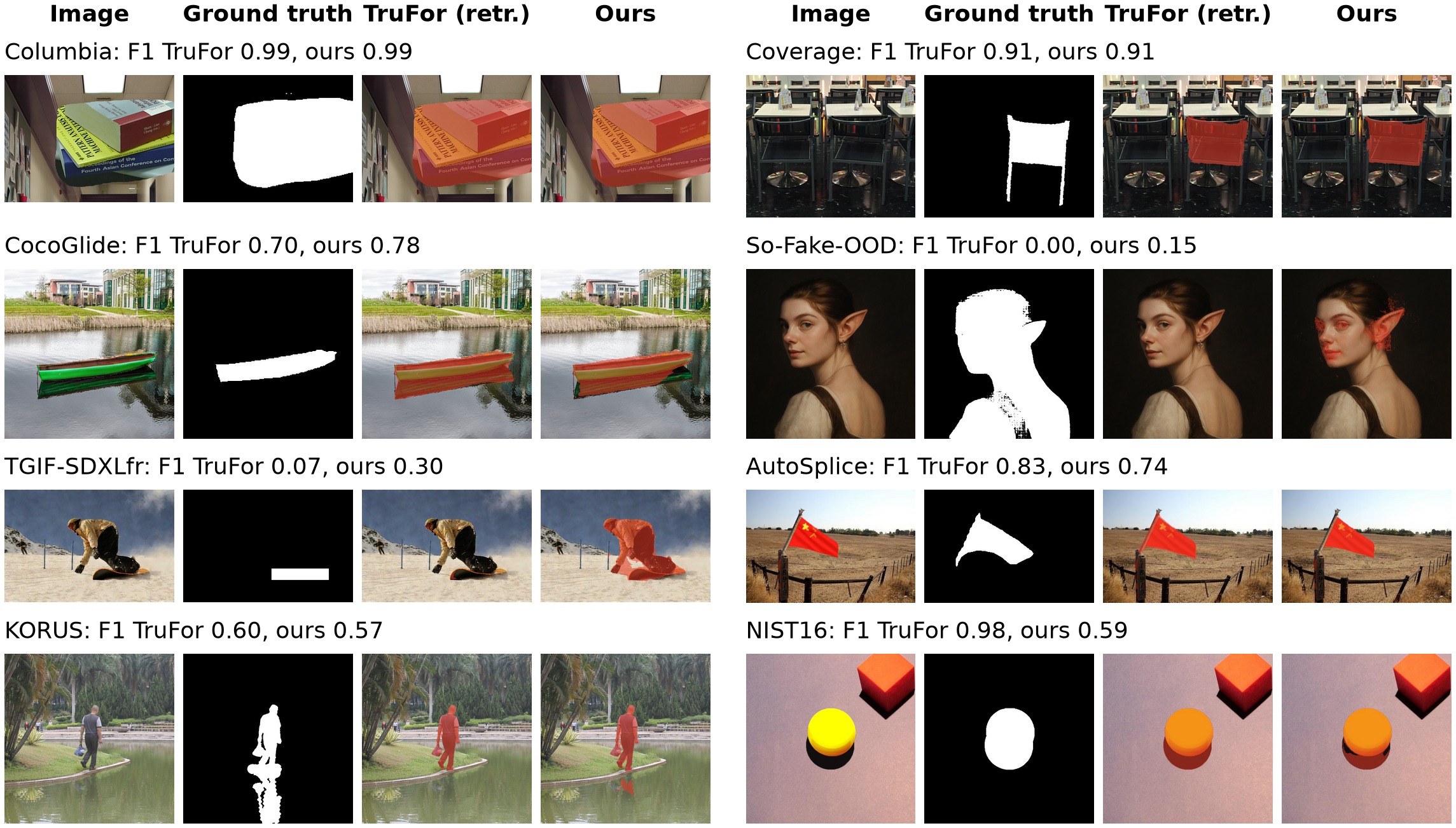}
\caption{\textbf{Same median cases, both models trained on Protocol C data}: the images and crops of \cref{fig:qualmedian}, with retrained TruFor and ours. Labels give $F_1$ on the full image; on NIST16 and KORUS part of our errors lie outside the shown crop. Single images, not evidence of a difference.}
\label{fig:qualtrufor}
\end{figure}

\Cref{fig:qualbest} shows the highest-$F_1$ image of each held-out set, and \cref{fig:qualworst} the lowest, with the evidence maps of \cref{fig:qualmedian}. In the failures the model either misses the edit (Coverage, CocoGlide, So-Fake-OOD, NIST16) or marks a different region (Columbia, TGIF-SDXLfr, AutoSplice); TGIF-SDXLfr ground truth is the rectangular inpainting region. \Cref{fig:qualtrufor} compares the median cases with retrained TruFor.
\FloatBarrier

\section{Deeper fly circuits}
\label{app:flybrain}
This appendix reports every experiment summarized in \cref{sec:flybrain}. The reference is the simple independent probe ($\FlyRefHO$ held-out $F_1$; \cref{tab:flyprobes}); on the three real test sets the probe-scale variants score 0.231--0.284, against 0.247 for that probe.

\subsection{Neuron dynamics and two eyes}
These experiments use the Protocol A probe (three runs) and compare on the four held-out families whose edits did not change when a colour fix was applied to the rendered-text edit (resampling, blur, noise, JPEG).

\paragraph{Temporal dynamics.} The dynamic regime integrates every cell type as a leaky neuron, $v\leftarrow v+(\Delta t/\tau_n)(-v+b_n+\text{drive})$, with per-type time constants $\tau_n$ and resting biases $b_n$, carries the state from one fixation to the next after shifting it by the eye movement (motion compensation; the recurrent regime carried it unaligned), and adds ON/OFF transients between consecutive fixations, the temporal-contrast signal of the T4/T5 motion detectors.
It scores $\FlyOneHO$ versus $\FlyRefHO$ for independent frames ($\FlyDynMinusRefDelta$ $\FlyDynMinusRefCI$).
Initializing $\tau_n$, $b_n$ and the synaptic strengths from the trained FlyVis network~\citep{lappalainen2024connectome} (median $\tau=20$\,ms, a few slow integrators up to 316\,ms; 32 of the 605 typed connections trained to zero) gives $\FlyTwoHO$, and the same model with degree-preserving null wiring $\FlyThreeHO$ (difference $\FlyWiringTwoThreeDelta$ $\FlyWiringTwoThreeCI$): with realistic dynamics too, measured wiring shows no detectable advantage over matched random wiring, although the interval is wide.

\begin{figure}[!htbp]
\centering
\includegraphics[width=\textwidth]{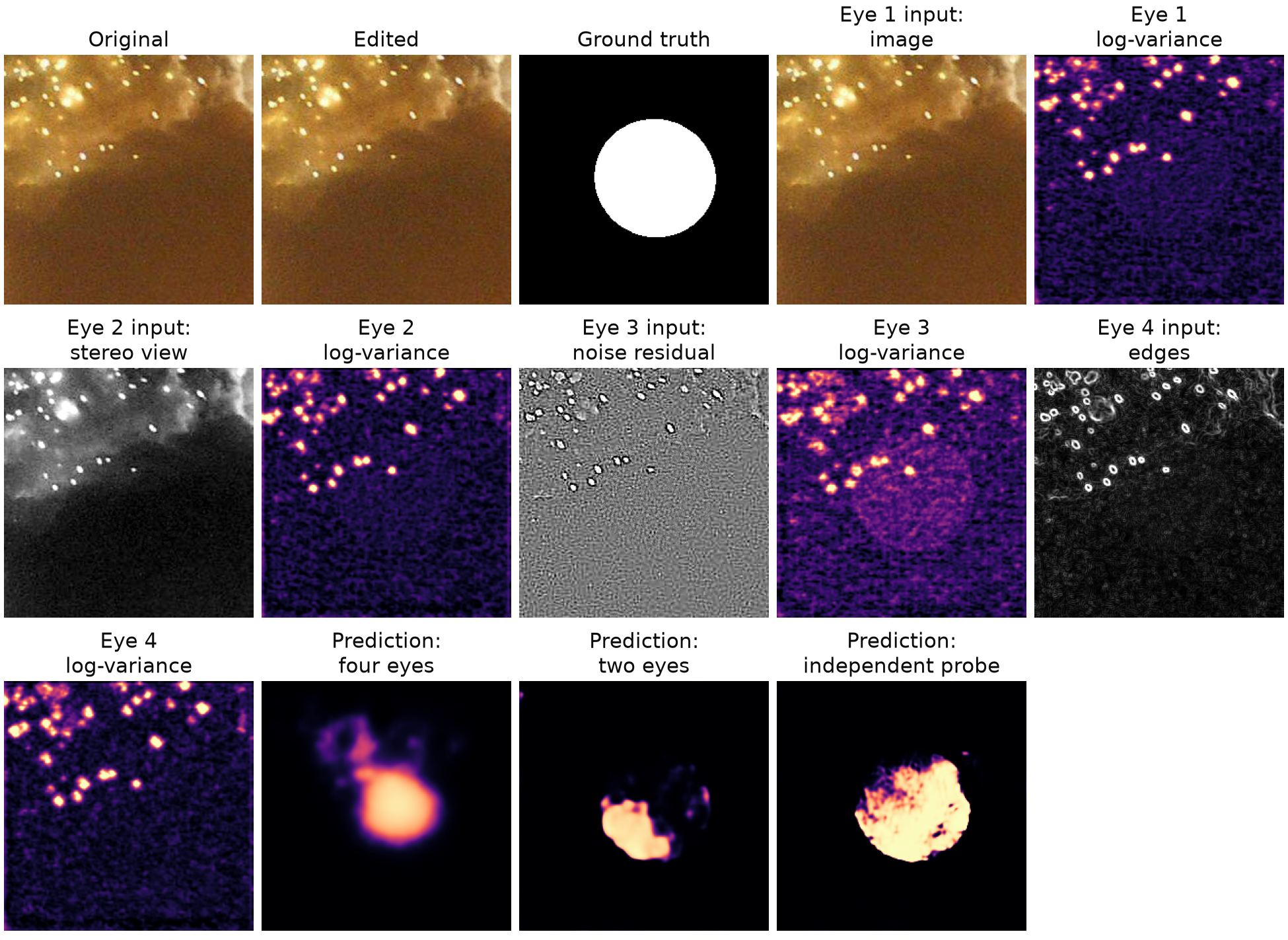}
\caption{\textbf{Four-eye probe} on a held-out local-noise edit (median example; four-eye pixel $F_1$ 0.551). Each eye sees a different input (image, stereo view, noise residual, edges); the residual eye's log-variance response outlines the edited disc. Colour maps: magma for responses and probabilities (bright = high), grey for ground truth.}
\label{fig:pd8}
\end{figure}

\paragraph{Two eyes and per-eye inputs.} Two eyes with separate eye movements (the second offset by one pixel), learned binocular fusion of the mean and the left--right disagreement, learnable synaptic strengths on the fixed biological topology and biological receptive-field footprints per connection reach $\FlyFourHO$.
Giving the second eye the noise residual adds $\FlyResidualEyeDelta$ $\FlyResidualEyeCI$ ($\FlyFiveHO$); edges ($\FlySixHO$) and a pseudo-stereo view rendered from monocular depth with integer disparities ($\FlySevenHO$) do not help. A four-eye variant that sees the image, the stereo view, the residual and edges at once (not biological) scores $\FlyEightHO$, the same as two plain eyes and below the residual eye alone, with a large spread between runs (0.27--0.46; \cref{fig:pd8}).

\paragraph{Eye movements and eye offsets at test time.} Without retraining, evaluating the independent probes with 5, 9, 13 or 25 eye positions, or with a second eye offset by 1, 2, 5, 7 or 10 pixels, keeps held-out $F_1$ within $\pm\EyeSweepMaxDev$ of the trained sequence ($\EyeSweepMin$--$\EyeSweepMax$; \cref{tab:eyesweeps}), so the probe is robust to how it is sampled at test time; the two-eye dynamic model is more sensitive to the offset (0.301--0.356). On our full model every eye-movement and offset variant gives the same held-out $F_1$ to three decimals.

\paragraph{A fly decision head on the full model.} FlyMax fine-tunes our mixture-trained model for 12k iterations with the dynamic, FlyVis-initialized, binocular fly branch, a small-target branch~\citep{wiederman2008estmd} and a decoder fed only by the fly branch whose output is blended into the final map. It reaches $\FlyMaxHO$ versus $\FlyMaxCtrlHO$ for the same continuation at the same batch size ($\FlyMaxDelta$ $\FlyMaxCI$; \cref{tab:flymax}).
\begin{table}[!htbp]
\centering\small
\fittable{\textwidth}{\begin{tabular}{@{}l c c c c@{}}
\toprule
Model & $n$ & Held-out F1 (4 fam.) & Seen F1 & Real F1 (Col./Cov./CocoGlide) \\
\midrule
Independent frames (reference) & 3 & 0.631{\scriptsize$\pm$0.052} & 0.851 & 0.247 \\
Recurrent, state not re-aligned & 3 & 0.416{\scriptsize$\pm$0.063} & 0.752 & 0.274 \\
FlyVis-style dynamics, motion-compensated, ON/OFF transients & 3 & 0.339{\scriptsize$\pm$0.056} & 0.737 & 0.284 \\
+ trained FlyVis time constants, biases, synaptic strengths & 3 & 0.291{\scriptsize$\pm$0.078} & 0.707 & 0.254 \\
trained FlyVis model, degree-preserving null wiring & 3 & 0.294{\scriptsize$\pm$0.084} & 0.697 & 0.250 \\
+ two eyes, learnable strengths, receptive-field footprints & 3 & 0.341{\scriptsize$\pm$0.130} & 0.729 & 0.254 \\
two eyes, second eye sees the noise residual & 3 & 0.504{\scriptsize$\pm$0.054} & 0.797 & 0.267 \\
two eyes, second eye sees edges & 3 & 0.294{\scriptsize$\pm$0.016} & 0.737 & 0.263 \\
two eyes, second eye sees a depth-rendered stereo view & 3 & 0.320{\scriptsize$\pm$0.131} & 0.729 & 0.260 \\
four eyes: image, stereo, residual, edges$^\ast$ & 3 & 0.342{\scriptsize$\pm$0.102} & 0.621 & 0.231 \\
\bottomrule
\end{tabular}}
\caption{\textbf{Deeper fly ingredients, Protocol A probe} (three runs). Held-out $F_1$ over the four families unaffected by the text-colour fix; real: mean pixel $F_1$ on Columbia, Coverage and CocoGlide (CASIA\,v2 training). $^\ast$Not biological: flies have two eyes.}
\label{tab:flyprobes}
\end{table}
\begin{table}[!htbp]
\centering\small
\fittable{\textwidth}{\begin{tabular}{@{}l cccccccccc@{}}
\toprule
 & \multicolumn{5}{c}{Eye positions} & \multicolumn{5}{c}{Second eye, offset} \\
Model & trained & 5 & 9 & 13 & 25 & 1 px & 2 px & 5 px & 7 px & 10 px \\
\midrule
Independent probe ($K{=}9$) & 0.631 & 0.635 & 0.629 & 0.630 & 0.629 & 0.631 & 0.633 & 0.632 & 0.630 & 0.630 \\
Independent probe ($K{=}5$) & 0.642 & 0.642 & 0.641 & 0.629 & 0.623 & 0.643 & 0.646 & 0.646 & 0.644 & 0.644 \\
Two-eye dynamic model & 0.341 & -- & -- & -- & -- & 0.356 & 0.301 & 0.352 & 0.353 & 0.303 \\
\bottomrule
\end{tabular}}
\caption{\textbf{Eye positions and interocular offsets at evaluation}, without retraining (held-out $F_1$, four unchanged families).}
\label{tab:eyesweeps}
\end{table}
\begin{table}[!htbp]
\centering\small
\fittable{0.85\textwidth}{\begin{tabular}{@{}l c c c c c@{}}
\toprule
Model & $n$ & Held-out F1 & Seen-gen.\ F1 & Held-out AP & Image AUC \\
\midrule
Ours, mixture (starting point) & 2 & 0.573{\scriptsize$\pm$0.003} & 0.558 & 0.693 & 0.851 \\
Control: continued 12k it, batch 8 & 2 & 0.566{\scriptsize$\pm$0.002} & 0.549 & 0.694 & 0.850 \\
Control: continued 12k it, batch 6 & 2 & 0.561{\scriptsize$\pm$0.002} & 0.551 & 0.688 & 0.848 \\
FlyMax (batch 6) & 2 & 0.558{\scriptsize$\pm$0.000} & 0.546 & 0.689 & 0.845 \\
\bottomrule
\end{tabular}}
\caption{\textbf{FlyMax on the full model} (Protocol C test groups as in \cref{tab:ladder}). FlyMax needs batch 6; the batch-6 control is its matched comparison.}
\label{tab:flymax}
\end{table}
\FloatBarrier

\subsection{Neuron-level eye and male-CNS decision circuits}
\label{app:exploratory}
Two separate studies replace the \crf encoder entirely. The \emph{FlyBrain-Full} ladder simulates the pretrained FlyVis network (45,669 neurons, frozen unless stated) as a compound eye on the image, as a real-time movie with five fixations, and lets either a CNN decoder or fly decision circuitry decide: lobula columnar (LC) pooling, lobula-plate tangential (LPTC) motion opponency, optic glomeruli, a small central network and descending-neuron (DN) read-out, then adds synaptic depression and neuromodulation, active vision and fine-tuned FlyVis in turn. The \emph{male-CNS} study replaces the hand-built decision circuitry with the measured downstream circuit of the male CNS connectome~\citep{berg2026malecns} (150 visual-projection, 150 central and 60 descending-neuron types), with a shuffled-partner control. Both use Protocol A with 3,000 iterations (half the probe schedule, because the neuron-level simulation is about ten times slower) and two runs.

\begin{figure}[!htbp]
\centering
\includegraphics[width=\textwidth]{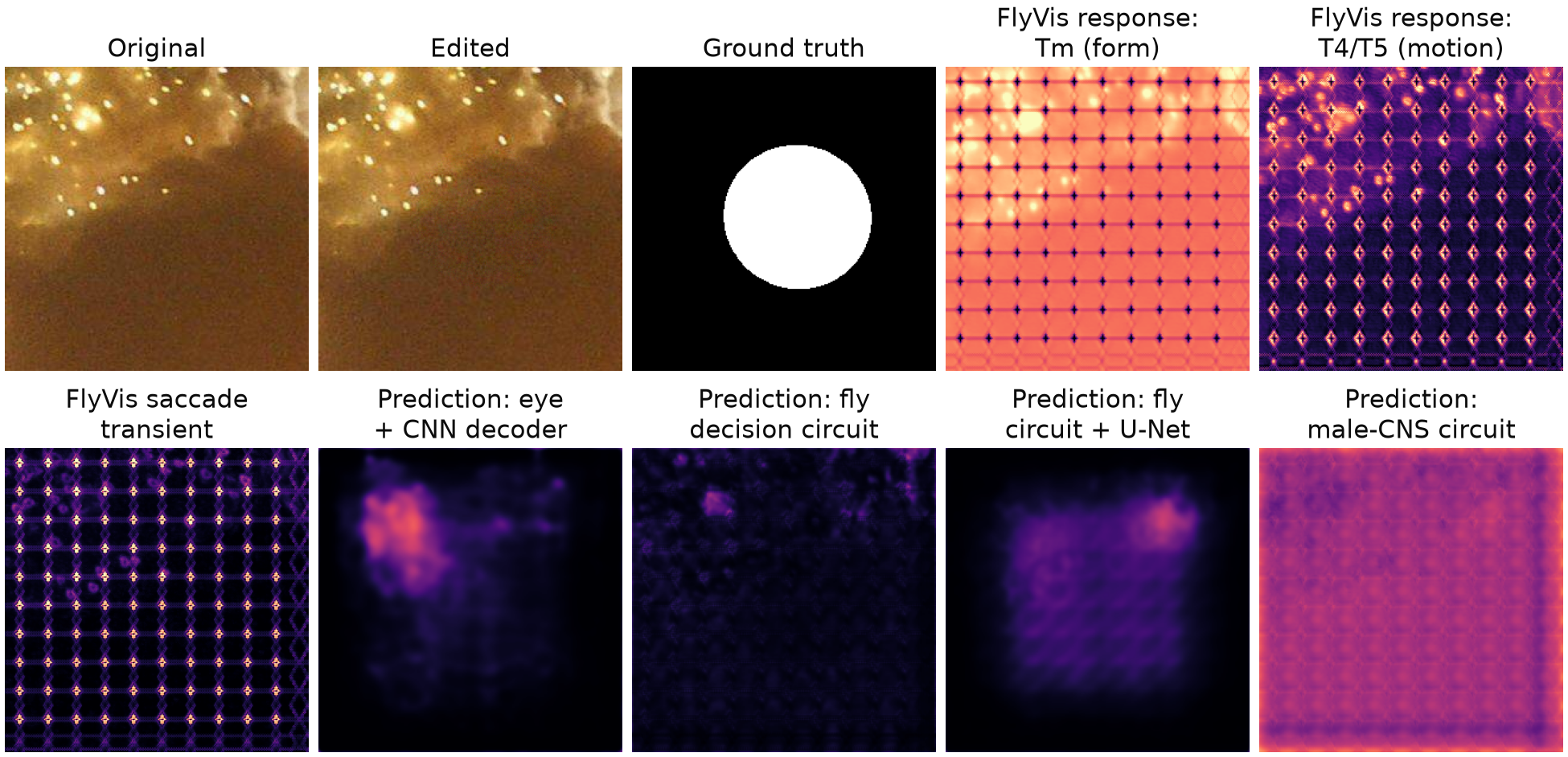}
\caption{\textbf{Neuron-level FlyVis eye} on the local-noise edit of \cref{fig:pd8}. Top: clean and manipulated image, ground truth, mean FlyVis responses of the form (Tm) and motion (T4/T5) cell types. Bottom: saccade-onset transients, and predictions of the CNN decoder, the fly decision circuitry, the same circuitry with a U-Net read-out, and the male-CNS circuit. None of the four predictions localizes this edit (pixel $F_1\le 0.06$). The response maps are dominated by the eye's 24-pixel patch lattice.}
\label{fig:flybrainfull}
\end{figure}

With a CNN decoder the neuron-level eye reaches $\SepFZeroHO$ held-out $F_1$ ($\SepFOneHO$ with colour photoreceptors; \cref{tab:separate}). When fly decision circuitry or the measured male-CNS circuit makes the decision through its own DN pixel read-out, the pixel map does not train (held-out $F_1\le\SepFlyDecHOMax$, seen pixel AUC $\SepFlyDecAUCMin$--$\SepFlyDecAUCMax$). The cause is the read-out, not the memory fallback to batch 8 used by two male-CNS configurations: the DN stage is two $1{\times}1$ convolutions and one $3{\times}3$ convolution after Gaussian LC pooling, so each output pixel sees at most a few pixels, and the neuron-level responses carry a strong pattern at the eye's 24-pixel patch spacing (\cref{fig:flybrainfull}). We therefore do not interpret the intact-versus-shuffled scores of these runs ($\SepMZeroHO$ versus $\SepMOneHO$). Replacing only the DN pixel read-out with a U-Net while keeping the fly circuitry (the ``u'' variants in \cref{tab:separate}) resolves this: seen pixel AUC rises to $\SepUAUCMin$--$\SepUAUCMax$. These four fly-circuit variants reach $\SepFUHOMin$--$\SepFUHOMax$ held-out $F_1$, while the CNN decoder on the eye responses alone reaches $\SepFZeroHO$, so in this setting the useful signal comes from the eye and the downstream fly stages act mainly as a decoder. With a working read-out the wiring control becomes informative, and it agrees with the finding that the method does not depend on a specific wiring diagram: measured and shuffled circuits perform alike ($\SepMZeroUHO$ versus $\SepMOneUHO$ held-out, and $\SepMZeroUReal$ versus $\SepMOneUReal$ on Columbia, Coverage and CocoGlide).
\begin{table}[!htbp]
\centering\small
\fittable{\textwidth}{\begin{tabular}{@{}l c c c c c c c@{}}
\toprule
Model & $n$ & Batch & Held-out F1 (4 fam.) & Seen F1 & Seen pixel AUC & Real F1 & Real AUC \\
\midrule
FlyVis neuron-level eye + CNN decoder & 2 & 16 & 0.188{\scriptsize$\pm$0.010} & 0.332 & 0.817 & 0.145 & 0.674 \\
+ colour photoreceptors (R7 blue, R8 green) & 2 & 16 & 0.180{\scriptsize$\pm$0.001} & 0.342 & 0.827 & 0.161 & 0.686 \\
\textcolor{gray}{fly decision circuitry (LC, LPTC, central, DNs)} & 2 & 16 & 0.013{\scriptsize$\pm$0.000} & 0.050 & 0.615 & 0.017$^\ast$ & 0.549 \\
\quad with U-Net read-out$^\dagger$ & 2 & 16 & 0.091{\scriptsize$\pm$0.004} & 0.220 & 0.793 & 0.111 & 0.699 \\
\textcolor{gray}{+ plasticity, neuromodulation} & 2 & 16 & 0.015{\scriptsize$\pm$0.003} & 0.057 & 0.617 & 0.021$^\ast$ & 0.549 \\
\quad with U-Net read-out$^\dagger$ & 2 & 16 & 0.083{\scriptsize$\pm$0.001} & 0.208 & 0.788 & 0.105 & 0.705 \\
\textcolor{gray}{+ active vision} & 2 & 16 & 0.048{\scriptsize$\pm$0.003} & 0.102 & 0.622 & 0.045$^\ast$ & 0.555 \\
\bottomrule
\end{tabular}}
\caption{\textbf{Exploratory FlyBrain-Full and male-CNS studies} (Protocol A, two runs, 3,000 iterations). Held-out $F_1$ over the four unchanged families; seen pixel AUC near 0.5 marks a pixel read-out that did not train. Batch 8: memory fallback. $^\dagger$Fly circuit kept, DN pixel read-out replaced by a U-Net. Real: mean over Columbia, Coverage and CocoGlide; grey/$^\ast$: collapsed run. Male-CNS pixel AUC ($\approx$0.7) equals that of the same models with the visual projection layer silenced (\cref{tab:wblayers}), a position prior, and is not evidence of localization. Whole-brain rows are its first two runs; \cref{tab:wbnulls} uses all three.}
\label{tab:separate}
\end{table}
\FloatBarrier

\subsection{The complete male central brain}
Circuit v2 (\cref{tab:circuits}) keeps every right-eye visual-projection type with eye input (330 types), every central-brain type of both hemispheres (6,767 types, 32k neurons, including 69 modulatory types) and every descending-neuron type (480), with 43M measured synapses. The ventral nerve cord is not modelled, because visual input reaches it only through the descending neurons. The whole-brain model uses this circuit with the U-Net read-out and trains for 3,000 iterations at an effective batch of 16 (four micro-batches of four).
The model trains stably end to end at this scale and has the highest seen-family and real-image pixel $F_1$ of the male-CNS models with a U-Net read-out. Over $\WbMeasuredRuns$ runs it reaches $\WbMeasuredSeen$ seen-family and $\WbMeasuredReal$ real-image pixel $F_1$, and it improves on the 360-type circuit on every split: seen families $\WbScaleSeenDelta$ $\WbScaleSeenCI$, held-out families $\WbScaleHODelta$ $\WbScaleHOCI$, and real images $\WbScaleRealDelta$ $\WbScaleRealCI$. On the real sets it is on par with a CNN decoder on the same eye responses ($\WbVsFZeroDelta$ $\WbVsFZeroCI$).

\paragraph{Five wiring nulls.} Five rewired versions of the same whole-brain model (\cref{tab:wbnulls}) show what accuracy depends on: three independent unconstrained permutations of presynaptic types (each type's measured output profile reassigned to another type within each connection block), a permutation restricted to types of the same neurotransmitter sign, and a degree-preserving double-edge-swap rewiring that keeps the sign and the exact in- and out-degree of every type. The two structure-preserving nulls match the measured circuit: measured minus sign-preserving is $\WbNullSignRealDelta$ $\WbNullSignRealCI$ and measured minus degree-preserving $\WbNullDegRealDelta$ $\WbNullDegRealCI$ on real images. One unconstrained permutation also matches it ($\WbNullPermOneRealDelta$), and the other two score lower (measured minus null $\WbNullPermZeroRealDelta$ and $\WbNullPermTwoRealDelta$). Accuracy is thus robust to the identity of individual partners, as in the topology probes; preserving sign and degree is sufficient to match the measured circuit, although one unconstrained permutation also does.

\paragraph{A layer-level causal audit.} Per-type silencing is impractical for the 7,577 types of the whole-brain circuit, so we audit whole layers on $\WbAuditPairs$ fixed edited/original pairs per synthetic family in $\WbAuditRuns$ trained whole-brain models (\cref{tab:wblayers}). The eye runs once per batch and the circuit is re-run with a layer silenced, or with its activity exchanged between images, which removes image-specific content while keeping the operating point the read-out was trained with. Silencing the visual projection layer removes localization entirely (pixel $F_1$ falls from $\WbAuditFone$ to zero), so every localized edit passes through the measured eye-to-VPN and VPN-to-VPN synapses. Exchanging central and descending activity between images changes pixel $F_1$ by less than $0.001$; silencing the central brain changes it by at most $\WbAuditCentralOffMax$, and silencing the descending neurons by at most $\WbAuditDnOffMax$ in single runs, in either direction; since exchanging their activity between images changes nothing, this reflects the operating point the read-out was trained with rather than image-specific content. The descending-neuron image head and linear probes on the two layers are at chance (AUC $\WbAuditDnHeadMin$--$\WbAuditDnHeadMax$ and $\WbAuditProbeMin$--$\WbAuditProbeMax$).
The cause is architectural: glomerular pooling averages each standardized VPN map over the whole visual field, which gives the central circuit nearly the same input for every image (variation about $\WbAuditCvMax$) under measured or rewired wiring alike. The audit thereby identifies a sector-wise central circuit as the experiment that puts the central brain's wiring to the test (below).
Pooled pixel AUC is not informative here (position prior alone $\WbAuditAucPrior$ vs.\ $\WbAuditAucFull$ intact), so we rely on $F_1$; the remaining errors are of location, not extent ($\WbFailMisplaced$ of predictions do not overlap the edit, $\WbFailEmpty$ are empty).

\paragraph{Which cell types does the trained circuit use?} Silencing each of the 360 types of the v1 circuit in turn on 40 fixed edited/original pairs per family (\cref{tab:silencing}) shows that in the measured circuit two visual-projection types, MeTu2b and LT61a, carry most of the circuit's contribution ($\SilenceMaxDrop$ pixel $F_1$ for the largest; all other types 0.003 or less), while in the shuffled circuit no type costs more than 0.006. Measured wiring thus concentrates the circuit's contribution in a few identifiable types.

\begin{table}[!htbp]
\centering\small
\fittable{0.9\textwidth}{\begin{tabular}{@{}l c c c c c c@{}}
\toprule
Circuit & VPN types / neurons & Central types / neurons & DN types / neurons & Neurons (incl.\ eye) & Synapses & Type edges \\
\midrule
360-type circuit & 150 / 4,013 & 150 / 879 & 60 / 128 & 40,746 & 4.6M & 23,426 \\
whole central brain & 330 / 4,592 & 6,767 / 32,017 & 480 / 1,310 & 73,645 & 43.0M & 2,241,503 \\
\bottomrule
\end{tabular}
}
\caption{\textbf{Male-CNS circuits} (male CNS v1.0~\citep{berg2026malecns}, synapse confidence $\ge0.5$). VPN: visual projection neurons with eye input; DN: descending neurons. Neurons include the 35,726 simulated FlyVis eye neurons.}
\label{tab:circuits}
\end{table}
\begin{table}[!htbp]
\centering\small
\fittable{0.9\textwidth}{\begin{tabular}{@{}l c c c c l l@{}}
\toprule
Wiring & Runs & Held-out F1 & Seen F1 & Real F1 & Measured $-$ null, seen & Measured $-$ null, real \\
\midrule
measured & 3 & 0.079 & 0.203 & 0.154 & -- & -- \\
free permutation 0 & 3 & 0.069 & 0.159 & 0.108 & $+0.044$ [+0.025, +0.065] & $+0.045$ [+0.027, +0.065] \\
free permutation 1 & 2 & 0.071 & 0.205 & 0.150 & $-0.002$ [-0.017, +0.014] & $+0.004$ [-0.011, +0.018] \\
free permutation 2 & 2 & 0.085 & 0.171 & 0.094 & $+0.033$ [+0.011, +0.054] & $+0.060$ [+0.043, +0.077] \\
sign-preserving permutation & 3 & 0.066 & 0.205 & 0.156 & $-0.001$ [-0.021, +0.019] & $-0.003$ [-0.016, +0.011] \\
degree-preserving rewiring & 3 & 0.080 & 0.202 & 0.139 & $+0.002$ [-0.014, +0.018] & $+0.015$ [-0.000, +0.031] \\
\bottomrule
\end{tabular}}
\caption{\textbf{Whole-brain wiring nulls} (3,000 iterations, U-Net read-out). Differences: measured minus null, 95\% intervals (runs resampled independently, test images paired).}
\label{tab:wbnulls}
\end{table}
\begin{table}[!htbp]
\centering\small
\fittable{\linewidth}{\begin{tabular}{@{}l c c c c c c c c c@{}}
\toprule
 & & & \multicolumn{4}{c}{$\Delta$ pixel F1 when} & \multicolumn{2}{c}{Image AUC} & Pixel AUC \\
\cmidrule(lr){4-7}\cmidrule(lr){8-9}
Wiring & Runs & Pixel F1 & central off & DN off & central+DN exchanged & VPN off & DN head & linear probe (central / DN) & intact / VPN off \\
\midrule
measured & 3 & 0.105 & $+0.001$ & $+0.017$ & $+0.000$ & $-0.105$ & 0.50 & 0.50 / 0.52 & 0.71 / 0.72 \\
free permutation 0 & 1 & 0.077 & $-0.000$ & $-0.015$ & $-0.000$ & $-0.077$ & 0.50 & 0.49 / 0.48 & 0.73 / 0.71 \\
free permutation 1 & 1 & 0.103 & $+0.000$ & $-0.012$ & $-0.000$ & $-0.103$ & 0.52 & 0.53 / 0.54 & 0.73 / 0.72 \\
sign-preserving permutation & 2 & 0.095 & $+0.003$ & $+0.003$ & $+0.000$ & $-0.095$ & 0.50 & 0.49 / 0.50 & 0.73 / 0.72 \\
degree-preserving rewiring & 2 & 0.106 & $-0.001$ & $-0.012$ & $+0.000$ & $-0.106$ & 0.50 & 0.51 / 0.48 & 0.73 / 0.71 \\
360-type circuit & 2 & 0.079 & $-0.001$ & $-0.008$ & $+0.000$ & $-0.079$ & 0.51 & 0.50 / 0.51 & 0.70 / 0.72 \\
\bottomrule
\end{tabular}}
\caption{\textbf{Layer-level causal audit} ($\WbAuditPairs$ pairs per family; means over runs). $\Delta$: pixel $F_1$ with the layer silenced or exchanged between images, minus intact. VPN: visual projection layer; DN: descending neurons. Linear probes: cross-validated edited-versus-original AUC from central / descending activity.}
\label{tab:wblayers}
\end{table}
\begin{table}[!htbp]
\centering\small
\fittable{\linewidth}{\begin{tabular}{@{}l c c c c l@{}}
\toprule
Circuit & Pairs/fam. & Types & Full pixel F1 & Median $|\Delta|$ & Largest drops when silenced ($\Delta$ pixel F1) \\
\midrule
360-type, measured & 40 & 360 & 0.077 & 0.0001 & MeTu2b (VPN) $-0.033$, LT61a (VPN) $-0.019$, LoVP53 (VPN) $-0.003$, VST2 (VPN) $-0.002$ \\
360-type, shuffled & 40 & 360 & 0.087 & 0.0001 & LC10c-1 (VPN) $-0.006$, LC10c-2 (VPN) $-0.004$, aMe9 (VPN) $-0.004$, VSm (VPN) $-0.004$ \\
whole brain, measured & 40 & 7577 & 0.102 & 0.0000 & MeTu2b (VPN) $-0.018$, SLP250 (VPN) $-0.010$, LC11 (VPN) $-0.005$, MeVPaMe2 (VPN) $-0.004$ \\
whole brain, shuffled & 40 & 7577 & 0.077 & 0.0000 & MeVP59 (VPN) $-0.006$, aMe10 (VPN) $-0.002$, LT61b (VPN) $-0.002$, MeVP21 (VPN) $-0.001$ \\
\bottomrule
\end{tabular}}
\caption{\textbf{Per-type silencing} (40 edited/original pairs per family; one seed per circuit). $\Delta$: pixel $F_1$ with the type silenced minus intact. L1: visual projection, L2: central, L3: descending.}
\label{tab:silencing}
\end{table}
\FloatBarrier

\subsection{Longer training and a sector-wise central circuit}
\Cref{tab:wbfollow} repeats the comparison with the degree-preserving null after 6,000 iterations and with the central and descending circuit run once per $32{\times}32$ feature-map sector (shared weights, sector-relative VPN input, image decision from the most active sector; degree- and sign-preserving nulls are built the same way). Sector copies are a modelling assumption, since the type-level central circuit carries no retinotopy.
Longer training helps both wirings and opens a gap on seen families (measured minus degree null $\WbSixkDegSeenDelta$ $\WbSixkDegSeenCI$, against $\WbThreekDegSeenDelta$ at 3,000 iterations), but not on held-out families ($\WbSixkDegHODelta$ $\WbSixkDegHOCI$) or real images ($\WbSixkDegRealDelta$ $\WbSixkDegRealCI$); this rests on three runs per arm. The longer-trained models use the descending neurons as a fixed read-out gain: silencing them costs 0.044--0.045 $F_1$ under both wirings, while exchanging their activity between images leaves $F_1$ unchanged to three decimals.
The sector model does what it was designed to do: it gives the central brain image-specific input (activity variation $\WbSecCvMin$--$\WbSecCvMax$, against at most $\WbAuditCvMax$ with global pooling), and exchanging it between images moves pixel $F_1$ by up to $\WbSecSwapMax$. Its accuracy matches the global circuit (real $\WbSecVsGlobalRealDelta$ $\WbSecVsGlobalRealCI$) and both of its nulls (degree $\WbSecDegRealDelta$ $\WbSecDegRealCI$, sign $\WbSecSignRealDelta$ $\WbSecSignRealCI$); image heads and linear probes of all $\WbFollowAuditRuns$ follow-up models stay at chance (AUC $\WbFollowDnHeadMin$--$\WbFollowDnHeadMax$, $\WbFollowProbeMin$--$\WbFollowProbeMax$). The visual projection layer remains where localization happens.
\begin{table}[!htbp]
\centering\small
\fittable{\textwidth}{\begin{tabular}{@{}l c c c c c l c c c@{}}
\toprule
 & & & & & & & \multicolumn{3}{c}{Layer audit} \\ \cmidrule(lr){8-10}
Circuit & Runs & Held-out F1 & Seen F1 & Real F1 & Real AUC & Measured $-$ null, real & DN off $\Delta$ & exchanged $\Delta$ & central / DN variation \\
\midrule
measured, 3k & 3 & 0.079 & 0.203 & 0.154 & 0.705 & -- & $+0.017$ & $+0.000$ & 0.1\% \\
degree null, 3k & 3 & 0.080 & 0.202 & 0.139 & 0.700 & $+0.015$ [-0.000, +0.031] & $-0.012$ & $+0.000$ & 0.1\% \\
\midrule
measured, 6k & 3 & 0.085 & 0.291 & 0.176 & 0.708 & -- & $-0.045$ & $+0.000$ & 0.1\% \\
degree null, 6k & 3 & 0.080 & 0.264 & 0.166 & 0.716 & $+0.010$ [-0.007, +0.027] & $-0.044$ & $+0.000$ & 0.1\% \\
\midrule
sector, measured & 3 & 0.077 & 0.204 & 0.153 & 0.706 & -- & $+0.012$ & $+0.004$ & 0.6\% \\
sector, degree null & 3 & 0.077 & 0.199 & 0.142 & 0.701 & $+0.012$ [-0.004, +0.027] & $-0.007$ & $+0.014$ & 0.6\% \\
sector, sign null & 3 & 0.075 & 0.211 & 0.156 & 0.708 & $-0.003$ [-0.016, +0.011] & $+0.014$ & $+0.009$ & 0.5\% \\
\bottomrule
\end{tabular}}
\caption{\textbf{Whole-brain follow-ups} (three runs each): 6,000-iteration reruns and the sector-wise central circuit. Measured $-$ null: real-image pixel $F_1$, 95\% interval, against the measured circuit of the same block. Layer audit: $\Delta$ pixel $F_1$ with descending neurons silenced or central and descending activity exchanged between images; variation: coefficient of variation of that activity across images. Real AUC is at the position-prior level (\cref{tab:wblayers}).}
\label{tab:wbfollow}
\end{table}
\FloatBarrier

\section{Model size, inference speed and training cost}
\label{app:cost}
\paragraph{How a result is produced for one image.} The image is decoded to RGB in $[0,1]$. If neither side exceeds 1024 pixels, it is reflect-padded to a multiple of 32 and passed through the network once. Larger images are cut into $1024^2$ tiles with stride 768 (25\% overlap); each tile's pixel logits are multiplied by a 2-D Hann window, accumulated and divided by the accumulated window, so seams are blended in logit space. A $W{\times}H$ image therefore needs $\lceil (W-256)/768\rceil\cdot\lceil (H-256)/768\rceil$ forward passes. The sigmoid of the blended logits is the probability map, the mask is the map thresholded at 0.5, and the image score is the image head's output (for tiled images, the maximum over tiles). Inference runs in bfloat16 autocast. No test-time augmentation, multi-scale averaging or ensembling is used, except in the improvement ladder's ensemble rows (two-run logit average with horizontal-flip averaging), which are labelled as such.

\paragraph{Where the time goes.} One forward pass of our model costs
\begin{equation}
T \approx T_\text{RGB}+T_\text{res}+T_\text{NP++}+K\,T_\text{enc}+T_\text{CRF head}+T_\text{fuse}+T_\text{attn}+T_\text{dec},
\label{eq:cost}
\end{equation}
where $K=5$ is the number of micro-saccade frames. Only the small connectome encoder is run $K$ times: the five translated frames are stacked along the batch dimension and encoded together. Global attention is quadratic in the number of tokens at strides 8 and 16; because tiling caps the token count, cost grows linearly with image area beyond 1024 pixels.

On one L40 (median of ten CUDA-synchronized passes after three warm-up passes, image already on the GPU), our model ($\CostNppParams$M parameters, $\CostNppGflops$ GFLOPs at $512^2$) takes $\CostNppSmall$\,ms at $512^2$ and $\CostNppHD$\,ms at $1920{\times}1080$, versus $\CostTruForSmall$ and $\CostTruForHD$\,ms for retrained TruFor ($\CostTruForParams$M, $\CostTruForGflops$ GFLOPs); it processes $\CostNppThroughput$ images of $512^2$ per second in batches of eight. The \crf branch takes $\CostNppCrfShare$\% of the forward time (\cref{tab:cost,tab:modulecost,tab:traincost}). Released Mesorch and SparseViT resize every image to $512^2$ and IML-ViT pads to $1024^2$, so their time is nearly constant in image size, but their maps are predicted at that fixed resolution and resized back; models that tile (TruFor, ours) keep native resolution.
\begin{table}[!htbp]
\centering\small
\fittable{\textwidth}{\begin{tabular}{@{}l r r r r r r r r@{}}
\toprule
Model & Params & Trainable & GFLOPs & \multicolumn{3}{c}{Latency per image (ms)} & Img/s & Peak \\
 & (M) & (M) & $512^2$ & $512^2$ & $1024{\times}768$ & $1920{\times}1080$ & batch 8 & GB \\
\midrule
TruFor (released) & 68.7 & -- & 458 & 32 & 102 & 890 & 32.5 & 2.1 \\
IML-ViT (released) & 91.8 & -- & 1152 & 91 & 92 & 551 & -- & 2.8 \\
Mesorch (released) & 85.8 & -- & 245 & 19 & 19 & 19 & -- & 0.7 \\
SparseViT (released) & 50.3 & -- & 92 & 15 & 15 & 15 & -- & 0.3 \\
\midrule
TruFor (retrained, Prot.\,C) & 68.7 & 66.6 & 421 & 36 & 83 & 744 & 43.5 & 1.8 \\
IML-ViT (retrained, Prot.\,C) & 91.8 & 91.8 & 1152 & 65 & 65 & 388 & -- & 2.5 \\
\midrule
Ours, ladder +Data (ConvNeXt-T, RGB+Res) & 42.9 & 42.9 & 194 & 13 & 34 & 278 & 104.4 & 1.4 \\
Ours, ladder +CRF & 77.2 & 76.6 & 665 & 71 & 248 & 2027 & 17.6 & 2.9 \\
Ours, mixture & 77.1 & 76.6 & 662 & 60 & 182 & 1503 & 19.0 & 2.9 \\
\midrule
Whole-brain male CNS & 56.2 & 56.2 & -- & 410$^\ast$ & -- & -- & -- & 5.7 \\
\bottomrule
\end{tabular}}
\caption{\textbf{Model size and inference cost}, one NVIDIA L40, bfloat16, evaluation path (images above 1024 pixels tiled; Mesorch/SparseViT resize to $512^2$ and IML-ViT pads to $1024^2$, so their time is nearly size-independent). Img/s: batches of eight $512^2$ images. Trainable parameters exclude frozen components. $^\ast$Fly-brain model at its $256^2$ training resolution.}
\label{tab:cost}
\end{table}
\begin{table}[!htbp]
\centering\small
\fittable{0.85\textwidth}{\input{tables/module_cost}}
\caption{\textbf{Time per module} of our model, one $512^2$ image (CUDA-synchronized forward hooks; synchronization adds a small overhead, so the sum exceeds the end-to-end latency).}
\label{tab:modulecost}
\end{table}
\begin{table}[!htbp]
\centering\small
\fittable{0.9\textwidth}{\input{tables/train_cost}}
\caption{\textbf{Training cost} of one run (seed 0) from the training logs (A40/L40 GPUs, data loading included). GPU-hours $=$ iterations $\times$ s/iteration $\times$ GPUs.}
\label{tab:traincost}
\end{table}
\FloatBarrier

\section{Metric definitions}
\label{app:metrics}
For image $i$ with valid pixel set $\Omega_i$ (label 255 excluded), ground-truth mask $y_i\in\{0,1\}^{\Omega_i}$ and predicted probabilities $p_i\in[0,1]^{\Omega_i}$, let $\hat y_i=\mathbb{1}[p_i\ge\tau]$ with $\tau=0.5$ (scene-text models: one threshold per trained model, 0.15--0.90, chosen on its validation split, never on test data; with $\tau=0.5$ for all 18 models the mean over the nine generators is 0.767 instead of $\OstfSTOne$), and $\mathrm{TP}_i=\sum_{\Omega_i}\hat y_i y_i$, $\mathrm{FP}_i=\sum\hat y_i(1-y_i)$, $\mathrm{FN}_i=\sum(1-\hat y_i)y_i$.
\begin{align}
F_{1,i}&=\frac{2\,\mathrm{TP}_i}{2\,\mathrm{TP}_i+\mathrm{FP}_i+\mathrm{FN}_i},\qquad
\mathrm{IoU}_i=\frac{\mathrm{TP}_i}{\mathrm{TP}_i+\mathrm{FP}_i+\mathrm{FN}_i},\qquad
F_1(\mathcal{D})=\frac{1}{|\mathcal{M}|}\sum_{i\in\mathcal{M}}F_{1,i},
\end{align}
where $\mathcal{M}\subseteq\mathcal{D}$ are the manipulated images with a non-empty mask. If a prediction and mask are both empty, $F_{1,i}=1$; there is no inversion of $\hat y_i$ and no per-image threshold.
Pixel AP and pixel AUC are the area under the precision--recall and ROC curves of $p_i$ against $y_i$ on $\Omega_i$, computed per image and averaged over $\mathcal{M}$ (images with a single class are skipped for AUC).
Boundary $F_1$ at tolerance $t$ (BF1@$t$px) matches the one-pixel boundaries of $\hat y_i$ and $y_i$ within $t$ pixels (distance transform) and combines boundary precision and recall as $F_1$.
The authentic false-positive rate is the fraction of pixels with $p\ge0.5$, pooled over the authentic images of a set.
Image-level scores $s_i$ come from the image head where a model has one, otherwise $s_i=\max_{\Omega_i}p_i$; image AUC and AP compare manipulated with authentic images, and balanced accuracy thresholds $s_i$ at 0.5.
Expected calibration error uses 15 equal-width bins $B_b$ of $s_i$: $\mathrm{ECE}=\sum_b\frac{|B_b|}{n}\,\bigl|\overline{\mathbb{1}[\text{manip.}]}_{B_b}-\overline{s}_{B_b}\bigr|$.
Group means (``held-out'', ``seen-generator'') weight each dataset equally. Run-level values are averaged over runs; paired intervals follow \cref{eq:boot}.
Word-level text metrics score each supplied or detected word box as edited if its mean probability exceeds the threshold; character metrics use pseudo-labels derived from the mask and are not true character localization.

\section{Evaluation details and reproducibility}
\label{app:eval}
Following bootstrap resampling~\citep{efron1994bootstrap}, the topology bootstrap samples training runs independently and then 200 common source-image positions, retaining all five held-out edits of each sampled source. The full-model bootstrap pairs predictions by sample ID, validates agreement with saved dataset means, samples images within each dataset, and weights the datasets of a test group equally (Columbia, Coverage, IMD2020 and CocoGlide under the CASIA protocol; the eight held-out sets under Protocol C). Both use 4,000 draws and percentile intervals. Tail probabilities use $2(\min(n_{\le0},n_{\ge0})+1)/(4000+1)$, capped at one, to avoid reporting zero from finite draws. Holm adjustment~\citep{holm1979simple} is applied within each family of comparisons: the seven multi-run topology comparisons, the three multi-run fusion comparisons, the fourteen Protocol B variants (\cref{app:pbvariants}) and the six ladder steps (\cref{app:ladder}). Single-run variants are descriptive. Failure to reject a difference is not equivalence.

The synthetic evaluator stores rows in deterministic family/index order rather than sample IDs. Generation checks matching mask areas and per-family summary means before paired resampling. Saved EMA checkpoints are selected by the validation composite $0.5F_1+0.3\mathrm{IoU}+0.2\mathrm{AUC}$ at threshold 0.5; test labels do not select checkpoints or thresholds. Native-resolution tiling uses 25\% overlap and smooth logit blending. Per-dataset evaluation summaries also keep IoU, pixel AUC, boundary $F_1$, image-level metrics and size-stratified scores.

\paragraph{Coverage mask correction.}
Six Coverage masks were defined on uncropped originals. Preprocessing finds the offset that aligns each mask with the authentic/tampered difference rather than rescaling it, and all models use the corrected manifest. This label-assisted alignment changes the benchmark's preprocessing, so our Coverage scores are not directly comparable with other protocols.

\end{document}